\documentclass{article} 
\usepackage{iclr2027_conference,times}

\usepackage{amsmath,amsfonts,bm}

\def\eqref#1{equation~\ref{#1}}

\def\1{\bm{1}}

\DeclareMathAlphabet{\mathsfit}{\encodingdefault}{\sfdefault}{m}{sl}
\SetMathAlphabet{\mathsfit}{bold}{\encodingdefault}{\sfdefault}{bx}{n}

\usepackage{hyperref}
\usepackage{url}

\usepackage{booktabs}       
\usepackage{graphicx}
\usepackage{amsmath}
\usepackage{xcolor}
\usepackage[normalem]{ulem}
\usepackage{multirow}
\usepackage{amsthm}
\usepackage{subcaption}
\newtheorem{theorem}{Theorem}
\newtheorem{corollary}{Corollary}

\title{SPS: Sufficient Patch Selection for\\Information-Preserving Time Series\\Forecasting}

\author{
    Artyom Stitsyuk \textsuperscript{\rm 1}, 
    Jaesik Choi \textsuperscript{\rm 1,2} \\
    \textsuperscript{\rm 1}Korea Advanced Institute of Science and Technology (KAIST), South Korea\\
    \textsuperscript{\rm 2}INEEJI, South Korea\\
    \texttt{\{stitsyuk, jaesik.choi\}@kaist.ac.kr}
}

\iclrfinalcopy 
\begin{document}

\maketitle

\begin{abstract}
Patch-based tokenization has become a standard design choice for time series forecasting.
Most existing methods treat patching as a fixed tokenization step, generating local windows and passing all resulting patches to the forecasting model regardless of their predictive utility.
We instead formulate patching as a two-stage process: candidate generation followed by candidate selection.
Building on this view, we propose the \textbf{Sufficient Patch Selector (SPS)}, a plug-in module for information-preserving patch selection.
SPS constructs spectrally guided multi-scale candidate intervals from dominant temporal periods, then learns to retain a compact subset that preserves the predictive distribution induced by the full lookback sequence.
To train SPS, we introduce an approximate posterior-preservation objective that matches the selected-patch predictive distribution to a full lookback reference, encouraging retained patches to be sufficient for prediction.
We further propose Information Preservation Sufficiency (IPS), a metric that quantifies how well a patching strategy preserves full lookback predictive information.
Across standard multivariate forecasting benchmarks and multiple patch-based backbones, SPS improves information preservation and achieves strong forecasting accuracy while retaining fewer patches than existing patching baselines.
\end{abstract}

\section{Introduction}
\label{sec:introduction}
Long-term time-series forecasting (LTSF) is a fundamental task in domains such as energy, traffic, weather, and industrial monitoring.
Given a historical lookback window, the goal is to predict future values over a long horizon, often under strong non-stationarity, multi-scale periodicity, and high cross-variable variability.
Recent deep learning architectures have substantially advanced LTSF beyond classical statistical models such as ARIMA~\citep{box1970time} and earlier recurrent approaches such as LSTM~\citep{hochreiter1997long}.

Modern forecasting models have made substantial progress by moving beyond pointwise timestep modeling and instead representing the input history as a sequence of patches~\citep{cirstea2022triformer, zhang2023crossformer, yuqietal2023patch}.
The patching approach reduces the effective sequence length, providing local temporal context to each token, and has become a standard component in many competitive LTSF architectures.

Despite the success of patching in time series, it is usually treated as a fixed tokenization rule.
Most patch-based forecasting methods define a patch length and stride, generate a set of local windows, and pass all generated patches to the forecasting backbone.
This design is simple and effective, but it hides two distinct decisions inside one preprocessing step: which candidate patches should be generated, and which of them should actually be retained for forecasting.
These two decisions are not equivalent.
If the candidate set is too limited, the model may miss the temporal structures needed for accurate forecasting.
If all generated candidates are retained, the representation can contain redundant windows and may spend its token budget on less informative history segments.

Some recent works have started to partially investigate this problem.
Adaptive and multi-scale patching methods can enrich the candidate generation process by changing patch scales, boundaries, or periodic structure~\citep{chen2024pathformer, tang2025unlocking, ding2026timemosaic}.
However, these methods still process all generated tokens, without explicitly deciding which patches are most informative for forecasting.
Conversely, SRSNet~\citep{wu2025srsnet} introduces explicit patch selection for constructing a compact selected representation, but its candidates are generated from fixed-scale local windows.
This suggests that the patching design space is only partially explored: existing methods tend to improve either candidate generation or candidate selection, while the joint problem remains underdeveloped.

In this paper, we propose Sufficient Patch Selector (SPS), a plug-in patching framework that jointly addresses candidate generation and candidate selection.
SPS first constructs a spectrally guided multi-scale candidate set, using dominant periods from the training signal to define candidate interval lengths.
Then, it selects a compact subset of candidate patches under a patch budget.
The goal of SPS is to retain a time series representation that is approximately sufficient for predicting future values.
In other words, the selected patches should produce a predictive posterior close to the one obtained from the full history.

This idea gives SPS a different objective from ordinary token pruning.
Rather than selecting patches only to reduce computation, SPS seeks a compact representation that preserves the predictive information of the full lookback window.
We also introduce Information Preservation Sufficiency (IPS), an evaluation metric that compares the predictive distribution induced by a patched representation with that of a full lookback reference.
IPS compares patching strategies by how much predictive information they preserve, complementing conventional accuracy metrics such as Mean Squared Error (MSE) and Mean Absolute Error (MAE).

Our contributions are summarized as follows:
\begin{itemize}
    \item We present a unified two-stage view of patching for LTSF, separating candidate patch generation from candidate patch selection, and using this view to position existing patch-based forecasting methods.
    \item We propose SPS, a patching framework that constructs spectrally guided multi-scale candidate intervals and selects a compact subset using an approximate posterior-preserving objective.
    \item We introduce IPS, a posterior-preservation metric for comparing how much predictive information patching strategies preserve relative to a full lookback reference.
    \item We evaluate SPS on standard multivariate LTSF benchmarks and across patch-based forecasting backbones, examining both forecasting accuracy and IPS.
\end{itemize}

\section{Rethinking Patching: A Unified View}
\label{sec:rethinking_patching}

Representing time series through local subsequences has a long history, including shapelet-based methods that identify discriminative subsequences for time series mining and classification~\citep{ye2009time}.
In long-term time-series forecasting (LTSF), patching uses local subsequences differently: patches are arranged as token sequences for forecasting rather than selected as standalone discriminative patterns.
Inspired by the tokenization strategy of Vision Transformers~\citep{dosovitskiy2020vit}, early patch-based forecasting models such as Triformer~\citep{cirstea2022triformer}, Crossformer~\citep{zhang2023crossformer}, and PatchTST~\citep{yuqietal2023patch} replace point-wise timestep representations with patch-level representations.
By grouping neighboring timesteps, these methods reduce the effective sequence length and allow forecasting models to operate on coarser temporal units.
Subsequent works, including CARD~\citep{wang2024card}, retain the same basic patching principle while modifying the forecasting architecture.
Meanwhile, xPatch~\citep{stitsyuk2025xpatch} adopts PatchTST-style patching in a non-Transformer CNN/MLP-based framework, showing that patching is not tied to Transformer-based backbones~\citep{vaswani2017attention}.

Despite the success of patch-based modeling, most existing works treat patching as a fixed preprocessing operation or as an architectural detail.
In this paper, we argue that patching should instead be viewed as a representation-space construction problem.
Specifically, constructing an effective patched representation requires answering two distinct questions: \emph{which candidate patches should be generated?} and \emph{which of these candidates should be retained for forecasting?}
This motivates us to propose a unified two-stage view of patching, consisting of candidate patch set generation and candidate patch selection.

\subsection{Two-Stage Formulation of Patching}
\label{subsec:two_stage_patching}

Let $\mathbf{x}\in\mathbb{R}^{L}$ denote a univariate input series of historical lookback length $L$.
A patch can be represented as a local subsequence $\mathbf{p}$:
\begin{equation}
    \mathbf{p}_{t,\ell} = \mathbf{x}_{t:t+\ell-1},
\end{equation}
where $t$ is the starting patch position and $\ell$ is the patch length.
Conventional fixed patching constructs $N$ patches using a predefined patch length $P$ and stride $r$, producing
\begin{equation}
    \mathcal{C}_{\mathrm{fixed}}
    =
    \left\{
    \mathbf{x}_{1+ir:1+ir+P-1}
    \right\}_{i=0}^{N-1},
    \qquad
    N = \left\lfloor \frac{L-P}{r} \right\rfloor + 1 .
\end{equation}
In this case, the candidate set is completely determined by only two hyperparameters: patch length $P$ and stride $r$.

We formulate patching in a more general way as a two-stage process.
Let $\mathbf{x}=(x_1,\dots,x_L)$ be the full history:
\begin{equation}
    \mathcal{C} = \mathcal{G}(\mathbf{x}), 
    \qquad
    \mathbf{Z} = \mathcal{S}(\mathcal{C}),
\end{equation}
where $\mathcal{G}$ is the candidate patch set generator, $\mathcal{C} = \{\mathbf{p}_1,\dots,\mathbf{p}_N\}$ is the generated candidate patch set, $\mathcal{S}$ is the candidate patch selector, and $\mathbf{Z}$ is the final patched representation passed to the forecasting model.
Generator $\mathcal{G}$ determines the representation space that will be available to the model, while $\mathcal{S}$ controls which of the generated candidate patches will actually be used.

The same formulation clarifies the role of conventional fixed patching.
Fixed patching can be interpreted as using a fixed-scale candidate generator followed by an identity selector that retains all generated patches:
\begin{equation}
    \mathbf{Z} = \mathcal{S}_{\mathrm{identity}}(\mathcal{C}_{\mathrm{fixed}}) = \mathcal{C}_{\mathrm{fixed}}.
\end{equation}
Under this view, previous fixed-patching methods are not missing a selection stage.
Instead, they instantiate selection as a trivial all-pass rule and retain all $N$ candidates.
This distinction matters because the retained patch set determines both the compression level and which temporal structures remain available to the forecasting model.

The two-stage view also connects patching in LTSF to broader questions in representation learning.
Candidate generation is related to adaptive tokenization and multi-resolution representation learning~\citep{mallat1989theory, ryoo2021tokenlearner}.
Candidate selection is related to token pruning and sparse computation, where models reduce the number of processed tokens while preserving task performance~\citep{rao2021dynamicvit}.
More generally, selecting a compact representation that preserves target-relevant information is closely related to the information bottleneck principle~\citep{tishby1999information, alemi2017deep}.
However, in forecasting, relevance is defined by predictive information about future targets rather than by reconstruction of the observed input~\citep{still2014information}.

\subsection{Existing Patching Methods under the Unified View}
\label{subsec:existing_methods_unified}

\begin{figure}[t]
    \centering
    \includegraphics[width=1\linewidth]{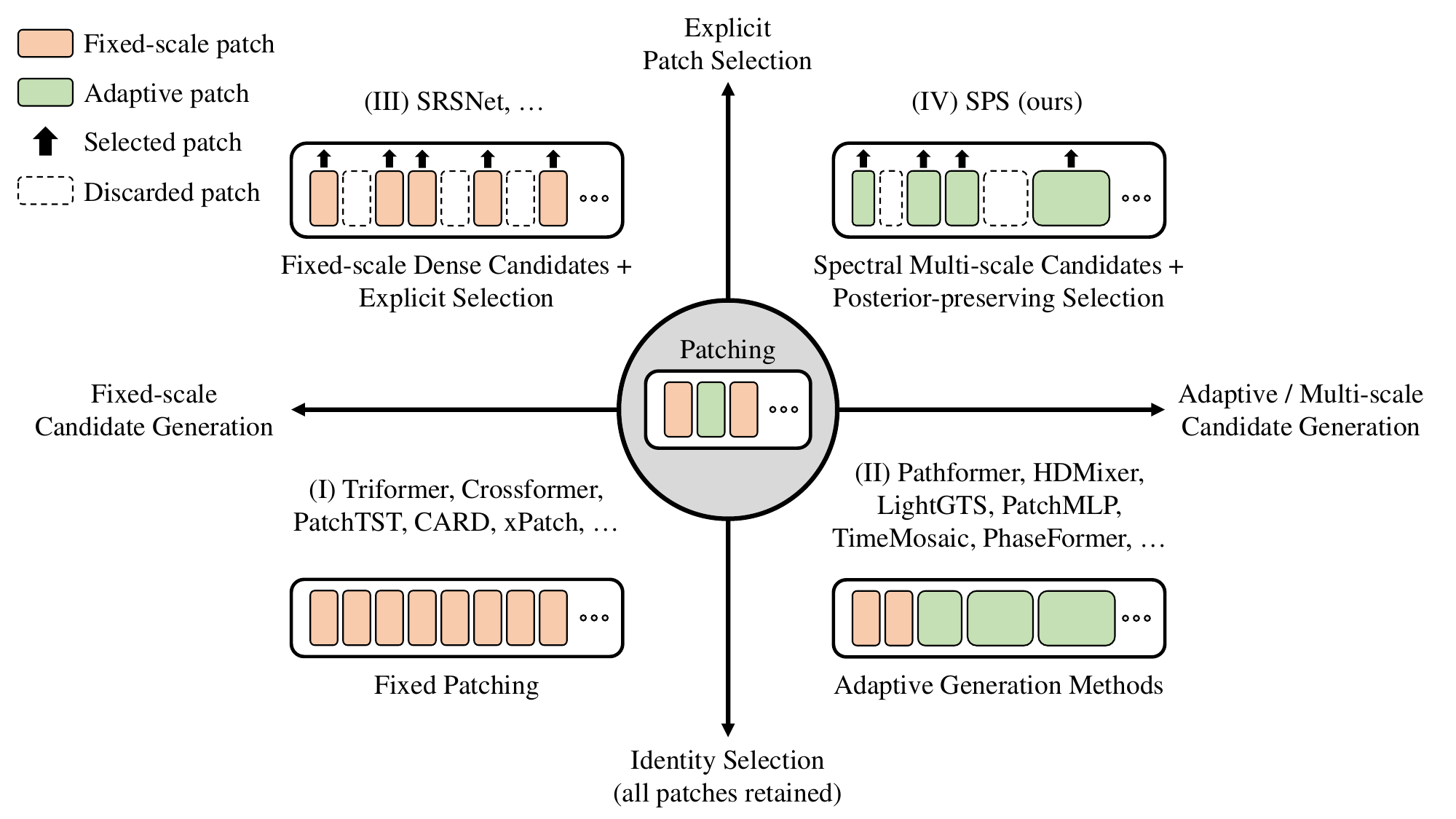}
    \caption{
    A unified view of patching methods for time-series forecasting.
    The horizontal axis represents candidate patch set generation, ranging from fixed-scale local windows to adaptive, multi-scale, or data-aware candidate sets.
    The vertical axis represents candidate patch selection, ranging from identity selection, where all generated patches are retained, to explicit patch-level selection.
    }
    \label{fig:unified_patching}
\end{figure}

The proposed formulation allows existing patching methods to be organized according to how they generate candidate patches and how they utilize them.
Figure~\ref{fig:unified_patching} illustrates this unified view.

\paragraph{Fixed-scale generation with identity selection.}
Early patch-based models, including Triformer~\citep{cirstea2022triformer}, Crossformer~\citep{zhang2023crossformer}, PatchTST~\citep{yuqietal2023patch}, and CARD~\citep{wang2024card} primarily rely on fixed patch construction.
They segment the input history into local subsequences using predefined patching rules and process the resulting tokens with Transformer-based architectures.
Similarly, xPatch~\citep{stitsyuk2025xpatch} investigates the effectiveness of PatchTST-style patching in a non-Transformer CNN/MLP-based framework.
These methods differ substantially in their forecasting backbones, but from the perspective of patching, they share the same high-level structure: generating a fixed-scale candidate patch set and retaining all generated patches.
In the proposed taxonomy, these methods represent the fixed-generation with identity-selection corner of the design space.

\paragraph{Adaptive candidate generation with identity selection.}
A second line of work improves the candidate generation stage by modifying how patches or patch-like tokens are constructed.
HDMixer~\citep{huang2024hdmixer} enriches patch construction by adjusting segment boundaries through length-extendable patching.
Pathformer~\citep{chen2024pathformer} uses multi-scale patch division and adaptive pathways to model temporal patterns at different resolutions.
LightGTS~\citep{wang2025lightgts} introduces periodical tokenization based on cycle length to align tokens with periodic features.
PatchMLP~\citep{tang2025unlocking} constructs multi-scale patch embeddings using multiple predefined patch lengths.
TimeMosaic~\citep{ding2026timemosaic} further introduces region-wise adaptive patch granularity, selecting different patch scales for different input regions before token construction.
PhaseFormer~\citep{niu2026phaseformer} replaces conventional patch tokens with phase tokens (values at the same offset across successive cycles), providing an alternative tokenization strategy.

These methods substantially expand the design space of candidate patch generation by changing patch scale, boundary, periodicity, or token type.
However, after constructing these representations, they typically retain all generated tokens.
In our unified view, they therefore advance the candidate generation dimension while leaving the selection stage as an identity (or all-pass) rule.

\paragraph{Fixed-scale generation with explicit selection.}
More recently, SRSNet~\citep{wu2025srsnet} challenges the assumption that all generated patches should be used.
It constructs a dense candidate pool by scanning fixed-length local windows with a small stride and then selects informative patches to form a compact selected representation.
In our formulation, SRSNet introduces a non-trivial candidate patch selector.
However, its candidate generation remains fixed-scale: the candidate family is still composed of local windows with a single predefined length, and density is increased by using a smaller stride.
SRSNet therefore moves along the selection axis, but its candidate space remains tied to a single fixed patch scale.

\paragraph{Adaptive generation with explicit selection.}
The remaining quadrant combines adaptive patch generation with explicit patch selection.
This is the region targeted by our proposed Sufficient Patch Selector (SPS).
Instead of using a single fixed window length, SPS constructs a spectrally guided multi-scale candidate set and selects a compact subset from it.
The selector is trained to preserve the predictive information of the full history under a patch budget, yielding an approximately sufficient patched representation.
Thus, SPS addresses both stages of patching: adaptive candidate generation and approximate information-preserving selection.
This places SPS in the quadrant where both patch construction and patch retention are explicit design choices.

\subsection{Implications for Patch-Based Forecasting}
\label{subsec:implications}

The unified view suggests that improvements in patch-based forecasting can arise from two complementary sources.
First, a better generator $\mathcal{G}$ can enlarge or reshape the candidate set, exposing temporal patterns at more appropriate scales.
Second, a better selector $\mathcal{S}$ can reduce redundancy by retaining only informative candidates, thereby improving the compactness of the final representation.
A rich candidate set without selection may introduce unnecessary redundancy, while selection over a limited fixed-scale candidate set may miss temporal structures that were never generated.

This distinction also provides a structured way to compare patching methods.
Conventional fixed patching uses a simple generator and an identity selector.
Adaptive patching methods improve the generator but typically retain all generated patches.
SRSNet introduces explicit selection, but over a fixed-scale dense candidate family.
In contrast, SPS combines spectrally guided multi-scale candidate interval generation with explicit posterior-preserving patch selection.
To the best of our knowledge, SPS is the first LTSF patching method to jointly address adaptive candidate generation and explicit information-preserving patch selection within a unified patching framework.

\section{Method}
\label{sec:method}

\subsection{Problem Setup and Overview}
\label{subsec:method_overview}

Given a multivariate lookback window $\mathbf{X}\in\mathbb{R}^{L\times M}$, where $L$ is the lookback length and $M$ is the number of channels, long-term time series forecasting (LTSF) aims to predict future values $\mathbf{Y}\in\mathbb{R}^{H\times M}$, where $H$ is the prediction horizon.
The proposed Sufficient Patch Selector (SPS) follows the two-stage view introduced in Section~\ref{sec:rethinking_patching}: it first constructs a candidate patch set and then selects a compact subset for forecasting.
Since candidate construction and selection are performed independently for each variable in our implementation, we present the method for a univariate sequence $\mathbf{x}\in\mathbb{R}^{L}$ and apply the same operation channel-wise.

\begin{figure}[t]
    \centering
    \includegraphics[width=1\linewidth]{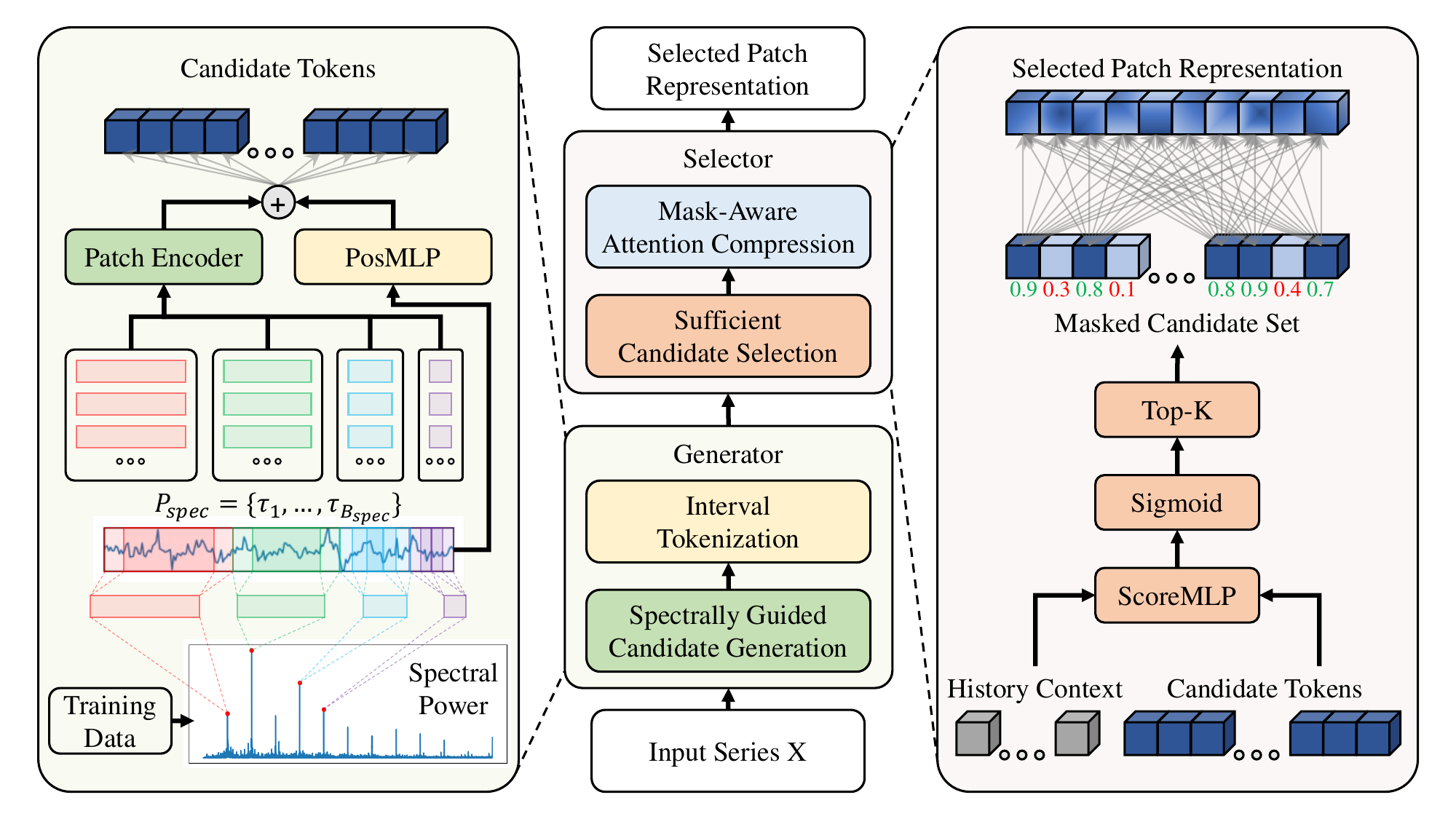}
    \caption{
    Overview of the proposed Sufficient Patch Selector (SPS) module.
    The generator constructs spectrally guided multi-scale candidates and tokenizes variable-length intervals.
    The selector identifies sufficient candidates using local and global context, then compresses them into a compact patch representation for forecasting.
    }
    \label{fig:sps_method}
\end{figure}

SPS consists of four main components, as illustrated in Figure~\ref{fig:sps_method}.
First, the generator constructs a spectrally guided multi-scale candidate set, where interval lengths are derived from dominant periods in the training signal.
Second, each variable-length interval is encoded as a fixed-dimensional token with positional information.
Third, the selector scores each candidate token using both local patch content and global full history context, and is trained to preserve the predictive information of the full lookback sequence under a patch budget.
Finally, the score-masked tokens are compressed through mask-aware attention.
As a result, the selected representation is approximately sufficient for prediction: despite being compact, it is trained to preserve the predictive distribution induced by the full history representation.

\subsection{Spectrally Guided Candidate Generation}
\label{subsec:spectral_candidate_generation}

Conventional patching fixes a patch length $P$ and stride $r$ before observing the data.
In contrast, SPS uses dominant temporal periods as a data-aware prior over useful patch scales.
These periods are estimated from the training split only, avoiding test data leakage.
Let $\mathbf{x}_{\mathrm{ref}}\in\mathbb{R}^{T}$ denote a reference signal constructed from the training data.
After centering the signal and applying a Hann window to reduce boundary-induced spectral leakage, SPS computes the real Fourier spectrum:
\begin{equation}
\label{eq:spectrum}
    \mathbf{a}
    =
    \left|
    \operatorname{rFFT}
    \left(
    \mathbf{w}\odot(\mathbf{x}_{\mathrm{ref}}-\operatorname{mean}(\mathbf{x}_{\mathrm{ref}}))
    \right)
    \right|^2 ,
\end{equation}
where $\mathbf{w}$ is the Hann window and $\mathbf{a}$ denotes the spectral power at each frequency.
Frequencies with high spectral power indicate recurring temporal scales.
SPS converts the strongest valid spectral peaks into periods $\mathcal{P}_{\mathrm{spec}}$, removes duplicates, and keeps at most $B_{\mathrm{spec}}$ period lengths:
\begin{equation}
\label{eq:periods}
    \mathcal{P}_{\mathrm{spec}}
    =
    \{\tau_1,\dots,\tau_{B_{\mathrm{spec}}}\},
    \qquad
    \tau_j \in [P_{\min}, L].
\end{equation}
where $P_{\min}$ is the smallest patch size for excluding very short intervals.
This design is motivated by spectral forecastability measures, which relate concentrated spectral density to higher intrinsic predictability~\citep{goerg2013forecastable}.

Each retained period $\tau_j$ defines a candidate interval scale.
SPS uses a fixed candidate stride $r_{\mathrm{sps}}=4$ and a minimum candidate length $P_{\min}=8$ for all datasets.
These choices are inspired by a Nyquist--Shannon sampling analysis~\citep{nyquist1928certain, shannon1949communication} (see Appendix~\ref{app:candidate_stride} for details).

Given the candidate stride $r_{\mathrm{sps}}$, SPS scans the lookback window at regularly spaced start positions and extracts all valid intervals of length $\tau_j$.
The resulting candidate set is computed as
\begin{equation}
    \mathcal{C}_{\mathrm{spec}}
    =
    \mathcal{G}(\mathbf{x},\mathcal{P}_{\mathrm{spec}})
    =
    \left\{
    \mathbf{x}_{t:t+\tau_j-1}
    \;\middle|\;
    \tau_j \in \mathcal{P}_{\mathrm{spec}},
    \;
    t+\tau_j-1\le L
    \right\},
\end{equation}
where $t$ ranges over regularly spaced candidate start indices $\{1, 1+r_{\mathrm{sps}}, 1+2r_{\mathrm{sps}}, \dots\}$.
After applying the candidate patch budget, the generator produces
$N=|\mathcal{C}_{\mathrm{spec}}|$ candidate patches, where $N\ge K$ and $K$ is the final selected patch budget.
This generates candidates at multiple data-aware temporal scales instead of restricting the model to a single manually chosen patch length.

\subsection{Interval Tokenization}
\label{subsec:interval_tokenization}

Since the candidates in $\mathcal{C}_{\mathrm{spec}}$ have different lengths $\tau_j$, SPS maps them into a shared $D$-dimensional token space with a length-aware patch encoder.
For a candidate interval $\mathbf{x}_{t:t+\tau-1}$, SPS applies a patch encoder and adds an interval-position embedding:
\begin{equation}
    \mathbf{c}_{t,\tau}
    =
    \mathrm{PatchEnc}(W_{\tau}\mathbf{x}_{t:t+\tau-1})
    +
    \mathrm{PosMLP}(\mathbf{m}_{t,\tau}),
    \qquad
    W_{\tau}\in\mathbb{R}^{D\times \tau}.
\end{equation}
where $W_{\tau}$ maps the variable-length intervals into $\mathbb{R}^{D}$, $\mathrm{PatchEnc}$ encodes the projected features in the shared token space, and $\mathrm{PosMLP}$ embeds the normalized interval metadata $\mathbf{m}_{t,\tau}=\left[\frac{t-1}{L-1},\frac{t+\tau-2}{L-1},\frac{\tau}{L}\right]$.
The three entries of $\mathbf{m}_{t,\tau}$ represent the normalized start position, end position, and interval length, respectively.
Collecting all candidate tokens yields the candidate token matrix
\begin{equation}
    \mathbf{C}
    =
    [\mathbf{c}_1,\dots,\mathbf{c}_N]^\top
    \in
    \mathbb{R}^{N\times D},
\end{equation}
where $N$ is the number of generated candidates after applying the candidate budget.

\subsection{Sufficient Patch Selector}
\label{subsec:sufficient_patch_selector}

In the selection stage, SPS scores each candidate using both its local token and a global encoding of the full lookback sequence.
The global context vector $\mathbf{g}\in\mathbb{R}^{D}$ is computed as
\begin{equation}
    \mathbf{g}
    =
    f_{\mathrm{proj}}(\mathbf{x})
    +
    f_{\mathrm{norm}}(\operatorname{LayerNorm}(\mathbf{x})),
\end{equation}
where $f_{\mathrm{proj}}$ is a linear projection to the token dimension $D$, and $f_{\mathrm{norm}}$ is an MLP applied to the normalized history window.

Given a candidate token $\mathbf{c}_i$ and the global context $\mathbf{g}$, SPS assigns a scalar score $s_i$ to each candidate:
\begin{equation}
    s_i
    =
    \operatorname{Scorer}([\mathbf{c}_i;\mathbf{g}]),
    \qquad i=1,\dots,N,
\end{equation}
where $\operatorname{Scorer}$ is an MLP scorer and $[\cdot;\cdot]$ denotes concatenation.

Let $K$ be the target number of retained candidates and $\rho=K/N$ denote the target keep ratio.
SPS converts the scores into soft retention weights $\alpha_i$ using a keep-ratio bias:
\begin{equation}
    \alpha_i
    =
    \sigma
    \left(
    s_i + \operatorname{logit}(\rho)
    \right),
\end{equation}
where $\sigma$ is the sigmoid function.

At inference, SPS retains the top-$K$ candidates according to these weights:
\begin{equation}
    \mathcal{I}_K
    =
    \operatorname{TopK}(\{\alpha_1,\dots,\alpha_N\}, K).
\end{equation}

During training, SPS uses a differentiable soft mask and an alignment loss $\mathcal{L}_{\mathrm{align}}$ to approximate the hard top-$K$ decision.
The keep ratio is annealed to $K/N$, and the retained candidates are then aggregated by mask-aware attention into a compact selected representation
\begin{equation}
    \mathbf{Z}
    \in
    \mathbb{R}^{K\times D}.
\end{equation}
Details of the soft masking, alignment loss, annealing strategy, and mask-aware attention are provided in Appendix~\ref{app:mask_attention}.

\subsection{Posterior Information Preservation}
\label{subsec:posterior_preservation_theory}

SPS is motivated by the principle that the selected patches should preserve the predictive posterior induced by the full history.
This is a predictive notion of sufficiency rather than classical parametric sufficiency~\citep{koopman1936distributions}.
Instead of preserving all information about a data-generating distribution, SPS aims to retain the information in $X$ that is relevant for predicting $Y$.

\begin{theorem}[Posterior information preservation]
\label{thm:posterior_preservation}
Let $X$ denote the full history, $Z=\mathcal{S}(X)$ the selected patch representation, and $Y$ the forecasting target.
Since $Z$ is produced from $X$, we have the Markov structure $Y \to X \to Z$.
Under log-loss, the excess Bayes risk incurred by forecasting from $Z$ instead of $X$ is
\begin{equation}
    R^*(Z)-R^*(X)
    =
    \mathbb{E}
    \left[
    D_{\mathrm{KL}}
    \left(
    P(Y\mid X)
    \,\|\,
    P(Y\mid Z)
    \right)
    \right]
    =
    I(Y;X\mid Z),
\end{equation}
where $R^*(W)=\inf_q \mathbb{E}[-\log q(Y\mid W)]$ is the Bayes risk under log-loss.
\end{theorem}
The proof is provided in Appendix~\ref{app:posterior_preservation_proof}.

\begin{corollary}[Predictive sufficiency under a patch budget]
\label{cor:predictive_sufficiency}
Since $Z$ is a function of $X$, we have $I(Y;X)=I(Y;Z)+I(Y;X\mid Z)$.
Thus, because $I(Y;X)$ is fixed with respect to the selector $\mathcal{S}$, minimizing the excess Bayes risk or posterior KL under a selected patch budget $K$ is equivalent to maximizing the predictive information retained in $Z$:
\begin{equation}
    \min_{\mathcal{S}: |\mathcal{S}(X)|\le K}
    \mathbb{E}
    \left[
    D_{\mathrm{KL}}
    \left(
    P(Y\mid X)
    \,\|\,
    P(Y\mid Z)
    \right)
    \right]
    \Longleftrightarrow
    \max_{\mathcal{S}: |\mathcal{S}(X)|\le K}
    I(Y;Z).
\end{equation}
\end{corollary}
The ideal sufficient case is reached when $P(Y\mid X)=P(Y\mid Z)$, in which case the selected patch representation preserves the predictive posterior of the full history.

\subsection{Training Objective}
\label{subsec:training_objective}

Since the true posterior $P(Y\mid X)$ is generally inaccessible, SPS uses a full-history teacher approximation $q_T(Y\mid X)$ (see Appendix~\ref{app:teacher_details}).
The student forecasting model conditioned on the selected patches is denoted by $q_\theta(Y\mid Z)$.
We train SPS with an approximate posterior-preservation objective
\begin{equation}
    \mathcal{L}_{\mathrm{KL}}
    =
    \mathbb{E}
    \left[
    D_{\mathrm{KL}}
    \left(
    q_T(Y\mid X)
    \,\|\,
    q_\theta(Y\mid Z)
    \right)
    \right].
\end{equation}
In implementation, both the teacher and student predictive distributions are represented as diagonal Gaussians, so the KL term can be computed in closed form.

The full training loss is
\begin{equation}
    \mathcal{L}
    =
    \mathcal{L}_{\mathrm{pred}}
    +
    \mathcal{L}_{\mathrm{KL}}
    +
    \mathcal{L}_{\mathrm{align}},
\end{equation}
where $\mathcal{L}_{\mathrm{pred}}$ is the supervised forecasting loss, 
$\mathcal{L}_{\mathrm{KL}}$ encourages the selected-patch predictor to match the full-history posterior, and $\mathcal{L}_{\mathrm{align}}$ stabilizes top-$K$ selection.
We use unit weights for all three terms, avoiding additional loss-balancing hyperparameters.

\subsection{Information Preservation Sufficiency}
\label{subsec:ips_metric}

Using the posterior-preservation principle, we introduce Information Preservation Sufficiency (IPS) as an evaluation metric for patching strategies.
For a method $m$ with patched representation $Z_i^{(m)}$ on sample $i$, IPS is defined as
\begin{equation}
    \mathrm{IPS}(m)
    =
    \frac{1}{n}
    \sum_{i=1}^{n}
    D_{\mathrm{KL}}
    \left(
    q_T(Y\mid X_i)
    \,\|\,
    q_m(Y\mid Z_i^{(m)})
    \right).
\end{equation}
Here, $q_T(Y\mid X_i)$ is the full-history teacher predictive distribution, and $q_m(Y\mid Z_i^{(m)})$ is the predictive distribution induced by method $m$ from its patched representation.
To keep IPS comparable across methods, all methods are evaluated against the same shared teacher for each dataset and horizon.
The shared teacher's architecture and training are detailed in Appendix~\ref{app:teacher_details}.
Lower IPS indicates that the patched representation induces a predictive distribution closer to the full-history reference.
Unlike Mean Squared Error (MSE) and Mean Absolute Error (MAE), IPS directly evaluates how well a patching strategy preserves predictive information relative to the full-history posterior approximation.

\subsection{SPSNet Architecture}
\label{subsec:spsnet_architecture}

For benchmark comparison, we instantiate SPS in a lightweight MLP-based architecture called SPSNet.
SPSNet first applies exponential moving average (EMA) decomposition.
The trend branch applies RevIN normalization~\citep{kim2021reversible} and uses a separate MLP forecasting head.
The seasonal branch applies SPS channel-wise, retains the $K$ selected patch tokens, and passes them through a light token-attention layer to another MLP head.
The final forecast is the sum of the trend and seasonal forecasts, refined by a lightweight channel mixer.
Further details and motivation for the SPSNet design are provided in Appendix~\ref{app:spsnet_motivation}.

SPS is a plug-in module and is not tied to SPSNet.
In our experiments, it can replace the segmentation stage of existing patch-based backbones to evaluate information preservation across architectures.

\section{Experiments}
\label{sec:experiments}
\subsection{Experimental Details}
\paragraph{Datasets.}
To conduct extensive and fair comparisons for different models, we utilize eight real-world multivariate time series datasets, which are standard forecasting benchmarks: Electricity Transformer Temperature (ETTh1, ETTh2, ETTm1, ETTm2)~\citep{zhou2021informer}, Weather, Electricity, Traffic~\citep{wu2021autoformer}, and Solar-energy~\citep{lai2018modeling} (see Appendix \ref{app:dataset_details} for details).

\paragraph{Baselines.}
We carefully choose seven recent state-of-the-art models as our benchmark, including PatchTST~\citep{yuqietal2023patch}, TimeMixer~\citep{wang2024timemixer}, iTransformer~\citep{liu2024itransformer}, PatchMLP~\citep{tang2025unlocking}, TimeKAN~\citep{huang2025timekan}, SRSNet~\citep{wu2025srsnet}, and TimeMosaic~\citep{ding2026timemosaic}.

\paragraph{Implementation Details.}
To keep consistency with previous works, we use Mean Squared Error (MSE) and Mean Absolute Error (MAE) metrics to evaluate the performance.
For all datasets, we utilize four forecasting horizons $H = \{ 96, 192, 336, 720 \}$.
To ensure a fair comparison, we follow unified settings with a fixed lookback window $L=96$ for all datasets (see Appendix \ref{app:implementation_details} for details).

\subsection{SPSNet Results}

Table~\ref{tab:main_experiment} reports the averaged forecasting results.
Compared with recent state-of-the-art models from different architectural families, SPSNet obtains the most first-place rankings across datasets and metrics.
Full horizon-wise results are provided in Appendix~\ref{app:full_results}, both for the unified lookback $L=96$ (Table~\ref{tab:main_experiment_full}) and for a longer lookback $L=336$ (Table~\ref{tab:main_experiment_long_full}), where SPSNet again ranks first most often.
Compared with patch-based baselines, SPSNet achieves better accuracy while retaining fewer patches, indicating that information-preserving patch selection can improve forecasting under a smaller patch budget.

\begin{table}[ht]
\caption{Averaged multivariate forecasting results with unified lookback $L=96$.
\textcolor{red}{\textbf{Red}} denotes the best, while \textcolor{blue}{\uline{blue}} stands for the second best.
Full results are available in Table~\ref{tab:main_experiment_full} of Appendix~\ref{app:full_results}.}
\label{tab:main_experiment}
\centering
\setlength{\tabcolsep}{2.2pt}
\renewcommand{\arraystretch}{1.1}

\newcommand{\best}[1]{\textcolor{red}{\textbf{#1}}}
\newcommand{\second}[1]{\textcolor{blue}{\uline{#1}}}
\newcommand{\vsep}{@{\hspace{3pt}\vrule\hspace{3pt}}}

\resizebox{\textwidth}{!}{
\begin{tabular}{
c
\vsep cc
\vsep cc
\vsep cc
\vsep cc
\vsep cc
\vsep cc
\vsep cc
\vsep cc
}
\toprule
\multirow{2}{*}{Models}
& \multicolumn{2}{c\vsep}{\shortstack{SPSNet}}
& \multicolumn{2}{c\vsep}{\shortstack{TimeMosaic}}
& \multicolumn{2}{c\vsep}{\shortstack{SRSNet}}
& \multicolumn{2}{c\vsep}{\shortstack{TimeKAN}}
& \multicolumn{2}{c\vsep}{\shortstack{PatchMLP}}
& \multicolumn{2}{c\vsep}{\shortstack{iTransformer}}
& \multicolumn{2}{c\vsep}{\shortstack{TimeMixer}}
& \multicolumn{2}{c}{\shortstack{PatchTST}} \\
\multirow{2}{*}{}
& \multicolumn{2}{c\vsep}{(ours)}
& \multicolumn{2}{c\vsep}{(2026)}
& \multicolumn{2}{c\vsep}{(2025)}
& \multicolumn{2}{c\vsep}{(2025)}
& \multicolumn{2}{c\vsep}{(2025)}
& \multicolumn{2}{c\vsep}{(2024)}
& \multicolumn{2}{c\vsep}{(2024)}
& \multicolumn{2}{c}{(2023)} \\
\midrule
Metrics
& MSE & MAE
& MSE & MAE
& MSE & MAE
& MSE & MAE
& MSE & MAE
& MSE & MAE
& MSE & MAE
& MSE & MAE \\
\midrule

ETTh1
& \second{0.438} & \best{0.431}
& 0.451 & 0.445
& 0.450 & 0.435
& \best{0.423} & \second{0.432}
& 0.469 & 0.452
& 0.454 & 0.448
& 0.456 & 0.444
& 0.441 & 0.435 \\

ETTh2
& \best{0.371} & \best{0.396}
& 0.385 & 0.405
& \second{0.372} & \second{0.399}
& 0.387 & 0.406
& 0.404 & 0.423
& 0.383 & 0.407
& 0.381 & 0.406
& 0.383 & 0.406 \\

ETTm1
& \best{0.374} & \best{0.385}
& 0.391 & 0.403
& 0.388 & 0.401
& 0.381 & 0.397
& 0.398 & 0.405
& 0.407 & 0.410
& 0.385 & 0.398
& \second{0.378} & \second{0.395} \\

ETTm2
& \second{0.277} & \best{0.319}
& 0.280 & 0.324
& 0.279 & 0.325
& 0.284 & 0.329
& 0.294 & 0.333
& 0.288 & 0.332
& \best{0.275} & \second{0.322}
& 0.285 & 0.329 \\

Weather
& 0.252 & \best{0.271}
& 0.257 & 0.279
& 0.261 & 0.282
& \best{0.243} & \second{0.273}
& 0.252 & 0.279
& 0.258 & 0.278
& \second{0.247} & 0.276
& 0.248 & 0.275 \\

Solar
& \best{0.195} & \best{0.221}
& 0.246 & 0.283
& 0.260 & 0.284
& 0.276 & 0.316
& 0.258 & 0.288
& 0.233 & 0.262
& 0.236 & 0.292
& \second{0.224} & \second{0.261} \\

Electricity
& \second{0.181} & \best{0.269}
& 0.195 & 0.286
& 0.193 & 0.279
& 0.199 & 0.286
& 0.193 & 0.287
& \best{0.178} & \second{0.270}
& 0.182 & 0.272
& 0.183 & 0.273 \\

Traffic
& \second{0.466} & \best{0.279}
& 0.488 & 0.325
& 0.497 & 0.315
& 0.580 & 0.374
& 0.493 & 0.333
& \best{0.428} & \second{0.282}
& 0.470 & 0.291
& 0.515 & 0.291 \\

\bottomrule
\end{tabular}
}
\end{table}

\subsection{SPS Results}

Beyond SPSNet, we further evaluate SPS as a plug-in module for existing patch-based forecasting backbones.
The IPS comparison results are reported in Table~\ref{tab:ips_experiment_full} of Appendix~\ref{app:full_results}.
SPS consistently improves information preservation across patch-based models, indicating that the selected patches induce predictive distributions closer to the full-lookback reference.

Detailed results for integrating SPS into different backbones are reported in Table~\ref{tab:sps_backbone} of Appendix~\ref{app:sps_backbones}.
These results show that SPS is not tied to the SPSNet architecture and can improve existing patch-based models by replacing fixed patching with information-preserving selection.
To further analyze SPS, we provide additional ablation, sensitivity, and efficiency studies in the appendix.
Specifically, Appendix~\ref{app:ablation} evaluates the contribution of key SPS components, Appendix~\ref{app:sensitivity} studies the sensitivity of SPS to its main hyperparameters, and Appendix~\ref{app:efficiency} compares SPSNet with other baselines in terms of efficiency.

\section{Conclusion}
\label{sec:conclusion}

In this paper, we revisited patching for long-term time series forecasting as a two-stage process of candidate generation and candidate selection.
Building on this formulation, we proposed the Sufficient Patch Selector (SPS), a plug-in module that constructs spectrally guided multi-scale candidates and selects a compact subset that preserves predictive information from the full lookback sequence.
Through the posterior-preservation objective and the Information Preservation Sufficiency (IPS) metric, SPS provides a way to evaluate patching strategies not only by forecasting error, but also by their ability to retain predictive information under compression.

Our results show that patching should not be treated as a fixed preprocessing choice.
In real-world scenarios, time series are often non-stationary, and predictive information is not uniformly distributed across the lookback window.
Adaptive patch selection can therefore reduce redundant or weakly informative tokens while preserving the information needed for accurate forecasting.
More broadly, our findings suggest that information-preserving patch selection is a principled alternative to fixed patch tokenization and a promising direction for building more efficient forecasting models.

\subsection*{AI use statement}

In this work, we used large language models (LLMs) to assist with writing, including polishing the text for grammar and clarity.
We have not used generative AI tools to generate research ideas.
All AI-assisted text was reviewed before being included in the paper.
The problem formulation, the proposed method, and the theoretical results were developed by the authors.

\subsection*{Reproducibility statement}

We have made several efforts to ensure the reproducibility of our results.
Theorem~\ref{thm:posterior_preservation} and Corollary~\ref{cor:predictive_sufficiency} are proved in Appendix~\ref{app:posterior_preservation_proof}, which also states the assumption under which they hold.
The components of SPS are specified in the appendix: candidate generation and its hyperparameters in Appendix~\ref{app:candidate_stride}, soft masking, keep-ratio annealing, the alignment loss, and mask-aware attention in Appendix~\ref{app:mask_attention}, and the full-history teacher in Appendix~\ref{app:teacher_details}.
The SPSNet architecture is described in Appendix~\ref{app:spsnet_motivation}, and the integration of SPS into existing patch-based backbones in Appendix~\ref{app:sps_backbones}.
All eight datasets are publicly available; their sources, statistics, and train/validation/test splits are given in Appendix~\ref{app:dataset_details} and Table~\ref{tab:datasets}.
Appendix~\ref{app:implementation_details} reports the hardware, optimizer, learning rates, batch sizes, lookback length, candidate and selection budgets, and the protocol used to re-run each baseline with its official implementation, together with results over five random seeds (Table~\ref{tab:spsnet_std}).
Full results for all forecasting horizons under both lookback settings are provided in Appendix~\ref{app:full_results}, and the ablation, hyperparameter-sensitivity, and efficiency protocols are described in Appendices~\ref{app:ablation}, \ref{app:sensitivity}, and~\ref{app:efficiency}.
The source code, including the scripts and configurations used for all experiments, is provided in the supplementary material.

\bibliographystyle{plainnat}
\bibliography{SPS}

@inproceedings{yuqietal2023patch,
  title     = {A Time Series is Worth 64 Words: Long-term Forecasting with Transformers},
  author    = {Nie, Yuqi and
               H. Nguyen, Nam and
               Sinthong, Phanwadee and 
               Kalagnanam, Jayant},
  booktitle = {International Conference on Learning Representations},
  year      = {2023}
}

@inproceedings{stitsyuk2025xpatch,
  title={xPatch: Dual-Stream Time Series Forecasting with Exponential Seasonal-Trend Decomposition},
  author={Stitsyuk, Artyom and Choi, Jaesik},
  booktitle={Proceedings of the AAAI Conference on Artificial Intelligence},
  volume={39},
  pages={20601--20609},
  year={2025}
}

@inproceedings{zhou2021informer,
  title={Informer: Beyond efficient transformer for long sequence time-series forecasting},
  author={Zhou, Haoyi and Zhang, Shanghang and Peng, Jieqi and Zhang, Shuai and Li, Jianxin and Xiong, Hui and Zhang, Wancai},
  booktitle={Proceedings of the AAAI conference on artificial intelligence},
  volume={35},
  pages={11106--11115},
  year={2021}
}

@article{wu2021autoformer,
  title={Autoformer: Decomposition transformers with auto-correlation for long-term series forecasting},
  author={Wu, Haixu and Xu, Jiehui and Wang, Jianmin and Long, Mingsheng},
  journal={Advances in Neural Information Processing Systems},
  volume={34},
  pages={22419--22430},
  year={2021}
}

@inproceedings{lai2018modeling,
  title={Modeling long-and short-term temporal patterns with deep neural networks},
  author={Lai, Guokun and Chang, Wei-Cheng and Yang, Yiming and Liu, Hanxiao},
  booktitle={The 41st international ACM SIGIR conference on research \& development in information retrieval},
  pages={95--104},
  year={2018}
}

@inproceedings{wu2025srsnet,
  title     = {Enhancing Time Series Forecasting through Selective Representation Spaces: A Patch Perspective},
  author    = {Wu, Xingjian and Qiu, Xiangfei and Cheng, Hanyin and Li, Zhengyu and Hu, Jilin and Guo, Chenjuan and Yang, Bin},
  booktitle = {NeurIPS},
  year      = {2025}
}

@inproceedings{tang2025unlocking,
  title={Unlocking the power of patch: Patch-based mlp for long-term time series forecasting},
  author={Tang, Peiwang and Zhang, Weitai},
  booktitle={Proceedings of the AAAI conference on artificial intelligence},
  volume={39},
  pages={12640--12648},
  year={2025}
}

@inproceedings{wu2023timesnet,
  title={TimesNet: Temporal 2D-Variation Modeling for General Time Series Analysis},
  author={Haixu Wu and Tengge Hu and Yong Liu and Hang Zhou and Jianmin Wang and Mingsheng Long},
  booktitle={International Conference on Learning Representations},
  year={2023},
}

@inproceedings{zeng2023transformers,
  title={Are transformers effective for time series forecasting?},
  author={Zeng, Ailing and Chen, Muxi and Zhang, Lei and Xu, Qiang},
  booktitle={Proceedings of the AAAI conference on artificial intelligence},
  volume={37},
  pages={11121--11128},
  year={2023}
}

@inproceedings{
liu2024itransformer,
title={iTransformer: Inverted Transformers Are Effective for Time Series Forecasting},
author={Yong Liu and Tengge Hu and Haoran Zhang and Haixu Wu and Shiyu Wang and Lintao Ma and Mingsheng Long},
booktitle={The Twelfth International Conference on Learning Representations},
year={2024},
url={https://openreview.net/forum?id=JePfAI8fah}
}

@article{paszke2019pytorch,
  title={Pytorch: An imperative style, high-performance deep learning library},
  author={Paszke, Adam and Gross, Sam and Massa, Francisco and Lerer, Adam and Bradbury, James and Chanan, Gregory and Killeen, Trevor and Lin, Zeming and Gimelshein, Natalia and Antiga, Luca and others},
  journal={Advances in neural information processing systems},
  volume={32},
  year={2019}
}

@article{qiu2024tfb,
  title   = {TFB: Towards Comprehensive and Fair Benchmarking of Time Series Forecasting Methods},
  author  = {Xiangfei Qiu and Jilin Hu and Lekui Zhou and Xingjian Wu and Junyang Du and Buang Zhang and Chenjuan Guo and Aoying Zhou and Christian S. Jensen and Zhenli Sheng and Bin Yang},
  journal = {Proc. {VLDB} Endow.},
  volume  = {17},
  number  = {9},
  pages   = {2363--2377},
  year    = {2024}
}

@inproceedings{li2025tsfm,
  title={Tsfm-bench: A comprehensive and unified benchmark of foundation models for time series forecasting},
  author={Li, Zhe and Qiu, Xiangfei and Chen, Peng and Wang, Yihang and Cheng, Hanyin and Shu, Yang and Hu, Jilin and Guo, Chenjuan and Zhou, Aoying and Jensen, Christian S and others},
  booktitle={Proceedings of the 31st ACM SIGKDD Conference on Knowledge Discovery and Data Mining V. 2},
  pages={5595--5606},
  year={2025}
}

@inproceedings{cirstea2022triformer,
  title     = {Triformer: Triangular, Variable-Specific Attentions for Long Sequence Multivariate Time Series Forecasting},
  author    = {Cirstea, Razvan-Gabriel and Guo, Chenjuan and Yang, Bin and Kieu, Tung and Dong, Xuanyi and Pan, Shirui},
  booktitle = {Proceedings of the Thirty-First International Joint Conference on
               Artificial Intelligence, {IJCAI-22}},
  publisher = {International Joint Conferences on Artificial Intelligence Organization},
  editor    = {Lud De Raedt},
  pages     = {1994--2001},
  year      = {2022},
  month     = {7},
  note      = {Main Track},
  doi       = {10.24963/ijcai.2022/277},
  url       = {https://doi.org/10.24963/ijcai.2022/277},
}

@article{dosovitskiy2020vit,
  title={An Image is Worth 16x16 Words: Transformers for Image Recognition at Scale},
  author={Dosovitskiy, Alexey and Beyer, Lucas and Kolesnikov, Alexander and Weissenborn, Dirk and Zhai, Xiaohua and Unterthiner, Thomas and  Dehghani, Mostafa and Minderer, Matthias and Heigold, Georg and Gelly, Sylvain and Uszkoreit, Jakob and Houlsby, Neil},
  journal={ICLR},
  year={2021}
}

@inproceedings{zhang2023crossformer,
  title={Crossformer: Transformer utilizing cross-dimension dependency for multivariate time series forecasting},
  author={Zhang, Yunhao and Yan, Junchi},
  booktitle={The eleventh international conference on learning representations},
  year={2023}
}

@inproceedings{
chen2024pathformer,
title={Pathformer: Multi-scale Transformers with Adaptive Pathways for Time Series Forecasting},
author={Peng Chen and Yingying ZHANG and Yunyao Cheng and Yang Shu and Yihang Wang and Qingsong Wen and Bin Yang and Chenjuan Guo},
booktitle={The Twelfth International Conference on Learning Representations},
year={2024},
url={https://openreview.net/forum?id=lJkOCMP2aW}
}

@inproceedings{huang2024hdmixer,
  title={Hdmixer: Hierarchical dependency with extendable patch for multivariate time series forecasting},
  author={Huang, Qihe and Shen, Lei and Zhang, Ruixin and Cheng, Jiahuan and Ding, Shouhong and Zhou, Zhengyang and Wang, Yang},
  booktitle={Proceedings of the AAAI conference on artificial intelligence},
  volume={38},
  pages={12608--12616},
  year={2024}
}

@inproceedings{wang2025lightgts,
title={Light{GTS}: A Lightweight General Time Series Forecasting Model},
author={Yihang Wang and Yuying Qiu and Peng Chen and Yang Shu and Zhongwen Rao and Lujia Pan and Bin Yang and Chenjuan Guo},
booktitle={Forty-second International Conference on Machine Learning},
year={2025},
url={https://openreview.net/forum?id=Z5FJsp1U3Z}
}

@inproceedings{ding2026timemosaic,
  title={Timemosaic: Temporal heterogeneity guided time series forecasting via adaptive granularity patch and segment-wise decoding},
  author={Ding, Kuiye and Fan, Fanda and Hou, Chunyi and Wang, Zheya and Wang, Lei and Yang, Zhengxin and Zhan, Jianfeng},
  booktitle={Proceedings of the AAAI Conference on Artificial Intelligence},
  volume={40},
  pages={20790--20798},
  year={2026}
}

@inproceedings{niu2026phaseformer,
title={PhaseFormer: From Patches to Phases for Efficient and Effective Time Series Forecasting},
author={Yiming Niu and Jinliang Deng and Yongxin Tong},
booktitle={The Fourteenth International Conference on Learning Representations},
year={2026},
url={https://openreview.net/forum?id=Lk9SqMQzhX}
}

@article{vaswani2017attention,
  title={Attention is all you need},
  author={Vaswani, Ashish and Shazeer, Noam and Parmar, Niki and Uszkoreit, Jakob and Jones, Llion and Gomez, Aidan N and Kaiser, {\L}ukasz and Polosukhin, Illia},
  journal={Advances in neural information processing systems},
  volume={30},
  year={2017}
}

@inproceedings{wang2024card,
title={{CARD}: Channel Aligned Robust Blend Transformer for Time Series Forecasting},
author={Xue Wang and Tian Zhou and Qingsong Wen and Jinyang Gao and Bolin Ding and Rong Jin},
booktitle={The Twelfth International Conference on Learning Representations},
year={2024},
url={https://openreview.net/forum?id=MJksrOhurE}
}

@inproceedings{zhou2022fedformer,
  title={Fedformer: Frequency enhanced decomposed transformer for long-term series forecasting},
  author={Zhou, Tian and Ma, Ziqing and Wen, Qingsong and Wang, Xue and Sun, Liang and Jin, Rong},
  booktitle={International Conference on Machine Learning},
  pages={27268--27286},
  year={2022},
  organization={PMLR}
}

@inproceedings{kim2021reversible,
  title={Reversible instance normalization for accurate time-series forecasting against distribution shift},
  author={Kim, Taesung and Kim, Jinhee and Tae, Yunwon and Park, Cheonbok and Choi, Jang-Ho and Choo, Jaegul},
  booktitle={International Conference on Learning Representations},
  year={2021}
}

@article{woo2022etsformer,
  title={Etsformer: Exponential smoothing transformers for time-series forecasting},
  author={Woo, Gerald and Liu, Chenghao and Sahoo, Doyen and Kumar, Akshat and Hoi, Steven},
  journal={arXiv preprint arXiv:2202.01381},
  year={2022}
}

@article{hendrycks2016gaussian,
  title={Gaussian error linear units (gelus)},
  author={Hendrycks, Dan and Gimpel, Kevin},
  journal={arXiv preprint arXiv:1606.08415},
  year={2016}
}

@article{liu2022non,
  title={Non-stationary transformers: Exploring the stationarity in time series forecasting},
  author={Liu, Yong and Wu, Haixu and Wang, Jianmin and Long, Mingsheng},
  journal={Advances in Neural Information Processing Systems},
  volume={35},
  pages={9881--9893},
  year={2022}
}

@inproceedings{wang2023micn,
  title={Micn: Multi-scale local and global context modeling for long-term series forecasting},
  author={Wang, Huiqiang and Peng, Jian and Huang, Feihu and Wang, Jince and Chen, Junhui and Xiao, Yifei},
  booktitle={The eleventh international conference on learning representations},
  year={2023}
}

@inproceedings{wang2024timemixer,
title={TimeMixer: Decomposable Multiscale Mixing for Time Series Forecasting},
author={Shiyu Wang and Haixu Wu and Xiaoming Shi and Tengge Hu and Huakun Luo and Lintao Ma and James Y. Zhang and Jun Zhou},
booktitle={The Twelfth International Conference on Learning Representations},
year={2024},
url={https://openreview.net/forum?id=7oLshfEIC2}
}

@article{mallat1989theory,
  title={A Theory for Multiresolution Signal Decomposition: The Wavelet Representation},
  author={Mallat, Stephane G},
  journal={IEEE Transactions on Pattern Analysis and Machine Intelligence},
  volume={11},
  number={7},
  pages={674--693},
  year={1989},
  publisher={IEEE Computer Society Washington, DC, USA}
}

@article{ryoo2021tokenlearner,
  title={Tokenlearner: Adaptive space-time tokenization for videos},
  author={Ryoo, Michael and Piergiovanni, AJ and Arnab, Anurag and Dehghani, Mostafa and Angelova, Anelia},
  journal={Advances in neural information processing systems},
  volume={34},
  pages={12786--12797},
  year={2021}
}

@article{rao2021dynamicvit,
  title={Dynamicvit: Efficient vision transformers with dynamic token sparsification},
  author={Rao, Yongming and Zhao, Wenliang and Liu, Benlin and Lu, Jiwen and Zhou, Jie and Hsieh, Cho-Jui},
  journal={Advances in neural information processing systems},
  volume={34},
  pages={13937--13949},
  year={2021}
}

@inproceedings{tishby1999information,
  title = {The information bottleneck method},
  author = {Tishby, Naftali and Pereira, Fernando C. and Bialek, William},
  booktitle = {Proc. of the 37-th Annual Allerton Conference on Communication, Control and Computing},
  pages = {368-377},
  year = {1999}
}

@inproceedings{alemi2017deep,
title={Deep Variational Information Bottleneck},
author={Alexander A. Alemi and Ian Fischer and Joshua V. Dillon and Kevin Murphy},
booktitle={International Conference on Learning Representations},
year={2017},
url={https://openreview.net/forum?id=HyxQzBceg}
}

@Article{still2014information,
AUTHOR = {Still, Susanne},
TITLE = {Information Bottleneck Approach to Predictive Inference},
JOURNAL = {Entropy},
VOLUME = {16},
YEAR = {2014},
NUMBER = {2},
PAGES = {968--989},
URL = {https://www.mdpi.com/1099-4300/16/2/968},
ISSN = {1099-4300},
DOI = {10.3390/e16020968}
}

@inproceedings{goerg2013forecastable,
  title={Forecastable component analysis},
  author={Goerg, Georg},
  booktitle={International conference on machine learning},
  pages={64--72},
  year={2013},
  organization={PMLR}
}

@article{koopman1936distributions,
  title={On distributions admitting a sufficient statistic},
  author={Koopman, Bernard Osgood},
  journal={Transactions of the American Mathematical society},
  volume={39},
  number={3},
  pages={399--409},
  year={1936},
  publisher={JSTOR}
}

@inproceedings{ye2009time,
  title={Time series shapelets: a new primitive for data mining},
  author={Ye, Lexiang and Keogh, Eamonn},
  booktitle={Proceedings of the 15th ACM SIGKDD international conference on Knowledge discovery and data mining},
  pages={947--956},
  year={2009}
}

@book{box1970time,
  title     = {Time Series Analysis: Forecasting and Control},
  author    = {Box, George E. P. and Jenkins, Gwilym M.},
  year      = {1970},
  publisher = {Holden-Day},
}

@article{hochreiter1997long,
  title={Long short-term memory},
  author={Hochreiter, Sepp and Schmidhuber, J{\"u}rgen},
  journal={Neural computation},
  volume={9},
  number={8},
  pages={1735--1780},
  year={1997},
  publisher={MIT press}
}

@article{shannon1949communication,
  title={Communication in the Presence of Noise},
  author={Shannon, CE},
  journal={Proceedings of the IRE},
  volume={37},
  number={1},
  pages={10--21},
  year={1949},
  publisher={Institute of Electrical and Electronics Engineers (IEEE)}
}

@article{nyquist1928certain,
  title={Certain topics in telegraph transmission theory},
  author={Nyquist, Harry},
  journal={Transactions of the American Institute of Electrical Engineers},
  volume={47},
  number={2},
  pages={617--644},
  year={1928},
  publisher={IEEE}
}

@article{kalman1960new,
  title={A New Approach to Linear Filtering and Prediction Problems},
  author={Kalman, Rudolph Emil},
  journal={Journal of Basic Engineering},
  volume={82},
  number={1},
  pages={35--45},
  year={1960},
  publisher={ASME International}
}

@inproceedings{huang2025timekan,
title={Time{KAN}: {KAN}-based Frequency Decomposition Learning Architecture for Long-term Time Series Forecasting},
author={Songtao Huang and Zhen Zhao and Can Li and Lei Bai},
booktitle={The Thirteenth International Conference on Learning Representations},
year={2025},
url={https://openreview.net/forum?id=wTLc79YNbh}
}

@inproceedings{
loshchilov2018decoupled,
title={Decoupled Weight Decay Regularization},
author={Ilya Loshchilov and Frank Hutter},
booktitle={International Conference on Learning Representations},
year={2019},
url={https://openreview.net/forum?id=Bkg6RiCqY7},
}

\newpage
\appendix
\section{Additional Related Work}
\label{app:additional_related_work}

Time series forecasting (TSF) is a broad research area with many successful modeling paradigms.
Due to space constraints, the main paper focuses its related work discussion on patch-based approaches, which are most directly relevant to Sufficient Patch Selector (SPS).
Here, we briefly acknowledge several influential non-patching methods that have shaped the field.

Informer~\citep{zhou2021informer} introduced an efficient Transformer architecture for long-sequence forecasting.
Autoformer~\citep{wu2021autoformer} incorporated decomposition and autocorrelation mechanisms, while FEDformer~\citep{zhou2022fedformer} further explored frequency-domain modeling.
ETSformer~\citep{woo2022etsformer} integrated exponential smoothing principles into Transformer-based forecasting.
Non-stationary Transformer~\citep{liu2022non} addressed distribution shift and non-stationarity in time series.
MICN~\citep{wang2023micn} modeled multi-scale temporal patterns using convolutional structures.
TimesNet~\citep{wu2023timesnet} represented temporal variations through multiple periods, and DLinear~\citep{zeng2023transformers} showed that simple linear models with decomposition can be highly competitive.
iTransformer~\citep{liu2024itransformer} inverted the standard Transformer formulation by treating variables as tokens, enabling attention to model inter-variate dependencies more directly.

\section{Candidate Generation Hyperparameters}
\label{app:candidate_stride}

The generator is controlled by four main hyperparameters: the maximum number of retained spectral periods $B_{\mathrm{spec}}$, the candidate patch budget $N$, the candidate stride $r_{\mathrm{sps}}$, and the minimum candidate interval length $P_{\min}$.

After computing the spectral power on the training split, SPS converts the strongest valid spectral peaks into candidate period lengths.
The resulting periods are sorted in descending order of spectral power, so that periods corresponding to stronger recurring temporal scales are considered first.
In all experiments, we keep at most $B_{\mathrm{spec}}=10$ spectral periods:
\begin{equation}
    |\mathcal{P}_{\mathrm{spec}}| \le B_{\mathrm{spec}}.
\end{equation}
We set $B_{\mathrm{spec}}=10$ because, together with the fixed stride used in SPS, it is sufficient to generate the required candidate budget for all datasets considered in our experiments.

The candidate patch budget is fixed to $N=80$.
Candidate generation proceeds in descending spectral-power order.
For each retained period $\tau_j$, SPS scans the lookback window with stride $r_{\mathrm{sps}}$ and extracts valid intervals of length $\tau_j$.
The generator first creates candidates from the strongest period, then continues with the next strongest periods until $N=80$ candidates have been collected.
This procedure ensures that the candidate set is filled primarily with intervals from the most dominant temporal scales, while keeping the number of candidates fixed across datasets.

To choose a fixed candidate stride, we estimate the shortest meaningful period from the training split of each dataset.
This follows the same spectral analysis used for constructing $\mathcal{P}_{\mathrm{spec}}$, but here we focus on the shortest dominant temporal scale that should still be resolved by candidate generation.
Following the sampling intuition underlying the Nyquist--Shannon principle~\citep{nyquist1928certain, shannon1949communication} that at least two observations are needed to resolve a cycle, we divide this shortest meaningful period by two to obtain a dataset-specific suggested stride.

\begin{table}[ht]
\centering
\caption{Dataset-specific stride suggestions from the shortest meaningful periods estimated on the training split.}
\label{tab:candidate_stride}
\begin{tabular}{lcc}
\toprule
Dataset & Shortest meaningful period & Suggested stride \\
\midrule
ETTh1       & 8  & 4  \\
ETTh2       & 24 & 12 \\
ETTm1       & 32 & 16 \\
ETTm2       & 96 & 48 \\
Electricity & 24 & 12 \\
Solar       & 72 & 36 \\
Traffic     & 8  & 4  \\
Weather     & 72 & 36 \\
\bottomrule
\end{tabular}
\end{table}

Table~\ref{tab:candidate_stride} shows that the smallest suggested stride across datasets is $4$.
For consistency, we therefore use a fixed candidate stride $r_{\mathrm{sps}}=4$ in all experiments.
This choice satisfies the suggested stride for every dataset and provides denser coverage for datasets with longer shortest periods.
It also motivates setting $P_{\min}=8$, so that the smallest allowed candidate interval contains at least two stride steps.
This yields at least 50\% overlap for the shortest allowed intervals and denser coverage for longer intervals, improving coverage of phase-shifted patterns while keeping the candidate set manageable.

Table~\ref{tab:recovered_periods} reports the periods that this procedure recovers on each benchmark.
The number of recovered periods differs across datasets because generation proceeds in descending spectral-power order and stops once the candidate budget $N = 80$ is filled.
A short period admits many valid start positions and therefore contributes many candidates at a fixed stride, so datasets whose dominant scales are short reach the budget after four periods (Electricity, Traffic), whereas datasets whose dominant scales are long contribute few candidates each and draw on as many as ten (ETTh2). The listed periods are thus the top-ranked scales required to fill $N = 80$ rather than a fixed-size set per dataset.

\begin{table}[ht]
\centering
\caption{Periods recovered by the spectral generator on each benchmark.
Periods are listed in descending order of spectral power on the training split.}
\label{tab:recovered_periods}
\begin{tabular}{cccc}
\toprule
Dataset & Sampling & Recovered periods $\mathcal{P}_{\mathrm{spec}}$ & Most selected (share) \\
\midrule
ETTh1       & 1 h    & 24, 12, 8, 93, 90, 50, 29              & 12 (31\%), 8 (30\%), 24 (24\%) \\
ETTh2       & 1 h    & 24, 95, 74, 83, 90, 39, 80, 51, 42, 86 & 24 (25\%), 42 (21\%), 51 (18\%) \\
ETTm1       & 15 min & 96, 32, 48, 94, 24, 12, 14             & 12 (28\%), 24 (24\%), 48 (19\%) \\
ETTm2       & 15 min & 96, 16, 24, 12, 10                     & 12 (30\%), 24 (28\%), 16 (23\%) \\
Weather     & 10 min & 72, 48, 36, 76, 69, 66, 74, 46, 44     & 36 (22\%), 46 (16\%), 48 (15\%) \\
Solar       & 10 min & 72, 36, 24, 48, 92, 81, 69, 63, 29     & 24 (38\%), 36 (13\%), 48 (11\%) \\
Electricity & 1 h    & 24, 12, 8, 28                          & 12 (43\%), 24 (22\%), 8 (21\%) \\
Traffic     & 1 h    & 24, 12, 8, 28                          & 8 (28\%), 12 (25\%), 24 (24\%) \\
\bottomrule
\end{tabular}
\end{table}

In addition, this analysis shows that some of the spectrally selected scales correspond to interpretable physical periods:
\begin{itemize}
    \item Daily period (24 hours): 24 on hourly data (ETTh1, ETTh2, Electricity, Traffic), 96 on 15-min data (ETTm1, ETTm2)
    \item Half-daily period (12 hours): 12 on hourly data (ETTh1, Electricity, Traffic), 48 on 15-min data (ETTm1), 72 on 10-min data (Weather, Solar)
    \item Third-daily period (8 hours): 8 on hourly data (ETTh1, Electricity, Traffic), 32 on 15-min data (ETTm1), 48 on 10-min data (Weather, Solar)
    \item Quarter-daily period (6 hours): 24 on 15-min data (ETTm1, ETTm2), 36 on 10-min data (Weather, Solar)
\end{itemize}

\section{Soft Masking, Annealing, and Mask-Aware Attention}
\label{app:mask_attention}

We provide the implementation details of the differentiable masking, keep-ratio annealing, and mask-aware attention used in SPS.
Let $\mathbf{C}=[\mathbf{c}_1,\dots,\mathbf{c}_N]^\top\in\mathbb{R}^{N\times D}$ denote the candidate token matrix, where $N$ is the number of generated candidates.
Let $K$ denote the selected patch budget, with $K\le N$.
The selector assigns a scalar score $s_i$ to each candidate token.

\paragraph{Keep-ratio annealing.}
For stable training, SPS anneals the effective keep ratio from a dense initial value to the target value $K/N$ during the first $E_\mathrm{anneal}$ training epochs.
At training step $t$, we define an effective keep ratio $\rho_t$ and the corresponding effective selection budget
\begin{equation}
    K_t
    =
    \left\lceil \rho_t N \right\rceil,
    \qquad
    \rho_t \in [K/N, 1-\delta],
\end{equation}
where $N$ is the number of candidate patches and $K$ is the final selected patch budget.
The value of $\rho_t$ is gradually decreased to the target keep ratio $K/N$.
During training, the soft mask threshold and the hard alignment target are computed using $K_t$.
At inference, SPS uses the final selected patch budget $K$.
This annealing strategy allows the mask-aware attention module to initially aggregate information from more candidate patches while keeping the output compressed into $K$ slots.
As training progresses, the selection constraint becomes stronger and approaches the final top-$K$ selection behavior.

\paragraph{Soft top-$K_t$ mask.}

The hard $\operatorname{TopK}$ operation is discrete and non-differentiable.
To enable end-to-end training, SPS uses a differentiable soft mask that approximates the hard top-$K_t$ decision during training.
Let $s_{(K_t)}$ denote the $K_t$-th largest candidate score, which acts as the current top-$K_t$ threshold.
We first compute a soft indicator
\begin{equation}
    q_i
    =
    \sigma
    \left(
    \frac{s_i-s_{(K_t)}}{t_{\mathrm{topk}}}
    \right),
    \qquad i=1,\dots,N,
\end{equation}
where $\sigma$ is the sigmoid function and $t_{\mathrm{topk}}$ is a temperature parameter.
Candidates with scores above the current top-$K_t$ threshold receive values close to $1$, while lower-scoring candidates receive values close to $0$.

The soft indicators are then normalized to approximately match the current effective budget $K_t$:
\begin{equation}
    m_i
    =
    \operatorname{clip}
    \left(
    \frac{
    K_t q_i
    }{
    \sum_{j=1}^{N} q_j+\epsilon
    },
    0,
    1
    \right),
    \qquad i=1,\dots,N,
\end{equation}
where $\epsilon$ is a small constant for numerical stability.
The resulting mask $\mathbf{m}=[m_1,\dots,m_N]^\top\in[0,1]^N$ softly suppresses low-scoring candidates while approximately preserving the current selection budget.

At inference, SPS replaces the soft mask with the hard top-$K$ binary mask
\begin{equation}
    b_i
    =
    \mathbb{I}
    \left[
    i\in \operatorname{TopK}(\{s_1,\dots,s_N\},K)
    \right],
    \qquad i=1,\dots,N.
\end{equation}

\paragraph{Alignment loss.}
In addition to the soft training mask, SPS uses an alignment penalty to encourage the soft retention weights to match the hard selection decision.
At training step $t$, the hard target is computed using the current effective budget $K_t$:
\begin{equation}
    b_i^{(t)}
    =
    \mathbb{I}
    \left[
    i\in \operatorname{TopK}(\{s_1,\dots,s_N\},K_t)
    \right],
    \qquad i=1,\dots,N.
\end{equation}

Let $\boldsymbol{\alpha}^{(t)}\in[0,1]^N$ denote the soft retention weights produced by the selector under the current keep ratio.
The alignment loss is
\begin{equation}
    \mathcal{L}_{\mathrm{align}}
    =
    \operatorname{BCE}
    \left(
    \boldsymbol{\alpha}^{(t)},
    \operatorname{stopgrad}(\mathbf{b}^{(t)})
    \right),
\end{equation}
where $\operatorname{BCE}$ denotes binary cross-entropy.
The stop-gradient operator prevents the hard top-$K_t$ targets from receiving gradients, so the loss only updates the soft selector.

\paragraph{Mask-aware attention pooling.}
After masking, SPS compresses the candidate tokens into a fixed-size selected representation.
Let $\mathbf{h}_i\in\mathbb{R}^{D}$ denote the hidden representation of candidate $i$ after token projection.
SPS uses $K$ learnable query vectors $\mathbf{q}_1,\dots,\mathbf{q}_K$ to aggregate the masked candidates into $K$ output slots.

For each output slot $\ell$, SPS first computes preliminary mask-aware attention weights:
\begin{equation}
\label{equ:attention}
    \widetilde{A}_{\ell i}
    =
    \operatorname{softmax}_{i}
    \left(
    \frac{\mathbf{q}_{\ell}^{\top}\mathbf{h}_i}{\sqrt{D}}
    +
    \log(m_i+\epsilon)
    \right),
    \qquad
    \ell=1,\dots,K,\quad i=1,\dots,N.
\end{equation}
The term $\log(m_i+\epsilon)$ down-weights candidates with small mask values before the softmax.
SPS then applies explicit masking and renormalization:
\begin{equation}
\label{equ:renormalization}
    A_{\ell i}
    =
    \frac{
    m_i\widetilde{A}_{\ell i}
    }{
    \sum_{j=1}^{N} m_j\widetilde{A}_{\ell j}+\epsilon
    },
    \qquad
    \ell=1,\dots,K,\quad i=1,\dots,N.
\end{equation}
Combining the log-mask term in Equation~\ref{equ:attention} with the explicit masking in Equation~\ref{equ:renormalization} is intentional.
The log-mask term down-weights low-mask candidates before the softmax, while the explicit masking and renormalization further concentrate attention on retained candidates.
Thus, during training, soft masks suppress low-score candidates more strongly while still allowing gradients to flow through the selector.
At inference, where $m_i\in\{0,1\}$, the mechanism reduces to standard hard masked attention.

The output representation for slot $\ell$ is
\begin{equation}
    \mathbf{z}_{\ell}
    =
    \sum_{i=1}^{N} A_{\ell i}\mathbf{h}_i,
    \qquad
    \ell=1,\dots,K.
\end{equation}
Collecting all output slots gives the selected patch representation
\begin{equation}
    \mathbf{Z}
    =
    [\mathbf{z}_1,\dots,\mathbf{z}_K]^\top
    \in
    \mathbb{R}^{K\times D}.
\end{equation}
Temporal information is provided through interval-position embeddings, while mask-aware attention aggregates the selected candidates into a fixed-size representation and suppresses candidates not selected by the soft mask.

\section{Proof of Posterior Information Preservation}
\label{app:posterior_preservation_proof}

We provide the proofs of Theorem~\ref{thm:posterior_preservation} and Corollary~\ref{cor:predictive_sufficiency}.
Let $X=(X_1,\dots,X_B)$ denote the full history or the full set of candidate patches, let
$Z=\mathcal{S}(X)$ denote the selected patch representation, and let $Y$ denote the forecasting target.
We assume that $Z$ is produced deterministically from $X$, so that $Y \to X \to Z$ forms a Markov chain.
Equivalently,
\begin{equation}
    P(Y\mid X,Z)=P(Y\mid X).
\end{equation}

\begin{proof}[Proof of Theorem~\ref{thm:posterior_preservation}]
For any information variable $W$, the log-loss risk of a predictor $q(Y\mid W)$ is
\begin{equation}
    R(q;W)
    =
    \mathbb{E}
    \left[
    -\log q(Y\mid W)
    \right].
\end{equation}
Under log-loss, the Bayes-optimal predictor is the true conditional distribution,
\begin{equation}
    q^*(Y\mid W)=P(Y\mid W).
\end{equation}
Therefore, the Bayes risk is
\begin{equation}
    R^*(W)
    =
    \mathbb{E}
    \left[
    -\log P(Y\mid W)
    \right]
    =
    H(Y\mid W).
\end{equation}
Applying this identity to $W=Z$ and $W=X$ gives
\begin{equation}
    R^*(Z)-R^*(X)
    =
    H(Y\mid Z)-H(Y\mid X).
\end{equation}

We next show that this excess risk is equal to the expected posterior KL divergence.
By definition,
\begin{align}
    &
    \mathbb{E}
    \left[
    D_{\mathrm{KL}}
    \left(
    P(Y\mid X)
    \,\|\,
    P(Y\mid Z)
    \right)
    \right]
    \nonumber \\
    &=
    \mathbb{E}
    \left[
    \log
    \frac{P(Y\mid X)}{P(Y\mid Z)}
    \right]
    \nonumber \\
    &=
    \mathbb{E}
    \left[
    \log P(Y\mid X)
    \right]
    -
    \mathbb{E}
    \left[
    \log P(Y\mid Z)
    \right].
\end{align}
Using
\begin{equation}
    \mathbb{E}
    \left[
    \log P(Y\mid X)
    \right]
    =
    -H(Y\mid X),
    \qquad
    \mathbb{E}
    \left[
    \log P(Y\mid Z)
    \right]
    =
    -H(Y\mid Z),
\end{equation}
we obtain
\begin{equation}
    \mathbb{E}
    \left[
    D_{\mathrm{KL}}
    \left(
    P(Y\mid X)
    \,\|\,
    P(Y\mid Z)
    \right)
    \right]
    =
    H(Y\mid Z)-H(Y\mid X).
\end{equation}
Thus,
\begin{equation}
    R^*(Z)-R^*(X)
    =
    \mathbb{E}
    \left[
    D_{\mathrm{KL}}
    \left(
    P(Y\mid X)
    \,\|\,
    P(Y\mid Z)
    \right)
    \right].
\end{equation}

It remains to show that the same quantity equals $I(Y;X\mid Z)$.
By the definition of conditional mutual information,
\begin{equation}
    I(Y;X\mid Z)
    =
    H(Y\mid Z)-H(Y\mid X,Z).
\end{equation}
Since $Z=\mathcal{S}(X)$ is a deterministic function of $X$, conditioning on both $X$ and $Z$ is equivalent to conditioning on $X$ alone for predicting $Y$:
\begin{equation}
    H(Y\mid X,Z)=H(Y\mid X).
\end{equation}
Therefore,
\begin{equation}
    I(Y;X\mid Z)
    =
    H(Y\mid Z)-H(Y\mid X).
\end{equation}
Combining the identities above yields
\begin{equation}
    R^*(Z)-R^*(X)
    =
    \mathbb{E}
    \left[
    D_{\mathrm{KL}}
    \left(
    P(Y\mid X)
    \,\|\,
    P(Y\mid Z)
    \right)
    \right]
    =
    I(Y;X\mid Z).
\end{equation}
This completes the proof.
\end{proof}

\begin{proof}[Proof of Corollary~\ref{cor:predictive_sufficiency}]
Since $Z=\mathcal{S}(X)$ is a deterministic function of $X$, we have
\begin{equation}
    I(Y;Z\mid X)=0.
\end{equation}
Using the chain rule for mutual information,
\begin{equation}
    I(Y;X,Z)
    =
    I(Y;Z)+I(Y;X\mid Z)
\end{equation}
and also
\begin{equation}
    I(Y;X,Z)
    =
    I(Y;X)+I(Y;Z\mid X).
\end{equation}
Because $I(Y;Z\mid X)=0$, it follows that
\begin{equation}
    I(Y;X)
    =
    I(Y;Z)+I(Y;X\mid Z).
\end{equation}
The quantity $I(Y;X)$ is fixed by the data distribution and does not depend on the selector $\mathcal{S}$.
Therefore, minimizing $I(Y;X\mid Z)$ over selectors is equivalent to maximizing $I(Y;Z)$:
\begin{equation}
    \min_{\mathcal{S}:|\mathcal{S}(X)|\le K}
    I(Y;X\mid Z)
    \Longleftrightarrow
    \max_{\mathcal{S}:|\mathcal{S}(X)|\le K}
    I(Y;Z).
\end{equation}
By Theorem~1, $I(Y;X\mid Z)$ is equal to the expected posterior KL divergence and to the excess Bayes risk under log-loss.
Thus,
\begin{equation}
    \min_{\mathcal{S}:|\mathcal{S}(X)|\le K}
    \mathbb{E}
    \left[
    D_{\mathrm{KL}}
    \left(
    P(Y\mid X)
    \,\|\,
    P(Y\mid \mathcal{S}(X))
    \right)
    \right]
    \Longleftrightarrow
    \max_{\mathcal{S}:|\mathcal{S}(X)|\le K}
    I(Y;\mathcal{S}(X)).
\end{equation}
This completes the proof.
\end{proof}

The ideal predictively sufficient case is reached when
\begin{equation}
    P(Y\mid X)=P(Y\mid Z),
\end{equation}
which implies
\begin{equation}
    D_{\mathrm{KL}}
    \left(
    P(Y\mid X)
    \,\|\,
    P(Y\mid Z)
    \right)
    =0,
    \qquad
    I(Y;X\mid Z)=0.
\end{equation}
In this case, the selected patch representation $Z$ preserves all predictive information about $Y$ contained in the full history $X$.

\section{Full-History Teacher Details}
\label{app:teacher_details}

The posterior preservation objective requires a reference predictive distribution conditioned on the full lookback sequence.
Since the true posterior $P(Y\mid X)$ is unavailable, we approximate it with a separately trained full history teacher model $q_T(Y\mid X)$.
To support this approximation, SPS-based models are equipped with Gaussian output heads: in addition to the point forecast, the model predicts a log-variance, so the output can be interpreted as a diagonal Gaussian predictive distribution.
For SPSNet this is native, as the seasonal and the trend branch each predict a log-variance and their variances are summed.
For the plug-in backbones, the Gaussian head reads \emph{detached} forecasts, so the probabilistic branch cannot alter the point path, and the reported MSE of a baseline is unaffected by enabling IPS.
The mean is used for standard forecasting evaluation, while the predicted log-variance is used for teacher posterior matching and IPS computation.

The teacher is a full-history reference shared by every model we compare.
Concretely, we use an iTransformer trained on the full lookback sequence, without any patch selection, and the \emph{same} teacher is reused by every student on a given dataset and horizon.
This is a deliberate design choice: IPS values are only comparable across architectures if they are measured against one common reference, and a per-student teacher would make each model's score depend on the quality of its own reference.
Formally, the teacher defines
\begin{equation}
    q_T(Y\mid X)
    =
    \mathcal{N}
    \left(
    \boldsymbol{\mu}_T(X),
    \operatorname{diag}(\boldsymbol{\sigma}_T^2(X))
    \right),
\end{equation}
where $\boldsymbol{\mu}_T(X)$ is the teacher point forecast and $\boldsymbol{\sigma}_T^2(X)$ is the teacher-predicted diagonal variance.

The selected-patch student defines
\begin{equation}
    q_\theta(Y\mid Z)
    =
    \mathcal{N}
    \left(
    \boldsymbol{\mu}_\theta(Z),
    \operatorname{diag}
    \left(
    \boldsymbol{\sigma}_\theta^2(Z)
    \right)
    \right),
\end{equation}
where $Z$ denotes the selected patch representation, $\boldsymbol{\mu}_\theta(Z)$ is the student point forecast, and $\boldsymbol{\sigma}_\theta^2(Z)$ is the student-predicted diagonal variance.
The posterior-preservation loss is the closed-form KL divergence between these two diagonal Gaussians, and is added to the student objective with weight $\lambda_{\mathrm{KL}}=1$.

The teacher is trained once per dataset and horizon, before the students that use it.
Its objective combines a supervised point forecasting loss with a Gaussian negative
log-likelihood term:
\begin{equation}
    \mathcal{L}_{T}
    =
    \mathcal{L}_{\mathrm{point}}
    \left(
    \boldsymbol{\mu}_T(X), Y
    \right)
    +
    \mathcal{L}_{\mathrm{NLL}}
    \left(
    \boldsymbol{\mu}_T(X), \boldsymbol{\sigma}_T^2(X), Y
    \right),
\end{equation}
where
\begin{equation}
    \mathcal{L}_{\mathrm{NLL}}
    =
    \frac{1}{2}
    \mathbb{E}
    \left[
    \log \boldsymbol{\sigma}_T^2(X)
    +
    \frac{(Y-\boldsymbol{\mu}_T(X))^2}{\boldsymbol{\sigma}_T^2(X)}
    \right].
\end{equation}
Since the teacher is shared, its point loss $\mathcal{L}_{\mathrm{point}}$ is its own objective, MSE, as in the official iTransformer.
The teacher is optimized with AdamW, and early stopping is based on the validation point forecasting loss, so that the teacher serves as a strong full-history forecasting reference rather than being optimized only for uncertainty calibration.

After training, the best teacher checkpoint is loaded and frozen.
Gradients are never propagated through the teacher: for each minibatch, it produces $\boldsymbol{\mu}_T(X)$ and $\boldsymbol{\sigma}_T^2(X)$ under \texttt{torch.no\_grad()}, and the student distribution $q_\theta(Y\mid Z)$ is trained to match this full-history reference through the closed-form KL divergence between diagonal Gaussians.
The same frozen teacher is used for IPS evaluation, which is what makes IPS comparable across all models reported on a given dataset and horizon.
At test time the forecasting model does not require the teacher, so it is used only as a training and evaluation reference for posterior information preservation.

\section{SPSNet Design}
\label{app:spsnet_motivation}

This section provides the architectural details and motivation for SPSNet, the lightweight MLP-based forecasting model used to evaluate SPS against benchmark models.
Given an input sequence $\mathbf{X} \in \mathbb{R}^{L \times M}$, SPSNet first applies exponential moving average (EMA) decomposition~\citep{stitsyuk2025xpatch}:
\begin{equation}
    \mathbf{X}
    =
    \mathbf{X}_{\mathrm{season}}
    +
    \mathbf{X}_{\mathrm{trend}}.
\end{equation}
The two components are then processed by separate forecasting branches.

The trend branch applies RevIN normalization~\citep{kim2021reversible} to $\mathbf{X}_{\mathrm{trend}}$ and uses an MLP forecasting head to produce $\widehat{\mathbf{Y}}_{\mathrm{trend}}$.
The seasonal branch applies SPS independently to each channel of $\mathbf{X}_{\mathrm{season}}$ and retains the $K$ selected interval tokens in temporal order.
These tokens interact through a single self-attention layer, which also attends to a context token averaged across channels.
They are then flattened and passed to another MLP forecasting head, producing $\widehat{\mathbf{Y}}_{\mathrm{season}}$.
We use GELU~\citep{hendrycks2016gaussian} as the activation function in the MLP heads.
The final prediction combines the two forecasts and refines them with a low-rank channel mixer $\operatorname{Mix}$:
\begin{equation}
    \widehat{\mathbf{Y}}
    =
    \operatorname{Mix}\big(
    \widehat{\mathbf{Y}}_{\mathrm{season}}
    +
    \widehat{\mathbf{Y}}_{\mathrm{trend}}
    \big).
\end{equation}
For posterior-preservation training and IPS evaluation, the forecasting heads are augmented to output both a mean and a log-variance, defining a diagonal Gaussian predictive distribution as described in Appendix~\ref{app:teacher_details}.
The mean output is used as the point forecast for standard MSE and MAE evaluation.

The use of EMA decomposition is motivated by the local-level state-space model, where the Kalman filter~\citep{kalman1960new} recursively updates the latent trend as
\begin{equation}
    \hat{T}_{t}
    =
    (1-K_t)\hat{T}_{t-1}
    +
    K_t x_t .
\end{equation}
In steady state, the Kalman gain converges to a constant $K^\star$, giving
\begin{equation}
    \hat{T}_{t}
    =
    (1-K^\star)\hat{T}_{t-1}
    +
    K^\star x_t .
\end{equation}
This has the same form as EMA,
\begin{equation}
    \operatorname{EMA}_{t}
    =
    (1-\alpha)\operatorname{EMA}_{t-1}
    +
    \alpha x_t,
\end{equation}
with $\alpha=K^\star$.
Thus, EMA provides a natural recursive estimator for slowly varying trend components.

RevIN is applied to the trend branch because trend dynamics are often affected by instance-wise level and scale shifts.
By normalizing each trend window and applying the inverse transformation at the output, RevIN allows the trend predictor to operate in a normalized space while preserving the original level and scale information needed for forecasting.

After trend removal, the seasonal component contains more local and recurring temporal patterns.
SPS is therefore applied to the seasonal branch, where its multi-scale candidate generation and sufficient patch selection can focus the patch budget on informative recurring intervals.
This design separates slowly varying trend dynamics from multi-scale seasonal structure: the trend branch handles non-stationary level and scale changes, while the seasonal branch uses SPS to produce a compact, information-preserving representation.

Finally, SPS is a plug-in module and is not tied to SPSNet.
In our experiments, the same selection mechanism can replace the segmentation stage of existing patch-based backbones, allowing us to evaluate whether information-preserving patch selection improves different forecasting architectures.

\section{Dataset Details}
\label{app:dataset_details}

We conduct experiments on eight real-world multivariate time series datasets to evaluate the performance of the proposed model.
The dataset summary and statistics are provided in Table \ref{tab:datasets}.
\begin{itemize}
    \item Electricity Transformer Temperature (ETT)\footnote{\url{https://github.com/zhouhaoyi/ETDataset}}: has four subsets, where ETTh1 and ETTh2 are recorded every hour, while ETTm1 and ETTm2 are recorded every 15 minutes.
    Data is collected from two different electric transformers.
    \item Weather\footnote{\url{https://www.bgc-jena.mpg.de/wetter}}: collects 21 meteorological indicators in Germany, such as humidity and air temperature, collected every 10 minutes from the Weather Station of the Max Planck Biogeochemistry Institute in 2020.
    \item Solar-energy\footnote{\url{https://www.nrel.gov/grid/solar-power-data.html}}: contains the solar power production records from 137 PV plants in 2006.
    \item Electricity\footnote{\url{https://archive.ics.uci.edu/dataset/321/electricityloaddiagrams20112014}}: describes the hourly electricity consumption data of 321 clients from 2012 to 2014.
    \item Traffic\footnote{\url{https://pems.dot.ca.gov}}: records hourly road occupancy rates measured by 862 sensors on San Francisco Bay area freeways from January 2015 to December 2016.
\end{itemize}

\begin{table}[ht]
  \caption{Summary and statistics of benchmark datasets.}
  \label{tab:datasets}
  \centering
  \footnotesize
  \setlength{\tabcolsep}{4pt}
  \renewcommand{\arraystretch}{1.1}
  \begin{tabular}{ccccccp{6.0cm}}
    \toprule
    Dataset & Domain & Frequency & Lengths & Dim & Split & Description \\
    \midrule
    ETTh1 & Electricity & 1 hour  & 14,400 & 7   & 6:2:2 & 7 indicators of Power transformer 1 \\
    ETTh2 & Electricity & 1 hour  & 14,400 & 7   & 6:2:2 & 7 indicators of Power transformer 2 \\
    ETTm1 & Electricity & 15 mins & 57,600 & 7   & 6:2:2 & 7 indicators of Power transformer 1 \\
    ETTm2 & Electricity & 15 mins & 57,600 & 7   & 6:2:2 & 7 indicators of Power transformer 2 \\
    Weather & Environment & 10 mins & 52,696 & 21  & 7:1:2 & 21 meteorological indicators for the whole year 2020 \\
    Solar & Energy & 10 mins & 52,560 & 137 & 6:2:2 & Solar production records from 137 PV plants \\
    Electricity & Electricity & 1 hour & 26,304 & 321 & 7:1:2 & Hourly electricity consumption records of 321 clients \\
    Traffic & Traffic & 1 hour & 17,544 & 862 & 7:1:2 & Hourly road occupancy rates measured by 862 sensors \\
    \bottomrule
  \end{tabular}
\end{table}

\section{Implementation Details}
\label{app:implementation_details}

All experiments are implemented in PyTorch~\citep{paszke2019pytorch} and conducted on a single NVIDIA RTX PRO 5000 GPU.
For the reproduced baselines, we use their official repository implementations and preserve the original architectural configurations whenever possible.

Following the evaluation settings of TFB~\citep{qiu2024tfb} and TSFM-Bench~\citep{li2025tsfm}, we do not use the ``Drop Last'' trick to ensure a fair comparison.
Accordingly, we re-run TimeMixer~\citep{wang2024timemixer} and TimeKAN~\citep{huang2025timekan} under the same architectural configurations but without the ``Drop Last'' setting.

We use a unified lookback length of $L=96$ across all experiments.
To ensure consistency under this setting, we re-run PatchTST~\citep{yuqietal2023patch}, TimeMixer~\citep{wang2024timemixer}, PatchMLP~\citep{tang2025unlocking}, TimeKAN~\citep{huang2025timekan}, SRSNet~\citep{wu2025srsnet}, and TimeMosaic~\citep{ding2026timemosaic} using their official implementations.
For iTransformer~\citep{liu2024itransformer}, we report the results from the official paper because its experimental setting matches ours and it does not use the ``Drop Last'' trick.

We use the AdamW optimizer~\citep{loshchilov2018decoupled}.
The learning rate is set to $10^{-3}$ for large datasets, including Solar, Electricity, and Traffic, and to $10^{-4}$ for the remaining datasets, including ETT and Weather.
The batch size is set to $64$ by default and is halved only when necessary due to memory constraints.
In practice, this adjustment is required only for TimeMosaic on large datasets.

For SPS-based experiments, we set the candidate patch budget to $N=80$ and the selected patch budget to $K=10$.
This gives SPS a smaller retained patch budget than standard fixed-patching baselines while still allowing selection from a sufficiently rich candidate set.
For a fixed-patching model with patch length $P$ and stride $r$, the number of generated patches is
\begin{equation}
    N_{\mathrm{fixed}}
    =
    \left\lfloor
    \frac{L-P}{r}
    \right\rfloor
    +1.
\end{equation}
Thus, with lookback length $L=96$, patch length $P=16$, and stride $r=8$, fixed-patching methods generate and retain all $N=11$ patches.
In contrast, SPS explicitly separates candidate generation from patch retention.
For SRSNet, we follow the official candidate construction setting with patch length $P=16$ and stride $r=1$, which produces $N=81$ candidates and selects $K=11$ patches.
SPS uses a comparable candidate budget of $N=80$ candidates but retains only $K=10$ selected patches.

We also report the standard deviation of SPSNet performance over five runs with random seeds $\{2022, 2023, 2024, 2025, 2026\}$ in Table~\ref{tab:spsnet_std}.
The results show that SPSNet achieves stable performance across different random seeds.

\begin{table}[ht]
\scriptsize
\caption{Robustness of SPSNet performance.
Mean $\pm$ standard deviation over five runs with random seeds $\{ 2022,2023,2024,2025,2026 \}$.}
\label{tab:spsnet_std}
\centering
\setlength{\tabcolsep}{2.2pt}
\renewcommand{\arraystretch}{1.08}
\providecommand{\vsep}{@{\hspace{3pt}\vrule\hspace{3pt}}}

\resizebox{\textwidth}{!}{
\begin{tabular}{
c
\vsep ccc
\vsep ccc
\vsep ccc
}
\toprule
Datasets
& \multicolumn{3}{c\vsep}{ETTh1}
& \multicolumn{3}{c\vsep}{ETTh2}
& \multicolumn{3}{c}{ETTm1} \\
\midrule
Horizon
& MSE & MAE & IPS
& MSE & MAE & IPS
& MSE & MAE & IPS \\
\midrule

96
& 0.381$\pm$0.002 & 0.392$\pm$0.001 & 0.0614$\pm$0.007
& 0.288$\pm$0.001 & 0.338$\pm$0.001 & 0.1892$\pm$0.005
& 0.311$\pm$0.002 & 0.348$\pm$0.002 & 0.1918$\pm$0.003 \\

192
& 0.431$\pm$0.003 & 0.425$\pm$0.001 & 0.0695$\pm$0.002
& 0.367$\pm$0.001 & 0.387$\pm$0.000 & 0.1275$\pm$0.005
& 0.351$\pm$0.002 & 0.369$\pm$0.001 & 0.2420$\pm$0.003 \\

336
& 0.468$\pm$0.003 & 0.444$\pm$0.002 & 0.1007$\pm$0.004
& 0.411$\pm$0.005 & 0.422$\pm$0.002 & 0.1504$\pm$0.004
& 0.388$\pm$0.001 & 0.394$\pm$0.001 & 0.2443$\pm$0.002 \\

720
& 0.471$\pm$0.010 & 0.461$\pm$0.004 & 0.1803$\pm$0.027
& 0.418$\pm$0.005 & 0.436$\pm$0.005 & 0.2706$\pm$0.026
& 0.445$\pm$0.006 & 0.429$\pm$0.002 & 0.2463$\pm$0.001 \\

\midrule

Datasets
& \multicolumn{3}{c\vsep}{ETTm2}
& \multicolumn{3}{c\vsep}{Weather}
& \multicolumn{3}{c}{Solar} \\
\midrule
Horizon
& MSE & MAE & IPS
& MSE & MAE & IPS
& MSE & MAE & IPS \\
\midrule

96
& 0.171$\pm$0.001 & 0.252$\pm$0.000 & 0.2038$\pm$0.002
& 0.166$\pm$0.002 & 0.206$\pm$0.003 & 0.1849$\pm$0.005
& 0.174$\pm$0.005 & 0.206$\pm$0.005 & 0.2039$\pm$0.005 \\

192
& 0.239$\pm$0.002 & 0.296$\pm$0.001 & 0.1623$\pm$0.005
& 0.214$\pm$0.001 & 0.246$\pm$0.001 & 0.1634$\pm$0.004
& 0.192$\pm$0.005 & 0.212$\pm$0.004 & 0.1901$\pm$0.016 \\

336
& 0.301$\pm$0.001 & 0.336$\pm$0.000 & 0.1353$\pm$0.001
& 0.272$\pm$0.001 & 0.288$\pm$0.002 & 0.1870$\pm$0.003
& 0.205$\pm$0.014 & 0.229$\pm$0.010 & 0.1834$\pm$0.024 \\

720
& 0.397$\pm$0.001 & 0.392$\pm$0.001 & 0.1451$\pm$0.001
& 0.354$\pm$0.002 & 0.342$\pm$0.001 & 0.2219$\pm$0.006
& 0.210$\pm$0.004 & 0.237$\pm$0.004 & 0.2428$\pm$0.018 \\

\midrule

Datasets
& \multicolumn{3}{c\vsep}{Electricity}
& \multicolumn{3}{c\vsep}{Traffic} \\
\midrule
Horizon
& MSE & MAE & IPS
& MSE & MAE & IPS \\
\midrule

96
& 0.152$\pm$0.002 & 0.241$\pm$0.001 & 0.1577$\pm$0.001
& 0.448$\pm$0.006 & 0.270$\pm$0.002 & 0.3079$\pm$0.010 \\

192
& 0.170$\pm$0.003 & 0.257$\pm$0.002 & 0.2200$\pm$0.004
& 0.461$\pm$0.008 & 0.273$\pm$0.001 & 0.2828$\pm$0.005 \\

336
& 0.183$\pm$0.003 & 0.273$\pm$0.002 & 0.2059$\pm$0.004
& 0.467$\pm$0.004 & 0.283$\pm$0.002 & 0.2428$\pm$0.004 \\

720
& 0.220$\pm$0.003 & 0.305$\pm$0.002 & 0.2256$\pm$0.007
& 0.489$\pm$0.003 & 0.290$\pm$0.001 & 0.0718$\pm$0.003 \\

\bottomrule
\end{tabular}
}
\end{table}

\section{SPS with Patch-Based Backbones}
\label{app:sps_backbones}

To evaluate whether SPS is effective beyond SPSNet, we integrate the SPS module into several existing patch-based forecasting backbones.
Specifically, SPS replaces the original fixed patching or segmentation stage while preserving the remaining backbone architecture.
This setup allows us to isolate the effect of information-preserving patch selection across different forecasting models.

Detailed results are reported in Table~\ref{tab:sps_backbone}.
Across backbones, SPS improves information preservation and often improves forecasting accuracy, showing that the proposed selection mechanism is not tied to a specific architecture.
Across all 8 datasets, SPS improves MSE by 2.93\%, MAE by 4.10\%, and IPS by 61.77\%.

\begin{table}[ht]
\scriptsize
\caption{Averaged results of SPS across different backbones.}
\label{tab:sps_backbone}
\centering
\setlength{\tabcolsep}{2.2pt}
\renewcommand{\arraystretch}{1.08}
\providecommand{\vsep}{@{\hspace{3pt}\vrule\hspace{3pt}}}
\providecommand{\best}[1]{\textcolor{red}{\textbf{#1}}}

\resizebox{\textwidth}{!}{
\begin{tabular}{
c
\vsep ccc
\vsep ccc
\vsep ccc
\vsep ccc
}
\toprule
Datasets
& \multicolumn{3}{c\vsep}{ETTh1}
& \multicolumn{3}{c\vsep}{ETTh2}
& \multicolumn{3}{c\vsep}{ETTm1}
& \multicolumn{3}{c}{ETTm2} \\
\midrule
Metrics
& MSE & MAE & IPS
& MSE & MAE & IPS
& MSE & MAE & IPS
& MSE & MAE & IPS \\
\midrule

SRSNet
& \best{0.450} & 0.435 & 0.5148
& 0.372 & 0.399 & 3.7434
& \best{0.388} & 0.401 & 0.7597
& 0.279 & 0.325 & 2.6402 \\

+ SPS
& 0.453 & \best{0.432} & \best{0.2309}
& \best{0.366} & \best{0.390} & \best{0.8177}
& 0.391 & \best{0.389} & \best{0.4016}
& \best{0.274} & \best{0.317} & \best{0.6377} \\

Improve
& \textbf{-0.67\%} & \textbf{+0.69\%} & \textbf{+55.15\%}
& \textbf{+1.61\%} & \textbf{+2.26\%} & \textbf{+78.16\%}
& \textbf{-0.77\%} & \textbf{+2.99\%} & \textbf{+47.14\%}
& \textbf{+1.79\%} & \textbf{+2.46\%} & \textbf{+75.85\%} \\

\midrule

PatchMLP
& 0.469 & 0.452 & 0.5240
& 0.404 & 0.423 & 3.3011
& 0.398 & 0.405 & 0.7714
& 0.294 & 0.333 & 2.7359 \\

+ SPS
& \best{0.440} & \best{0.429} & \best{0.2172}
& \best{0.361} & \best{0.385} & \best{0.6586}
& \best{0.357} & \best{0.369} & \best{0.3832}
& \best{0.273} & \best{0.316} & \best{0.5981} \\

Improve
& \textbf{+6.18\%} & \textbf{+5.09\%} & \textbf{+58.55\%}
& \textbf{+10.64\%} & \textbf{+8.98\%} & \textbf{+80.05\%}
& \textbf{+10.30\%} & \textbf{+8.89\%} & \textbf{+50.32\%}
& \textbf{+7.14\%} & \textbf{+5.11\%} & \textbf{+78.14\%} \\

\midrule

PatchTST
& \best{0.441} & 0.435 & 0.5034
& 0.383 & 0.406 & 3.3441
& 0.378 & 0.395 & 0.7229
& 0.285 & 0.329 & 2.3596 \\

+ SPS
& 0.442 & \best{0.434} & \best{0.1994}
& \best{0.374} & \best{0.399} & \best{0.6325}
& \best{0.367} & \best{0.382} & \best{0.4016}
& \best{0.272} & \best{0.316} & \best{0.6685} \\

Improve
& \textbf{-0.23\%} & \textbf{+0.23\%} & \textbf{+60.39\%}
& \textbf{+2.35\%} & \textbf{+1.72\%} & \textbf{+81.09\%}
& \textbf{+2.91\%} & \textbf{+3.29\%} & \textbf{+44.45\%}
& \textbf{+4.56\%} & \textbf{+3.95\%} & \textbf{+71.67\%} \\

\midrule

Datasets
& \multicolumn{3}{c\vsep}{Weather}
& \multicolumn{3}{c\vsep}{Solar}
& \multicolumn{3}{c\vsep}{Electricity}
& \multicolumn{3}{c}{Traffic} \\
\midrule
Metrics
& MSE & MAE & IPS
& MSE & MAE & IPS
& MSE & MAE & IPS
& MSE & MAE & IPS  \\
\midrule

SRSNet
& 0.261 & 0.282 & 3.2484
& 0.260 & 0.284 & 2.3988
& 0.193 & 0.279 & 0.9968
& 0.497 & 0.315 & 8.1137 \\

+ SPS
& \best{0.245} & \best{0.265} & \best{1.3232}
& \best{0.259} & \best{0.277} & \best{0.7523}
& \best{0.190} & \best{0.273} & \best{0.4198}
& \best{0.495} & \best{0.301} & \best{0.8063} \\

Improve
& \textbf{+6.13\%} & \textbf{+6.03\%} & \textbf{+59.27\%}
& \textbf{+0.38\%} & \textbf{+2.46\%} & \textbf{+68.64\%}
& \textbf{+1.55\%} & \textbf{+2.15\%} & \textbf{+57.89\%}
& \textbf{+0.40\%} & \textbf{+4.44\%} & \textbf{+90.06\%} \\

\midrule

PatchMLP
& 0.252 & 0.279 & 2.3813
& 0.258 & 0.288 & 2.4189
& 0.193 & 0.287 & 1.0050
& 0.493 & 0.333 & 11.4062 \\

+ SPS
& \best{0.236} & \best{0.260} & \best{1.2509}
& \best{0.252} & \best{0.243} & \best{1.2954}
& \best{0.185} & \best{0.279} & \best{0.4471}
& \best{0.482} & \best{0.301} & \best{1.5854} \\

Improve
& \textbf{+6.35\%} & \textbf{+6.81\%} & \textbf{+47.47\%}
& \textbf{+2.33\%} & \textbf{+15.63\%} & \textbf{+46.45\%}
& \textbf{+4.15\%} & \textbf{+2.79\%} & \textbf{+55.51\%}
& \textbf{+2.23\%} & \textbf{+9.61\%} & \textbf{+86.10\%} \\

\midrule

PatchTST
& 0.248 & 0.275 & 1.9133
& \best{0.224} & \best{0.261} & 2.4266
& 0.183 & 0.273 & 0.9874
& 0.515 & 0.291 & 3.3374 \\

+ SPS
& \best{0.242} & \best{0.268} & \best{1.1893}
& 0.231 & 0.264 & \best{1.4319}
& \best{0.182} & \best{0.271} & \best{0.5638}
& \best{0.509} & \best{0.289} & \best{1.0574} \\

Improve
& \textbf{+2.42\%} & \textbf{+2.55\%} & \textbf{+37.84\%}
& \textbf{-3.13\%} & \textbf{-1.15\%} & \textbf{+40.99\%}
& \textbf{+0.55\%} & \textbf{+0.73\%} & \textbf{+42.90\%}
& \textbf{+1.17\%} & \textbf{+0.69\%} & \textbf{+68.32\%} \\

\bottomrule

\end{tabular}
}
\end{table}

We also address the potential circularity of evaluating SPS with the proposed IPS metric.
Since SPS is explicitly trained with a posterior-preservation objective related to the KL divergence measured by IPS, comparing methods only by IPS would be insufficient.
Therefore, we report IPS together with MSE and MAE to verify whether improved information preservation is accompanied by competitive forecasting accuracy.

To control for potential bias in the IPS evaluation, we conduct an additional experiment in which patch-based baselines are trained with the same KL regularization term used by SPS.
Specifically, we evaluate SRSNet+KL, PatchMLP+KL, and PatchTST+KL, trained with
\begin{equation}
    \mathcal{L}
    =
    \mathcal{L}_{\mathrm{point}}
    +
    \mathcal{L}_{\mathrm{KL}},
\end{equation}
where $\mathcal{L}_{\mathrm{KL}}$ is the same posterior-preservation term used in the SPS objective.
We then compare these KL-regularized baselines with their SPS-enhanced counterparts in Table~\ref{tab:kl_vs_sps}.

\begin{table}[ht]
\scriptsize
\caption{Averaged results of KL and SPS improvements across different backbones.}
\label{tab:kl_vs_sps}
\centering
\setlength{\tabcolsep}{2.2pt}
\renewcommand{\arraystretch}{1.08}
\providecommand{\vsep}{@{\hspace{3pt}\vrule\hspace{3pt}}}
\providecommand{\best}[1]{\textcolor{red}{\textbf{#1}}}

\resizebox{\textwidth}{!}{
\begin{tabular}{
c
\vsep ccc
\vsep ccc
\vsep ccc
\vsep ccc
\vsep ccc
}
\toprule
Datasets
& \multicolumn{3}{c\vsep}{ETTh1}
& \multicolumn{3}{c\vsep}{ETTh2}
& \multicolumn{3}{c\vsep}{ETTm1}
& \multicolumn{3}{c\vsep}{ETTm2}
& \multicolumn{3}{c}{Weather} \\
\midrule
Metrics
& MSE & MAE & IPS
& MSE & MAE & IPS
& MSE & MAE & IPS
& MSE & MAE & IPS 
& MSE & MAE & IPS \\
\midrule

SRSNet
& \best{0.450} & 0.435 & 0.5148
& 0.372 & 0.399 & 3.7434
& 0.388 & 0.401 & 0.7597
& 0.279 & 0.325 & 2.6402
& 0.261 & 0.282 & 3.2484 \\

+ KL
& 0.454 & 0.439 & 0.2959
& 0.374 & 0.402 & 0.9212
& \best{0.384} & 0.397 & 0.4294
& 0.276 & 0.321 & 0.7026
& 0.246 & 0.273 & 1.8075 \\

KL Imp
& \textbf{-0.89\%} & \textbf{-0.92\%} & \textbf{+42.52\%}
& \textbf{-0.54\%} & \textbf{-0.75\%} & \textbf{+75.39\%}
& \textbf{+1.03\%} & \textbf{+1.00\%} & \textbf{+43.48\%}
& \textbf{+1.08\%} & \textbf{+1.23\%} & \textbf{+73.39\%}
& \textbf{+5.75\%} & \textbf{+3.19\%} & \textbf{+44.36\%} \\

+ SPS
& 0.453 & \best{0.432} & \best{0.2309}
& \best{0.366} & \best{0.390} & \best{0.8177}
& 0.391 & \best{0.389} & \best{0.4016}
& \best{0.274} & \best{0.317} & \best{0.6377}
& \best{0.245} & \best{0.265} & \best{1.3232} \\

Imp over KL
& \textbf{+0.22\%} & \textbf{+1.59\%} & \textbf{+21.97\%}
& \textbf{+2.14\%} & \textbf{+2.99\%} & \textbf{+11.24\%}
& \textbf{-1.82\%} & \textbf{+2.02\%} & \textbf{+6.47\%}
& \textbf{+0.72\%} & \textbf{+1.25\%} & \textbf{+9.24\%}
& \textbf{+0.41\%} & \textbf{+2.93\%} & \textbf{+26.79\%} \\

\midrule

PatchMLP
& 0.469 & 0.452 & 0.5240
& 0.404 & 0.423 & 3.3011
& 0.398 & 0.405 & 0.7714
& 0.294 & 0.333 & 2.7359
& 0.252 & 0.279 & 2.3813 \\

+ KL
& 0.457 & 0.444 & 0.3013
& 0.384 & 0.408 & 0.9377
& 0.389 & 0.397 & 0.4174
& 0.279 & 0.324 & 0.7097
& 0.242 & 0.271 & 1.7599 \\

KL Imp
& \textbf{+2.56\%} & \textbf{+1.77\%} & \textbf{+42.50\%}
& \textbf{+4.95\%} & \textbf{+3.55\%} & \textbf{+71.59\%}
& \textbf{+2.26\%} & \textbf{+1.98\%} & \textbf{+45.89\%}
& \textbf{+5.10\%} & \textbf{+2.70\%} & \textbf{+74.06\%}
& \textbf{+3.97\%} & \textbf{+2.87\%} & \textbf{+26.09\%} \\

+ SPS
& \best{0.440} & \best{0.429} & \best{0.2172}
& \best{0.361} & \best{0.385} & \best{0.6586}
& \best{0.357} & \best{0.369} & \best{0.3832}
& \best{0.273} & \best{0.316} & \best{0.5981}
& \best{0.236} & \best{0.260} & \best{1.2509} \\

Imp over KL
& \textbf{+3.72\%} & \textbf{+3.38\%} & \textbf{+27.91\%}
& \textbf{+5.99\%} & \textbf{+5.64\%} & \textbf{+29.76\%}
& \textbf{+8.23\%} & \textbf{+7.05\%} & \textbf{+8.19\%}
& \textbf{+2.15\%} & \textbf{+2.47\%} & \textbf{+15.72\%}
& \textbf{+2.48\%} & \textbf{+4.06\%} & \textbf{+28.92\%} \\

\midrule

PatchTST
& 0.441 & 0.435 & 0.5034
& 0.383 & 0.406 & 3.3441
& 0.378 & 0.395 & 0.7229
& 0.285 & 0.329 & 2.3596
& 0.248 & 0.275 & 1.9133 \\

+ KL
& \best{0.438} & \best{0.432} & 0.2524
& \best{0.374} & 0.401 & 0.8847
& 0.373 & 0.388 & \best{0.3813}
& 0.279 & 0.323 & 0.7075
& 0.247 & 0.271 & 1.4194 \\

KL Imp
& \textbf{+0.68\%} & \textbf{+0.69\%} & \textbf{+49.86\%}
& \textbf{+2.35\%} & \textbf{+1.23\%} & \textbf{+73.54\%}
& \textbf{+1.32\%} & \textbf{+1.77\%} & \textbf{+47.25\%}
& \textbf{+2.11\%} & \textbf{+1.82\%} & \textbf{+70.02\%}
& \textbf{+0.40\%} & \textbf{+1.45\%} & \textbf{+25.81\%} \\

+ SPS
& 0.442 & 0.434 & \best{0.1994}
& \best{0.374} & \best{0.399} & \best{0.6325}
& \best{0.367} & \best{0.382} & 0.4016
& \best{0.272} & \best{0.316} & \best{0.6685}
& \best{0.242} & \best{0.268} & \best{1.1893} \\

Imp over KL
& \textbf{-0.91\%} & \textbf{-0.46\%} & \textbf{+21.00\%}
& \textbf{+0.00\%} & \textbf{+0.50\%} & \textbf{+28.51\%}
& \textbf{+1.61\%} & \textbf{+1.55\%} & \textbf{-5.32\%}
& \textbf{+2.51\%} & \textbf{+2.17\%} & \textbf{+5.51\%}
& \textbf{+2.02\%} & \textbf{+1.11\%} & \textbf{+16.21\%} \\

\bottomrule
\end{tabular}
}
\end{table}

The KL term itself improves the baseline models even without SPS: averaged over the five datasets and three backbones, KL regularization improves MSE by 2.14\%, MAE by 1.57\%, and IPS by 53.72\% over the original backbones, indicating that posterior preservation is useful beyond IPS evaluation.
However, SPS still improves both forecasting accuracy and information preservation under this controlled setting, where the baselines are trained with the same KL regularization: SPS-enhanced variants further improve MSE by 2.55\%, MAE by 2.55\%, and IPS by 16.81\% over their KL-regularized counterparts.
This shows that the gains come not only from the KL objective, but also from the proposed SPS mechanism.

\section{Ablation Studies}
\label{app:ablation}

We conduct ablation studies to evaluate the contribution of the main SPS components.
Specifically, we consider four variants.
First, \textit{w/o Alignment Loss} removes the alignment penalty by setting $\lambda_{\mathrm{align}}=0$.
Second, \textit{w/o KL Loss} removes the posterior-preservation objective by setting $\lambda_{\mathrm{KL}}=0$.
Third, \textit{w/o Annealing Epochs} disables gradual keep-ratio annealing by setting the number of annealing epochs to $E_{\mathrm{anneal}}=1$.
Finally, \textit{w/o Candidate Selection} removes the selection bottleneck by setting the selected patch budget $K$ equal to the candidate budget $N$.

The averaged ablation results are reported in Table~\ref{tab:ablation}.
Overall, the full SPSNet achieves the best performance across datasets and metrics, showing that the proposed components work together to improve both forecasting accuracy and information preservation.
Removing the KL loss causes a large increase in IPS, confirming that the posterior-preservation objective is essential for learning representations that match the full-history predictive distribution.
Removing the alignment loss also weakens IPS, indicating that aligning soft retention weights with the hard top-$K$ decision stabilizes selection.
The variant without annealing performs competitively on some datasets, but is less stable overall, supporting the use of gradual keep-ratio annealing.

The \textit{w/o Candidate Selection} variant produces results close to the full model because it uses all $N=80$ candidate tokens, effectively removing the compression bottleneck.
However, this comes at the cost of higher runtime and memory usage, since the downstream module must process the full candidate set instead of the compact $K$-token representation.
Thus, candidate selection is important not only for accuracy, but also for achieving the intended efficiency benefit of SPS.
Overall, the ablation results support the design of SPS: effective patch selection benefits from posterior preservation, soft-to-hard alignment, annealing, and an explicit selection bottleneck.

\begin{table}[ht]
\scriptsize
\caption{Averaged results of Ablation Studies of key components in SPS.}
\label{tab:ablation}
\centering
\setlength{\tabcolsep}{2.2pt}
\renewcommand{\arraystretch}{1.08}
\providecommand{\vsep}{@{\hspace{3pt}\vrule\hspace{3pt}}}
\providecommand{\best}[1]{\textcolor{red}{\textbf{#1}}}
\providecommand{\second}[1]{\textcolor{blue}{\uline{#1}}}

\resizebox{\textwidth}{!}{
\begin{tabular}{
c
\vsep ccc
\vsep ccc
\vsep ccc
\vsep ccc
\vsep ccc
}
\toprule
Datasets
& \multicolumn{3}{c\vsep}{ETTh1}
& \multicolumn{3}{c\vsep}{ETTh2}
& \multicolumn{3}{c\vsep}{ETTm1}
& \multicolumn{3}{c\vsep}{ETTm2}
& \multicolumn{3}{c}{Weather} \\
\midrule
Metrics
& MSE & MAE & IPS
& MSE & MAE & IPS
& MSE & MAE & IPS
& MSE & MAE & IPS 
& MSE & MAE & IPS \\
\midrule

w/o Alignment Loss
& 0.456	& 0.440	& 0.1390
& 0.377	& 0.405	& 0.2274
& 0.391	& 0.388	& 0.2629
& 0.281	& 0.325	& 0.1808
& 0.266	& 0.286	& 0.1975 \\
\midrule
w/o KL Loss
& 0.443	& 0.432	& 0.4630
& 0.377	& 0.400	& 0.6872
& 0.391	& 0.388	& 0.6428
& 0.283	& 0.327	& 0.7146
& 0.258	& 0.275	& 0.8431 \\
\midrule
w/o Annealing Epochs
& 0.444	& 0.432	& 0.1279
& 0.374	& 0.401	& 0.2192
& 0.387	& 0.386	& 0.2635
& 0.281	& 0.324	& 0.1827
& 0.282	& 0.276	& 0.2250 \\
\midrule
w/o Candidate Selection
& 0.441	& 0.431	& 0.1285
& 0.375	& 0.402	& 0.2275
& 0.386	& 0.388	& 0.2543
& 0.279	& 0.322	& 0.1954
& 0.253	& 0.273	& 0.2208 \\
\midrule
SPSNet
& \best{0.439}	& \best{0.430}	& \best{0.0977}
& \best{0.371}	& \best{0.396}	& \best{0.1748}
& \best{0.373}	& \best{0.385}	& \best{0.2239}
& \best{0.277}	& \best{0.319}	& \best{0.1555}
& \best{0.252}	& \best{0.271}	& \best{0.1226} \\

\bottomrule
\end{tabular}
}
\end{table}

\section{Hyperparameter Sensitivity}
\label{app:sensitivity}

We analyze the sensitivity of SPSNet to four key hyperparameters: the candidate patch budget $N\in\{40,60,80,100\}$, the selected patch budget $K\in\{5,10,15,20\}$, the KL loss weight $\lambda_{\mathrm{KL}}\in\{0.1,0.5,1,2\}$, and the alignment loss weight $\lambda_{\mathrm{align}}\in\{0.1,0.5,1,2\}$.

\begin{figure}[ht]
    \centering
    \begin{subfigure}{0.48\linewidth}
        \centering
        \includegraphics[width=\linewidth]{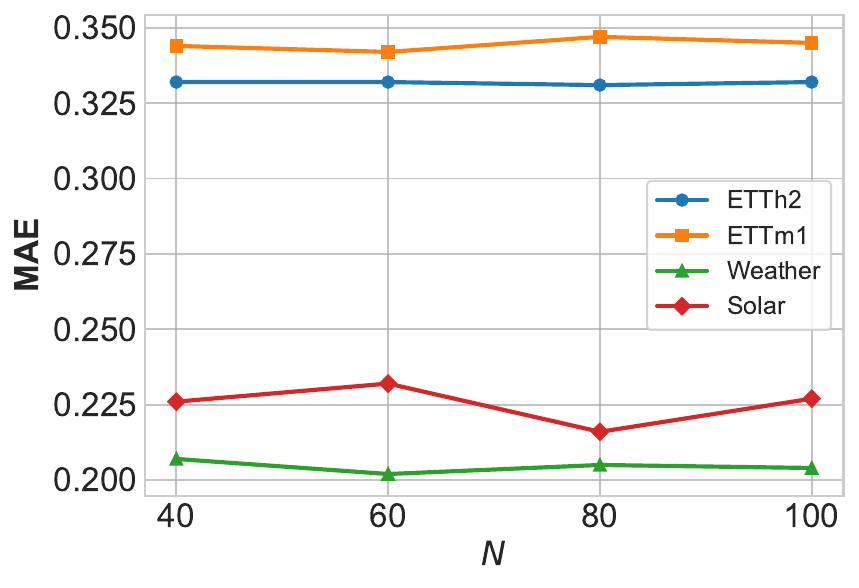}
        \caption{Candidate Patch Budget $N$}
    \end{subfigure}
    \hfill
    \begin{subfigure}{0.48\linewidth}
        \centering
        \includegraphics[width=\linewidth]{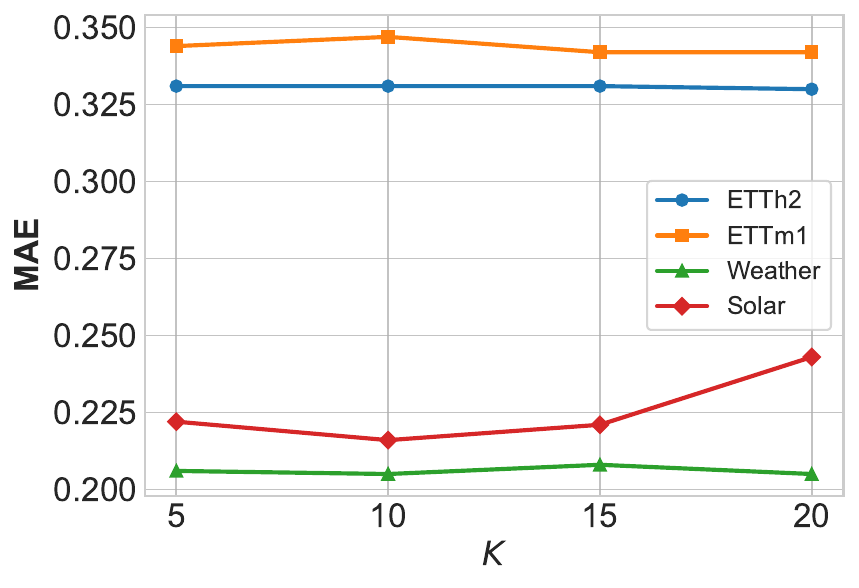}
        \caption{Selected patch Budget $K$}
    \end{subfigure}

    \vspace{0.5em}

    \begin{subfigure}{0.48\linewidth}
        \centering
        \includegraphics[width=\linewidth]{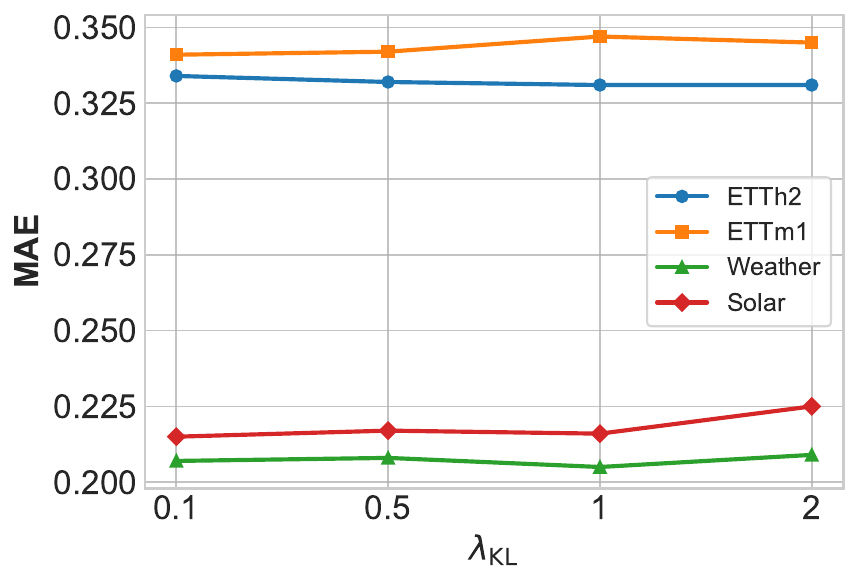}
        \caption{KL Loss Weight $\lambda_{\mathrm{KL}}$}
    \end{subfigure}
    \hfill
    \begin{subfigure}{0.48\linewidth}
        \centering
        \includegraphics[width=\linewidth]{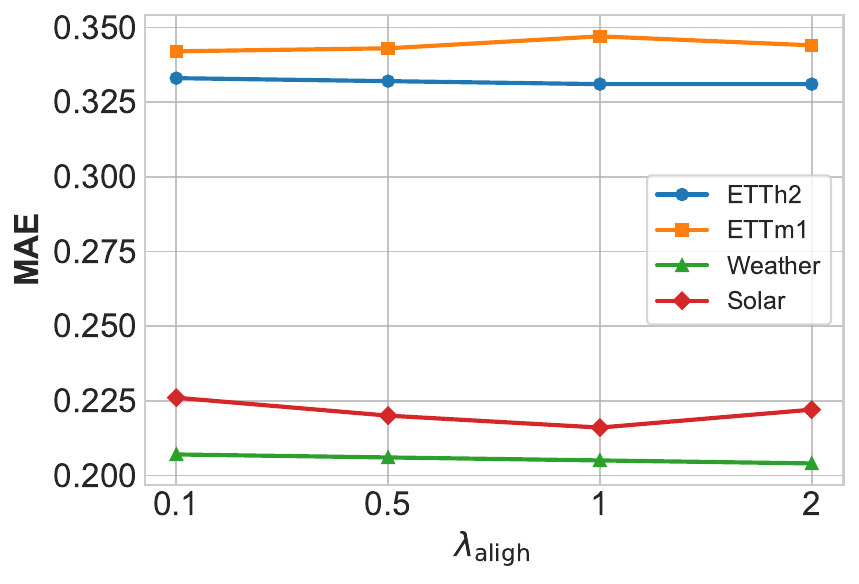}
        \caption{Alignment Loss Weight $\lambda_{\mathrm{align}}$}
    \end{subfigure}
    \caption{
    Hyperparameter sensitivity analysis of SPSNet.
    }
    \label{fig:sps_sensitivity}
\end{figure}

The results are shown in Figure~\ref{fig:sps_sensitivity}.
Overall, SPSNet remains stable across a broad range of hyperparameter values.
Changing the candidate and selected patch budgets affects the compactness--accuracy trade-off, but the model does not rely on a narrowly tuned configuration.
Similarly, varying the auxiliary loss weights produces only modest changes.
Therefore, we use unit weights for all terms in the training objective, avoiding additional loss-balancing hyperparameters.

\section{Model Efficiency}
\label{app:efficiency}

\begin{figure}[ht]
    \centering
    \begin{subfigure}{0.48\linewidth}
        \centering
        \includegraphics[width=\linewidth]{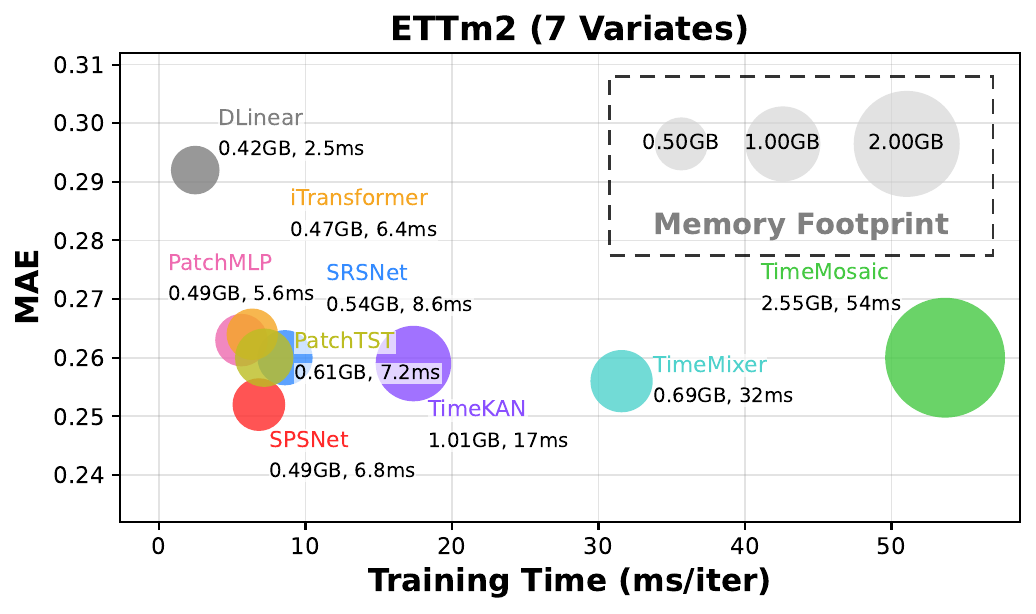}
        \caption{ETTm2, training}
    \end{subfigure}
    \hfill
    \begin{subfigure}{0.48\linewidth}
        \centering
        \includegraphics[width=\linewidth]{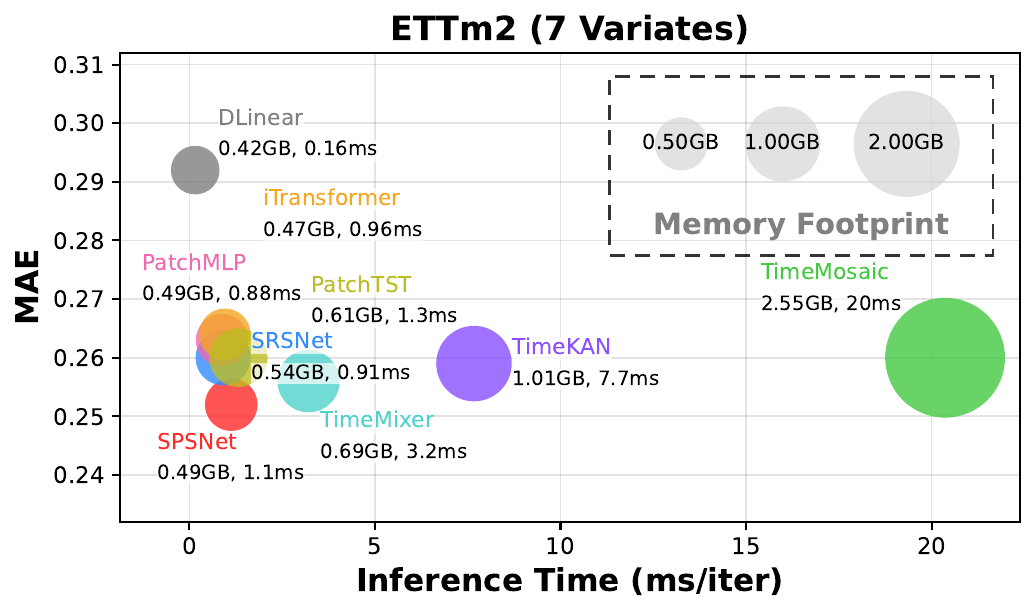}
        \caption{ETTm2, inference}
    \end{subfigure}

    \vspace{0.5em}

    \begin{subfigure}{0.48\linewidth}
        \centering
        \includegraphics[width=\linewidth]{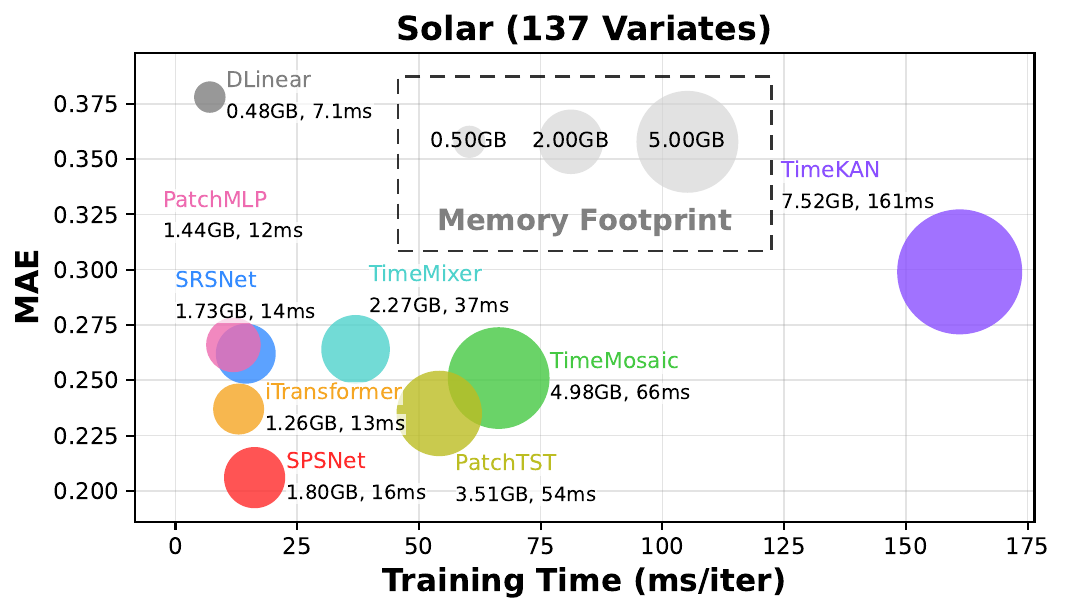}
        \caption{Solar, training}
    \end{subfigure}
    \hfill
    \begin{subfigure}{0.48\linewidth}
        \centering
        \includegraphics[width=\linewidth]{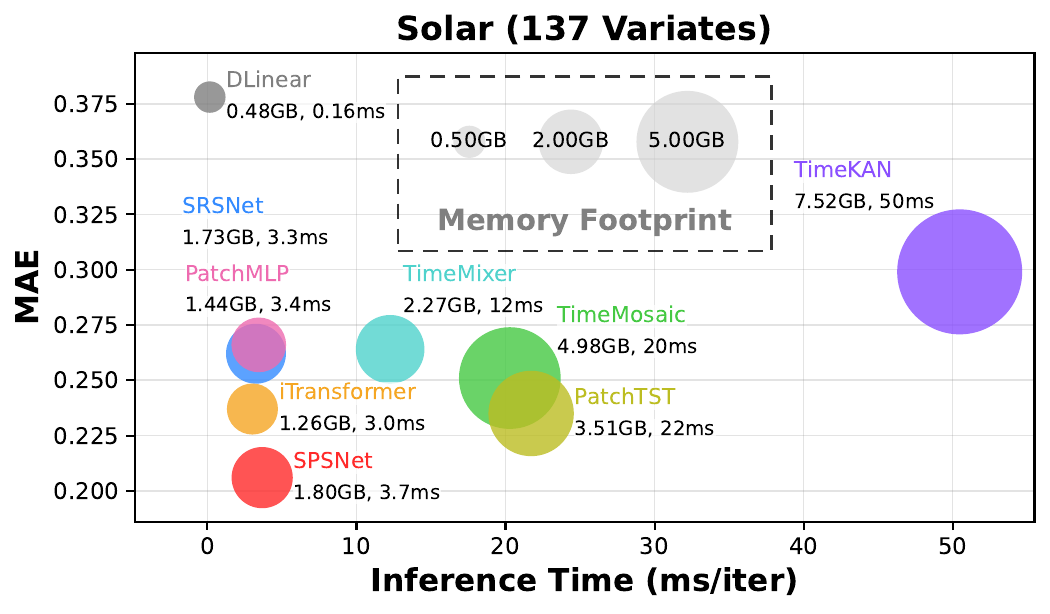}
        \caption{Solar, inference}
    \end{subfigure}

    \caption{
    Efficiency comparison of SPSNet.
    }
    \label{fig:sps_efficiency}
\end{figure}

We compare the efficiency of SPSNet with representative forecasting baselines in terms of forecasting accuracy, training time, inference time, and GPU memory footprint.
All models are run with their official implementations under the unified setting of lookback $L=96$ and horizon $H=96$, with the same batch size of 64, on a single NVIDIA RTX PRO 5000 GPU.
Training time is the wall-clock time of one training iteration (data loading, forward and backward pass, and optimizer step). 
Inference time is the latency of one forward pass on a batch of 64 samples, and memory is the peak GPU memory of the process.
Figure~\ref{fig:sps_efficiency} visualizes the trade-off between MAE and computational cost, where the bubble size denotes peak GPU memory usage.

SPSNet achieves the lowest MAE, while its training time, inference time, and memory footprint remain comparable to those of lightweight baselines and below those of recent models such as TimeMixer, TimeKAN, and TimeMosaic.
Overall, these results show that SPSNet provides a favorable trade-off between forecasting accuracy and efficiency.

\section{Full Results}
\label{app:full_results}

Table \ref{tab:main_experiment_full} demonstrates the full multivariate forecasting results following the unified lookback window $L=96$ for all datasets.

Since some baselines were originally designed to capture longer dependencies using a longer historical window (TimeMosaic, SRSNet, PatchTST), we conducted an additional experiment with their preferred setting. Table \ref{tab:main_experiment_long_full} demonstrates the full multivariate forecasting results following the unified longer lookback window $L=336$ for all datasets. TimeMosaic and SRSNet were run with the official code and no parameter change except the lookback (originally TimeMosaic L=320, SRSNet L=512; we set L=336 for all for a direct comparison). PatchTST was run at its preferred L=336 with its original parameters, without the drop-last trick.
Under this setting, SPSNet obtains the best MAE on 8/8 datasets and the best MSE on 7/8, while retaining the smallest token budget of all compared methods: K=10 tokens (selected from N=320 candidates) vs 42 for TimeMosaic, 41 for SRSNet (N=321), and 42 for PatchTST — a 4× smaller representation.

Table \ref{tab:ips_experiment_full} demonstrates the full multivariate forecasting results following the unified lookback window $L=96$ for all datasets with the reported Information Preservation Sufficiency (IPS) metric.
The IPS evaluation is conducted on patch-based models to compare the information preservation capability of different patching strategies.

\begin{table}[th]
\caption{Full multivariate forecasting results with unified lookback window $L=96$.
Avg means the average results from all four forecasting horizons.
\textcolor{red}{\textbf{Red}} denotes the best, while \textcolor{blue}{\uline{blue}} stands for the second best.}
\label{tab:main_experiment_full}
\centering
\setlength{\tabcolsep}{2.2pt}
\renewcommand{\arraystretch}{1.1}

\newcommand{\best}[1]{\textcolor{red}{\textbf{#1}}}
\newcommand{\second}[1]{\textcolor{blue}{\uline{#1}}}
\newcommand{\vsep}{@{\hspace{3pt}\vrule\hspace{3pt}}}

\resizebox{\textwidth}{!}{
\begin{tabular}{
c\vsep c
\vsep cc
\vsep cc
\vsep cc
\vsep cc
\vsep cc
\vsep cc
\vsep cc
\vsep cc
}
\toprule
\multicolumn{2}{c\vsep}{\multirow{2}{*}{Models}}
& \multicolumn{2}{c\vsep}{\shortstack{SPSNet}}
& \multicolumn{2}{c\vsep}{\shortstack{TimeMosaic}}
& \multicolumn{2}{c\vsep}{\shortstack{SRSNet}}
& \multicolumn{2}{c\vsep}{\shortstack{TimeKAN}}
& \multicolumn{2}{c\vsep}{\shortstack{PatchMLP}}
& \multicolumn{2}{c\vsep}{\shortstack{iTransformer}}
& \multicolumn{2}{c\vsep}{\shortstack{TimeMixer}}
& \multicolumn{2}{c}{\shortstack{PatchTST}} \\
\multicolumn{2}{c\vsep}{\multirow{2}{*}{}}
& \multicolumn{2}{c\vsep}{(ours)}
& \multicolumn{2}{c\vsep}{(2026)}
& \multicolumn{2}{c\vsep}{(2025)}
& \multicolumn{2}{c\vsep}{(2025)}
& \multicolumn{2}{c\vsep}{(2025)}
& \multicolumn{2}{c\vsep}{(2024)}
& \multicolumn{2}{c\vsep}{(2024)}
& \multicolumn{2}{c}{(2023)} \\
\midrule
\multicolumn{2}{c\vsep}{Metrics}
& MSE & MAE
& MSE & MAE
& MSE & MAE
& MSE & MAE
& MSE & MAE
& MSE & MAE
& MSE & MAE
& MSE & MAE \\
\midrule

\multirow{5}{*}{\rotatebox{90}{ETTh1}}
& 96 
& 0.381 & \best{0.392} & 0.377 & 0.397 & 0.381 & \second{0.393} & \best{0.370} & 0.396 & 0.404 & 0.413 & 0.386 & 0.405 & 0.386 & 0.404 & \second{0.375} & 0.394 \\

& 192 
& 0.431 & 0.425 & 0.435 & 0.432 & 0.436 & \second{0.424} & \best{0.418} & \best{0.423} & 0.456 & 0.441 & 0.441 & 0.436 & 0.445 & 0.437 & \second{0.430} & 0.428 \\

& 336 
& 0.468 & \second{0.444} & \second{0.466} & 0.451 & 0.483 & 0.447 & \best{0.447} & \best{0.441} & 0.500 & 0.463 & 0.487 & 0.458 & 0.490 & 0.455 & 0.476 & 0.447 \\

& 720 
& \second{0.471} & \best{0.461} & 0.527 & 0.501 & 0.499 & 0.476 & \best{0.458} & \second{0.468} & 0.517 & 0.492 & 0.503 & 0.491 & 0.501 & 0.480 & 0.483 & 0.469 \\

\cmidrule{2-18}

& Avg 
& \second{0.438} & \best{0.431} & 0.451 & 0.445 & 0.450 & 0.435 & \best{0.423} & \second{0.432} & 0.469 & 0.452 & 0.454 & 0.448 & 0.456 & 0.444 & 0.441 & 0.435 \\

\midrule

\multirow{5}{*}{\rotatebox{90}{ETTh2}}
& 96 
& \second{0.288} & \best{0.338} & 0.293 & 0.343 & \best{0.287} & \second{0.339} & 0.293 & 0.342 & 0.320 & 0.364 & 0.297 & 0.349 & 0.290 & 0.343 & 0.292 & 0.342 \\

& 192 
& \second{0.367} & \best{0.387} & 0.381 & 0.398 & \best{0.366} & \second{0.388} & 0.379 & 0.394 & 0.396 & 0.413 & 0.380 & 0.400 & 0.371 & 0.394 & \second{0.367} & 0.394 \\

& 336 
& \second{0.411} & \best{0.422} & 0.431 & 0.431 & \best{0.409} & \second{0.424} & 0.424 & 0.431 & 0.442 & 0.448 & 0.428 & 0.432 & 0.422 & 0.435 & 0.419 & 0.429 \\

& 720 
& \best{0.418} & \best{0.436} & 0.436 & 0.449 & \second{0.426} & \second{0.445} & 0.450 & 0.456 & 0.456 & 0.465 & 0.427 & \second{0.445} & 0.439 & 0.451 & 0.452 & 0.458 \\

\cmidrule{2-18}

& Avg 
& \best{0.371} & \best{0.396} & 0.385 & 0.405 & \second{0.372} & \second{0.399} & 0.387 & 0.406 & 0.404 & 0.423 & 0.383 & 0.407 & 0.381 & 0.406 & 0.383 & 0.406 \\

\midrule

\multirow{5}{*}{\rotatebox{90}{ETTm1}}
& 96 
& \best{0.311} & \best{0.348} & 0.327 & 0.366 & 0.329 & 0.369 & 0.327 & 0.365 & 0.332 & 0.368 & 0.334 & 0.368 & \second{0.314} & \second{0.354} & 0.316 & 0.356 \\

& 192 
& \best{0.351} & \best{0.369} & 0.373 & 0.389 & 0.365 & 0.384 & 0.360 & 0.384 & 0.374 & 0.390 & 0.377 & 0.391 & 0.370 & 0.387 & \second{0.359} & \second{0.381} \\

& 336 
& 0.388 & \best{0.394} & 0.400 & 0.409 & 0.396 & 0.406 & \best{0.381} & \second{0.400} & 0.410 & 0.413 & 0.426 & 0.420 & 0.398 & 0.407 & \second{0.384} & 0.403 \\

& 720 
& \best{0.445} & \best{0.429} & 0.465 & 0.448 & 0.461 & 0.444 & 0.454 & \second{0.440} & 0.477 & 0.448 & 0.491 & 0.459 & 0.458 & 0.444 & \second{0.452} & \second{0.440} \\

\cmidrule{2-18}

& Avg 
& \best{0.374} & \best{0.385} & 0.391 & 0.403 & 0.388 & 0.401 & 0.381 & 0.397 & 0.398 & 0.405 & 0.407 & 0.410 & 0.385 & 0.398 & \second{0.378} & \second{0.395} \\

\midrule

\multirow{5}{*}{\rotatebox{90}{ETTm2}}
& 96 
& \best{0.171} & \best{0.252} & 0.179 & 0.260 & 0.175 & 0.260 & 0.177 & 0.259 & 0.180 & 0.263 & 0.180 & 0.264 & \second{0.174} & \second{0.256} & 0.177 & 0.260 \\

& 192 
& \best{0.239} & \best{0.296} & 0.241 & 0.302 & \second{0.240} & \second{0.301} & 0.241 & 0.302 & 0.249 & 0.307 & 0.250 & 0.309 & \second{0.240} & 0.302 & 0.244 & 0.305 \\

& 336 
& 0.301 & \best{0.336} & \second{0.300} & 0.339 & 0.301 & 0.341 & 0.306 & 0.347 & 0.320 & 0.351 & 0.311 & 0.348 & \best{0.296} & \second{0.338} & 0.309 & 0.345 \\

& 720 
& \second{0.397} & \best{0.392} & 0.398 & 0.395 & 0.399 & 0.399 & 0.411 & 0.408 & 0.426 & 0.411 & 0.412 & 0.407 & \best{0.388} & \second{0.393} & 0.410 & 0.405 \\

\cmidrule{2-18}

& Avg 
& \second{0.277} & \best{0.319} & 0.280 & 0.324 & 0.279 & 0.325 & 0.284 & 0.329 & 0.294 & 0.333 & 0.288 & 0.332 & \best{0.275} & \second{0.322} & 0.285 & 0.329 \\

\midrule

\multirow{5}{*}{\rotatebox{90}{Weather}}
& 96 
& \second{0.166} & \best{0.206} & 0.175 & 0.217 & 0.183 & 0.224 & \best{0.162} & \second{0.208} & 0.168 & 0.215 & 0.174 & 0.214 & \second{0.166} & 0.212 & \second{0.166} & 0.211 \\

& 192 
& 0.214 & \best{0.246} & 0.219 & 0.255 & 0.227 & 0.260 & \best{0.207} & \second{0.249} & 0.217 & 0.257 & 0.221 & 0.254 & \second{0.209} & 0.254 & 0.212 & 0.253 \\

& 336 
& 0.272 & \best{0.288} & 0.278 & 0.296 & 0.280 & 0.298 & \best{0.263} & \second{0.290} & 0.272 & 0.296 & 0.278 & 0.296 & \second{0.265} & 0.291 & 0.268 & 0.293 \\

& 720 
& 0.354 & \best{0.342} & 0.356 & 0.348 & 0.353 & 0.346 & \best{0.340} & \second{0.343} & 0.352 & 0.347 & 0.358 & 0.347 & 0.347 & 0.347 & \second{0.344} & \second{0.343} \\

\cmidrule{2-18}

& Avg 
& 0.252 & \best{0.271} & 0.257 & 0.279 & 0.261 & 0.282 & \best{0.243} & \second{0.273} & 0.252 & 0.279 & 0.258 & 0.278 & \second{0.247} & 0.276 & 0.248 & 0.275 \\

\midrule

\multirow{5}{*}{\rotatebox{90}{Solar}}
& 96 
& \best{0.174} & \best{0.206} & 0.209 & 0.251 & 0.225 & 0.262 & 0.239 & 0.299 & 0.218 & 0.266 & 0.203 & 0.237 & 0.218 & 0.264 & \second{0.189} & \second{0.235} \\

& 192 
& \best{0.192} & \best{0.212} & 0.252 & 0.290 & 0.254 & 0.281 & 0.271 & 0.315 & 0.252 & 0.286 & 0.233 & 0.261 & 0.242 & 0.287 & \second{0.218} & \second{0.255} \\

& 336 
& \best{0.205} & \best{0.229} & 0.263 & 0.299 & 0.279 & 0.295 & 0.297 & 0.326 & 0.277 & 0.298 & 0.248 & \second{0.273} & 0.246 & 0.313 & \second{0.245} & 0.278 \\

& 720 
& \best{0.210} & \best{0.237} & 0.261 & 0.291 & 0.282 & 0.297 & 0.298 & 0.323 & 0.285 & 0.302 & 0.249 & \second{0.275} & \second{0.239} & 0.303 & 0.242 & \second{0.275} \\

\cmidrule{2-18}

& Avg 
& \best{0.195} & \best{0.221} & 0.246 & 0.283 & 0.260 & 0.284 & 0.276 & 0.316 & 0.258 & 0.288 & 0.233 & 0.262 & 0.236 & 0.292 & \second{0.224} & \second{0.261} \\

\midrule

\multirow{5}{*}{\rotatebox{90}{Electricity}}
& 96 
& \second{0.152} & \second{0.241} & 0.165 & 0.260 & 0.167 & 0.255 & 0.176 & 0.265 & 0.157 & 0.254 & \best{0.148} & \best{0.240} & 0.153 & 0.245 & 0.156 & 0.247 \\

& 192 
& 0.170 & \second{0.257} & 0.178 & 0.271 & 0.177 & 0.264 & 0.182 & 0.271 & 0.176 & 0.272 & \best{0.162} & \best{0.253} & \second{0.167} & \second{0.257} & 0.169 & 0.259 \\

& 336 
& \second{0.183} & \second{0.273} & 0.192 & 0.284 & 0.193 & 0.281 & 0.198 & 0.286 & 0.197 & 0.290 & \best{0.178} & \best{0.269} & 0.185 & 0.275 & 0.184 & 0.275 \\

& 720 
& \best{0.220} & \best{0.305} & 0.244 & 0.327 & 0.235 & 0.315 & 0.241 & 0.322 & 0.243 & 0.332 & 0.225 & 0.317 & 0.224 & \second{0.310} & \second{0.223} & \second{0.310} \\

\cmidrule{2-18}

& Avg 
& \second{0.181} & \best{0.269} & 0.195 & 0.286 & 0.193 & 0.279 & 0.199 & 0.286 & 0.193 & 0.287 & \best{0.178} & \second{0.270} & 0.182 & 0.272 & 0.183 & 0.273 \\

\midrule

\multirow{5}{*}{\rotatebox{90}{Traffic}}
& 96 
& 0.448 & \second{0.270} & \second{0.419} & 0.274 & 0.478 & 0.309 & 0.592 & 0.381 & 0.469 & 0.326 & \best{0.395} & \best{0.268} & 0.446 & 0.279 & 0.483 & 0.278 \\

& 192 
& 0.461 & \best{0.273} & 0.499 & 0.336 & 0.480 & 0.308 & 0.550 & 0.364 & 0.468 & 0.321 & \best{0.417} & \second{0.276} & \second{0.460} & 0.284 & 0.503 & 0.283 \\

& 336 
& \second{0.467} & \best{0.283} & 0.512 & 0.350 & 0.495 & 0.312 & 0.564 & 0.363 & 0.493 & 0.332 & \best{0.433} & \best{0.283} & 0.471 & 0.294 & 0.526 & \second{0.293} \\

& 720 
& \second{0.489} & \best{0.290} & 0.522 & 0.338 & 0.534 & 0.330 & 0.612 & 0.386 & 0.540 & 0.351 & \best{0.467} & \second{0.302} & 0.502 & 0.305 & 0.547 & 0.308 \\

\cmidrule{2-18}

& Avg 
& \second{0.466} & \best{0.279} & 0.488 & 0.325 & 0.497 & 0.315 & 0.580 & 0.374 & 0.493 & 0.333 & \best{0.428} & \second{0.282} & 0.470 & 0.291 & 0.515 & 0.291 \\

\midrule

\multicolumn{2}{c\vsep}{$1^{st}$ Count} & \best{11} & \best{26} & 0 & 0 & 3 & 0 & \second{9} & 2 & 0 & 0 & 7 & \second{5} & 2 & 0 & 0 & 0 \\

\bottomrule
\end{tabular}
}
\end{table}

\begin{table}[th]
\scriptsize
\caption{Full multivariate forecasting results with unified lookback window $L=336$.
Avg means the average results from all four forecasting horizons.
\textcolor{red}{\textbf{Red}} denotes the best, while \textcolor{blue}{\uline{blue}} stands for the second best.}
\label{tab:main_experiment_long_full}
\centering
\setlength{\tabcolsep}{2.2pt}
\renewcommand{\arraystretch}{1.1}

\newcommand{\best}[1]{\textcolor{red}{\textbf{#1}}}
\newcommand{\second}[1]{\textcolor{blue}{\uline{#1}}}
\newcommand{\vsep}{@{\hspace{3pt}\vrule\hspace{3pt}}}

\begin{tabular}{
c\vsep c
\vsep cc
\vsep cc
\vsep cc
\vsep cc
}
\toprule
\multicolumn{2}{c\vsep}{\multirow{2}{*}{Models}}
& \multicolumn{2}{c\vsep}{\shortstack{SPSNet}}
& \multicolumn{2}{c\vsep}{\shortstack{TimeMosaic}}
& \multicolumn{2}{c\vsep}{\shortstack{SRSNet}}
& \multicolumn{2}{c}{\shortstack{PatchTST}} \\
\multicolumn{2}{c\vsep}{\multirow{2}{*}{}}
& \multicolumn{2}{c\vsep}{(ours)}
& \multicolumn{2}{c\vsep}{(2026)}
& \multicolumn{2}{c\vsep}{(2025)}
& \multicolumn{2}{c}{(2023)} \\
\midrule
\multicolumn{2}{c\vsep}{Metrics}
& MSE & MAE
& MSE & MAE
& MSE & MAE
& MSE & MAE \\
\midrule

\multirow{5}{*}{\rotatebox{90}{ETTh1}}
& 96 
& \second{0.372} & \second{0.397} & \best{0.360} & \best{0.385} & 0.376 & 0.398 & 0.378 & 0.400 \\

& 192 
& \second{0.412} & 0.422 & \best{0.398} & \best{0.412} & \second{0.412} & \second{0.420} & 0.413 & 0.421 \\

& 336 
& \best{0.431} & \best{0.430} & 0.457 & 0.456 & \second{0.435} & \second{0.437} & 0.440 & 0.440 \\

& 720 
& \best{0.450} & \best{0.459} & \second{0.454} & \second{0.470} & 0.472 & 0.471 & 0.456 & 0.471 \\

\cmidrule{2-10}

& Avg 
& \best{0.416} & \best{0.427} & \second{0.417} & \second{0.431} & 0.424 & 0.432 & 0.422 & 0.433 \\

\midrule

\multirow{5}{*}{\rotatebox{90}{ETTh2}}
& 96 
& \second{0.282} & \second{0.339} & 0.293 & \second{0.339} & 0.292 & 0.349 & \best{0.274} & \best{0.337} \\

& 192 
& \second{0.353} & \second{0.383} & 0.359 & \best{0.382} & 0.357 & 0.390 & \best{0.348} & 0.384 \\

& 336 
& \best{0.374} & \best{0.404} & 0.387 & \second{0.408} & 0.381 & 0.412 & \second{0.377} & 0.416 \\

& 720 
& \second{0.409} & \best{0.431} & 0.428 & 0.442 & 0.451 & 0.467 & \best{0.406} & \second{0.441} \\

\cmidrule{2-10}

& Avg 
& \second{0.355} & \best{0.389} & 0.367 & \second{0.393} & 0.370 & 0.405 & \best{0.351} & 0.395 \\

\midrule

\multirow{5}{*}{\rotatebox{90}{ETTm1}}
& 96 
& \best{0.283} & \best{0.330} & 0.293 & \second{0.333} & 0.298 & 0.345 & \second{0.291} & 0.342 \\

& 192 
& \best{0.323} & \best{0.355} & 0.340 & \second{0.366} & 0.332 & 0.370 & \second{0.330} & 0.368 \\

& 336 
& \best{0.360} & \best{0.377} & 0.367 & \second{0.387} & 0.368 & 0.398 & \second{0.366} & 0.392 \\

& 720 
& \best{0.417} & \best{0.412} & 0.440 & \second{0.423} & \second{0.428} & 0.433 & \best{0.417} & \second{0.423} \\

\cmidrule{2-10}

& Avg 
& \best{0.346} & \best{0.369} & 0.360 & \second{0.377} & 0.357 & 0.387 & \second{0.351} & 0.381 \\

\midrule

\multirow{5}{*}{\rotatebox{90}{ETTm2}}
& 96 
& \best{0.161} & \best{0.245} & 0.165 & \second{0.248} & 0.173 & 0.256 & \second{0.164} & 0.254 \\

& 192 
& \best{0.219} & \best{0.285} & \second{0.234} & 0.294 & 0.237 & 0.303 & \best{0.219} & \second{0.291} \\

& 336 
& \best{0.273} & \best{0.319} & \second{0.274} & \second{0.322} & 0.279 & 0.329 & 0.276 & 0.328 \\

& 720 
& \best{0.351} & \best{0.372} & 0.368 & \second{0.382} & \second{0.365} & 0.389 & 0.368 & 0.385 \\

\cmidrule{2-10}

& Avg 
& \best{0.251} & \best{0.305} & 0.260 & \second{0.312} & 0.264 & 0.319 & \second{0.257} & 0.315 \\

\midrule

\multirow{5}{*}{\rotatebox{90}{Weather}}
& 96 
& \best{0.144} & \best{0.188} & 0.154 & \second{0.192} & 0.152 & 0.202 & \second{0.151} & 0.199 \\

& 192 
& \second{0.195} & \best{0.232} & \best{0.193} & \best{0.232} & 0.197 & 0.249 & 0.198 & \second{0.242} \\

& 336 
& \best{0.245} & \second{0.274} & \second{0.246} & \best{0.272} & 0.247 & 0.283 & 0.253 & 0.283 \\

& 720 
& 0.327 & \best{0.327} & 0.329 & \second{0.328} & \best{0.322} & 0.335 & \second{0.324} & 0.334 \\

\cmidrule{2-10}

& Avg 
& \best{0.228} & \best{0.255} & 0.231 & \second{0.256} & \second{0.230} & 0.267 & 0.232 & 0.265 \\

\midrule

\multirow{5}{*}{\rotatebox{90}{Solar}}
& 96 
& \best{0.163} & \best{0.196} & 0.200 & \second{0.226} & 0.193 & 0.240 & \second{0.190} & 0.273 \\

& 192 
& \best{0.179} & \best{0.211} & 0.225 & \second{0.240} & \second{0.204} & 0.255 & \second{0.204} & 0.302 \\

& 336 
& \best{0.196} & \best{0.222} & 0.238 & \second{0.245} & 0.214 & 0.261 & \second{0.212} & 0.293 \\

& 720 
& \best{0.212} & \best{0.225} & 0.241 & \second{0.251} & \second{0.218} & 0.265 & 0.221 & 0.310 \\

\cmidrule{2-10}

& Avg 
& \best{0.188} & \best{0.214} & 0.226 & \second{0.241} & \second{0.207} & 0.255 & \second{0.207} & 0.295 \\

\midrule

\multirow{5}{*}{\rotatebox{90}{Electricity}}
& 96 
& \best{0.129} & \best{0.220} & \second{0.139} & \second{0.236} & 0.141 & 0.238 & 0.178 & 0.268 \\

& 192 
& \best{0.146} & \best{0.236} & \second{0.155} & \second{0.250} & 0.160 & 0.257 & 0.191 & 0.283 \\

& 336 
& \best{0.164} & \best{0.256} & \second{0.172} & \second{0.266} & 0.174 & 0.270 & 0.213 & 0.304 \\

& 720 
& \best{0.204} & \best{0.290} & 0.212 & \second{0.298} & 0.214 & 0.303 & \second{0.210} & \second{0.298} \\

\cmidrule{2-10}

& Avg 
& \best{0.161} & \best{0.251} & \second{0.170} & \second{0.263} & 0.172 & 0.267 & 0.198 & 0.288 \\

\midrule

\multirow{5}{*}{\rotatebox{90}{Traffic}}
& 96 
& \best{0.376} & \best{0.245} & 0.408 & 0.274 & 0.406 & 0.285 & \second{0.379} & \second{0.271} \\

& 192 
& \best{0.392} & \best{0.258} & 0.423 & 0.280 & 0.420 & 0.294 & \second{0.394} & \second{0.277} \\

& 336 
& \best{0.401} & \best{0.269} & 0.437 & 0.285 & 0.437 & 0.302 & \second{0.404} & \second{0.281} \\

& 720 
& \best{0.441} & \best{0.289} & 0.462 & \second{0.301} & 0.453 & 0.310 & \second{0.442} & 0.302 \\

\cmidrule{2-10}

& Avg 
& \best{0.403} & \best{0.265} & 0.433 & 0.285 & 0.429 & 0.298 & \second{0.405} & \second{0.283} \\

\midrule

\multicolumn{2}{c\vsep}{$1^{st}$ Count} & \best{25} & \best{27} & 3 & \second{5} & 1 & 0 & \second{5} & 1 \\

\bottomrule
\end{tabular}

\end{table}

\begin{table}[th]
\scriptsize
\caption{Full multivariate forecasting results with unified lookback $L=96$ and reported IPS score.
Avg means the average results from all four forecasting horizons.
\textcolor{red}{\textbf{Red}} denotes the best, while \textcolor{blue}{\uline{blue}} stands for the second best.}
\label{tab:ips_experiment_full}
\centering
\setlength{\tabcolsep}{2.2pt}
\renewcommand{\arraystretch}{1.1}

\newcommand{\best}[1]{\textcolor{red}{\textbf{#1}}}
\newcommand{\second}[1]{\textcolor{blue}{\uline{#1}}}
\newcommand{\vsep}{@{\hspace{3pt}\vrule\hspace{3pt}}}

\resizebox{\textwidth}{!}{
\begin{tabular}{
c\vsep c
\vsep ccc
\vsep ccc
\vsep ccc
\vsep ccc
\vsep ccc
}
\toprule
\multicolumn{2}{c\vsep}{\multirow{2}{*}{Models}}
& \multicolumn{3}{c\vsep}{\shortstack{SPSNet}}
& \multicolumn{3}{c\vsep}{\shortstack{TimeMosaic}}
& \multicolumn{3}{c\vsep}{\shortstack{SRSNet}}
& \multicolumn{3}{c\vsep}{\shortstack{PatchMLP}}
& \multicolumn{3}{c}{\shortstack{PatchTST}} \\
\multicolumn{2}{c\vsep}{\multirow{2}{*}{}}
& \multicolumn{3}{c\vsep}{(ours)}
& \multicolumn{3}{c\vsep}{(2026)}
& \multicolumn{3}{c\vsep}{(2025)}
& \multicolumn{3}{c\vsep}{(2025)}
& \multicolumn{3}{c}{(2023)} \\
\midrule
\multicolumn{2}{c\vsep}{Metrics}
& MSE & MAE & IPS
& MSE & MAE & IPS
& MSE & MAE & IPS
& MSE & MAE & IPS
& MSE & MAE & IPS \\
\midrule

\multirow{5}{*}{\rotatebox{90}{ETTh1}}
& 96 
& 0.381 & \best{0.392} & \best{0.0614} & \second{0.377} & 0.397 & \second{0.2254} & 0.381 & \second{0.393} & 0.5691 & 0.404 & 0.413 & 0.5845 & \best{0.375} & 0.394 & 0.5582 \\

& 192 
& \second{0.431} & \second{0.425} & \best{0.0695} & 0.435 & 0.432 & \second{0.2896} & 0.436 & \best{0.424} & 0.5065 & 0.456 & 0.441 & 0.5108 & \best{0.430} & 0.428 & 0.4715 \\

& 336 
& \second{0.468} & \best{0.444} & \best{0.1007} & \best{0.466} & 0.451 & \second{0.2326} & 0.483 & \second{0.447} & 0.4807 & 0.500 & 0.463 & 0.4940 & 0.476 & \second{0.447} & 0.4817 \\

& 720 
& \best{0.471} & \best{0.461} & \best{0.1803} & 0.527 & 0.501 & \second{0.2950} & 0.499 & 0.476 & 0.5030 & 0.517 & 0.492 & 0.5066 & \second{0.483} & \second{0.469} & 0.5023 \\

\cmidrule{2-17}

& Avg
& \best{0.438} & \best{0.431} & \best{0.1030} & 0.451 & 0.445 & \second{0.2607} & 0.450 & \second{0.435} & 0.5148 & 0.469 & 0.452 & 0.5240 & \second{0.441} & \second{0.435} & 0.5034 \\

\midrule

\multirow{5}{*}{\rotatebox{90}{ETTh2}}
& 96 
& \second{0.288} & \best{0.338} & \best{0.1892} & 0.293 & 0.343 & 2.0413 & \best{0.287} & \second{0.339} & 2.1756 & 0.320 & 0.364 & \second{1.5831} & 0.292 & 0.342 & 1.6789 \\

& 192 
& \second{0.367} & \best{0.387} & \best{0.1275} & 0.381 & 0.398 & 5.4711 & \best{0.366} & \second{0.388} & 5.2864 & 0.396 & 0.413 & 3.9967 & \second{0.367} & 0.394 & \second{3.2865} \\

& 336 
& \second{0.411} & \best{0.422} & \best{0.1504} & 0.431 & 0.431 & 2.6097 & \best{0.409} & \second{0.424} & 2.4092 & 0.442 & 0.448 & 2.3777 & 0.419 & 0.429 & \second{2.1404} \\

& 720 
& \best{0.418} & \best{0.436} & \best{0.2706} & 0.436 & 0.449 & 5.6237 & \second{0.426} & \second{0.445} & \second{5.1022} & 0.456 & 0.465 & 5.2470 & 0.452 & 0.458 & 6.2706 \\

\cmidrule{2-17}

& Avg
& \best{0.371} & \best{0.396} & \best{0.1844} & 0.385 & 0.405 & 3.9365 & \second{0.372} & \second{0.399} & 3.7434 & 0.404 & 0.423 & \second{3.3011} & 0.383 & 0.406 & 3.3441 \\

\midrule

\multirow{5}{*}{\rotatebox{90}{ETTm1}}
& 96 
& \best{0.311} & \best{0.348} & \best{0.1918} & 0.327 & 0.366 & \second{0.5695} & 0.329 & 0.369 & 0.8268 & 0.332 & 0.368 & 0.8505 & \second{0.316} & \second{0.356} & 0.8061 \\

& 192 
& \best{0.351} & \best{0.369} & \best{0.2420} & 0.373 & 0.389 & \second{0.6187} & 0.365 & 0.384 & 0.7970 & 0.374 & 0.390 & 0.8069 & \second{0.359} & \second{0.381} & 0.7451 \\

& 336 
& \second{0.388} & \best{0.394} & \best{0.2443} & 0.400 & 0.409 & \second{0.5993} & 0.396 & 0.406 & 0.7323 & 0.410 & 0.413 & 0.7333 & \best{0.384} & \second{0.403} & 0.7101 \\

& 720 
& \best{0.445} & \best{0.429} & \best{0.2463} & 0.465 & 0.448 & \second{0.5680} & 0.461 & 0.444 & 0.6826 & 0.477 & 0.448 & 0.6949 & \second{0.452} & \second{0.440} & 0.6302 \\

\cmidrule{2-17}

& Avg
& \best{0.374} & \best{0.385} & \best{0.2311} & 0.391 & 0.403 & \second{0.5889} & 0.388 & 0.401 & 0.7597 & 0.398 & 0.405 & 0.7714 & \second{0.378} & \second{0.395} & 0.7229 \\

\midrule

\multirow{5}{*}{\rotatebox{90}{ETTm2}}
& 96 
& \best{0.171} & \best{0.252} & \best{0.2038} & 0.179 & \second{0.260} & 2.6898 & \second{0.175} & \second{0.260} & 1.7610 & 0.180 & 0.263 & \second{1.4437} & 0.177 & \second{0.260} & 1.4910 \\

& 192 
& \best{0.239} & \best{0.296} & \best{0.1623} & 0.241 & 0.302 & 16.2470 & \second{0.240} & \second{0.301} & 2.7331 & 0.249 & 0.307 & 2.2152 & 0.244 & 0.305 & \second{1.9005} \\

& 336 
& \second{0.301} & \best{0.336} & \best{0.1353} & \best{0.300} & \second{0.339} & 10.2140 & \second{0.301} & 0.341 & 2.9854 & 0.320 & 0.351 & 3.2710 & 0.309 & 0.345 & \second{2.5759} \\

& 720 
& \best{0.397} & \best{0.392} & \best{0.1451} & \second{0.398} & \second{0.395} & 15.4520 & 0.399 & 0.399 & \second{3.0814} & 0.426 & 0.411 & 4.0136 & 0.410 & 0.405 & 3.4709 \\

\cmidrule{2-17}

& Avg
& \best{0.277} & \best{0.319} & \best{0.1616} & 0.280 & \second{0.324} & 11.1507 & \second{0.279} & 0.325 & 2.6402 & 0.294 & 0.333 & 2.7359 & 0.285 & 0.329 & \second{2.3596} \\

\midrule

\multirow{5}{*}{\rotatebox{90}{Weather}}
& 96 
& \best{0.166} & \best{0.206} & \best{0.1849} & 0.175 & 0.217 & \second{0.2114} & 0.183 & 0.224 & 1.9629 & \second{0.168} & 0.215 & 1.1636 & \best{0.166} & \second{0.211} & 1.0212 \\

& 192 
& \second{0.214} & \best{0.246} & \best{0.1634} & 0.219 & 0.255 & \second{0.2578} & 0.227 & 0.260 & 2.4892 & 0.217 & 0.257 & 2.5861 & \best{0.212} & \second{0.253} & 1.1948 \\

& 336 
& \second{0.272} & \best{0.288} & \best{0.1870} & 0.278 & 0.296 & \second{0.3188} & 0.280 & 0.298 & 3.7645 & \second{0.272} & 0.296 & 2.7132 & \best{0.268} & \second{0.293} & 2.3107 \\

& 720 
& 0.354 & \best{0.342} & \best{0.2219} & 0.356 & 0.348 & \second{0.2863} & 0.353 & 0.346 & 4.7768 & \second{0.352} & 0.347 & 3.0621 & \best{0.344} & \second{0.343} & 3.1265 \\

\cmidrule{2-17}

& Avg
& \second{0.252} & \best{0.271} & \best{0.1893} & 0.257 & 0.279 & \second{0.2686} & 0.261 & 0.282 & 3.2484 & \second{0.252} & 0.279 & 2.3813 & \best{0.248} & \second{0.275} & 1.9133 \\

\midrule

\multirow{5}{*}{\rotatebox{90}{Solar}}
& 96 
& \best{0.174} & \best{0.206} & \best{0.2039} & 0.209 & 0.251 & \second{1.4652} & 0.225 & 0.262 & 2.3750 & 0.218 & 0.266 & 2.3827 & \second{0.189} & \second{0.235} & 2.4659 \\

& 192 
& \best{0.192} & \best{0.212} & \best{0.1901} & 0.252 & 0.290 & \second{1.4733} & 0.254 & 0.281 & 2.3903 & 0.252 & 0.286 & 2.4373 & \second{0.218} & \second{0.255} & 2.4055 \\

& 336 
& \best{0.205} & \best{0.229} & \best{0.1834} & 0.263 & 0.299 & \second{1.5157} & 0.279 & 0.295 & 2.4411 & 0.277 & 0.298 & 2.4615 & \second{0.245} & \second{0.278} & 2.4598 \\

& 720 
& \best{0.210} & \best{0.237} & \best{0.2428} & 0.261 & 0.291 & \second{1.5658} & 0.282 & 0.297 & 2.3888 & 0.285 & 0.302 & 2.3942 & \second{0.242} & \second{0.275} & 2.3752 \\

\cmidrule{2-17}

& Avg
& \best{0.195} & \best{0.221} & \best{0.2051} & 0.246 & 0.283 & \second{1.5050} & 0.260 & 0.284 & 2.3988 & 0.258 & 0.288 & 2.4189 & \second{0.224} & \second{0.261} & 2.4266 \\

\midrule

\multirow{5}{*}{\rotatebox{90}{Electricity}}
& 96 
& \best{0.152} & \best{0.241} & \best{0.1577} & 0.165 & 0.260 & 1.0140 & 0.167 & 0.255 & \second{0.9756} & 0.157 & 0.254 & 1.0048 & \second{0.156} & \second{0.247} & 0.9881 \\

& 192 
& \second{0.170} & \best{0.257} & \best{0.2200} & 0.178 & 0.271 & \second{0.9035} & 0.177 & 0.264 & 0.9249 & 0.176 & 0.272 & 0.9152 & \best{0.169} & \second{0.259} & 0.9123 \\

& 336 
& \best{0.183} & \best{0.273} & \best{0.2059} & 0.192 & 0.284 & \second{0.7361} & 0.193 & 0.281 & 0.9549 & 0.197 & 0.290 & 0.9629 & \second{0.184} & \second{0.275} & 0.9580 \\

& 720 
& \best{0.220} & \best{0.305} & \best{0.2256} & 0.244 & 0.327 & \second{0.6270} & 0.235 & 0.315 & 1.1316 & 0.243 & 0.332 & 1.1370 & \second{0.223} & \second{0.310} & 1.0911 \\

\cmidrule{2-17}

& Avg
& \best{0.181} & \best{0.269} & \best{0.2023} & 0.195 & 0.286 & \second{0.8202} & 0.193 & 0.279 & 0.9968 & 0.193 & 0.287 & 1.0050 & \second{0.183} & \second{0.273} & 0.9874 \\

\midrule

\multirow{5}{*}{\rotatebox{90}{Traffic}}
& 96 
& \second{0.448} & \best{0.270} & \best{0.3079} & \best{0.419} & \second{0.274} & 42.6463 & 0.478 & 0.309 & 8.6764 & 0.469 & 0.326 & 17.4890 & 0.483 & 0.278 & \second{5.1987} \\

& 192 
& \best{0.461} & \best{0.273} & \best{0.2828} & 0.499 & 0.336 & 60.9160 & 0.480 & 0.308 & 8.8918 & \second{0.468} & 0.321 & 13.1752 & 0.503 & \second{0.283} & \second{2.4675} \\

& 336 
& \best{0.467} & \best{0.283} & \best{0.2428} & 0.512 & 0.350 & 91.2550 & 0.495 & 0.312 & 7.9170 & \second{0.493} & 0.332 & 7.0053 & 0.526 & \second{0.293} & \second{2.5117} \\

& 720 
& \best{0.489} & \best{0.290} & \best{0.0718} & \second{0.522} & 0.338 & 120.5300 & 0.534 & 0.330 & 6.9696 & 0.540 & 0.351 & 7.9553 & 0.547 & \second{0.308} & \second{3.1715} \\

\cmidrule{2-17}

& Avg
& \best{0.466} & \best{0.279} & \best{0.2263} & \second{0.488} & 0.325 & 78.8368 & 0.497 & 0.315 & 8.1137 & 0.493 & 0.333 & 11.4062 & 0.515 & \second{0.291} & \second{3.3374} \\

\midrule

\multicolumn{2}{c\vsep}{$1^{st}$ Count} & \best{19} & \best{31} & \best{32} & 3 & 0 & 0 & 3 & \second{1} & 0 & 0 & 0 & 0 & \second{8} & 0 & 0 \\

\bottomrule
\end{tabular}
}
\end{table}

\section{Visualizations}
\label{app:visualizations}

\begin{figure}[ht]
    \centering
    \begin{subfigure}{0.48\linewidth}
        \centering
        \includegraphics[width=\linewidth]{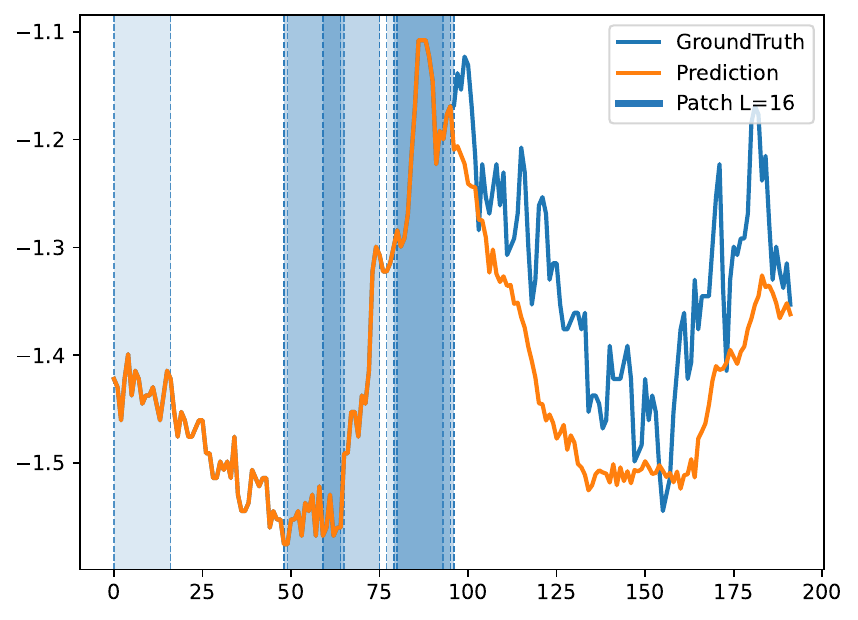}
        \caption{SRSNet (SRS patching), ETTm1}
    \end{subfigure}
    \hfill
    \begin{subfigure}{0.48\linewidth}
        \centering
        \includegraphics[width=\linewidth]{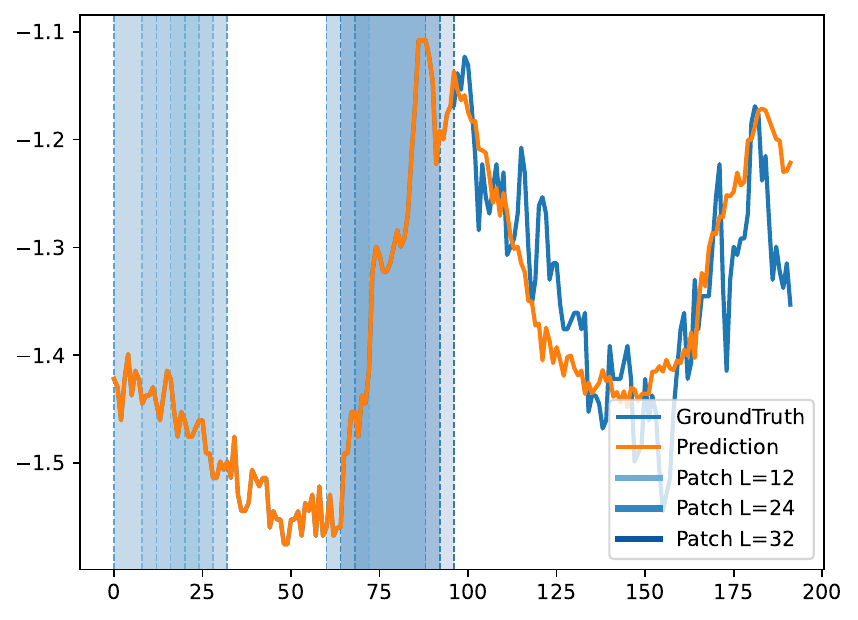}
        \caption{SRSNet + SPS, ETTm1}
    \end{subfigure}

    \begin{subfigure}{0.48\linewidth}
        \centering
        \includegraphics[width=\linewidth]{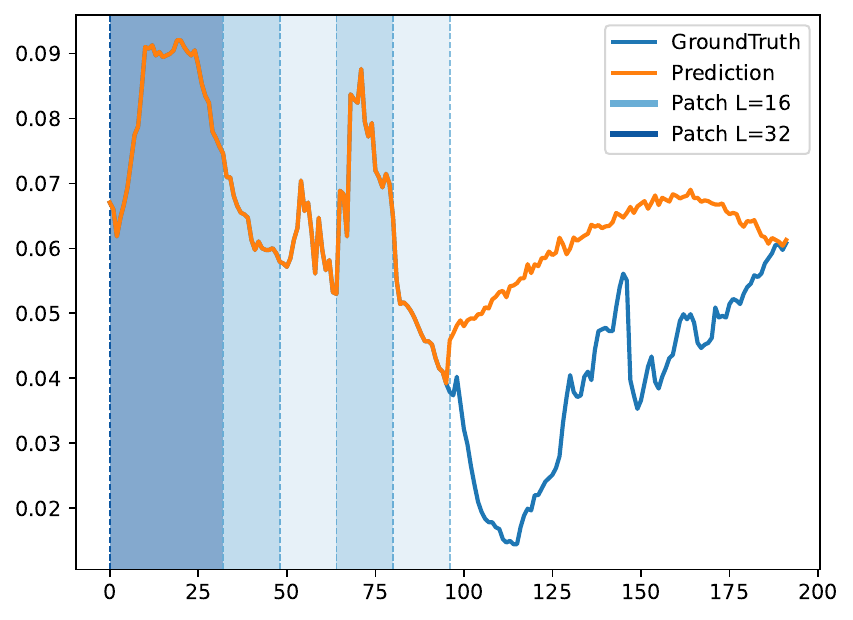}
        \caption{TimeMosaic (adaptive patching), Weather}
    \end{subfigure}
    \hfill
    \begin{subfigure}{0.48\linewidth}
        \centering
        \includegraphics[width=\linewidth]{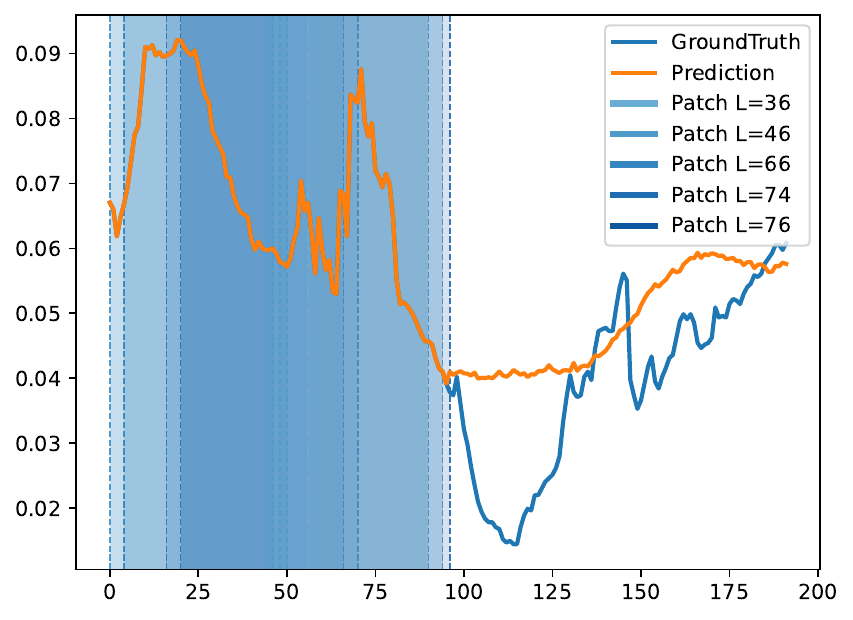}
        \caption{TimeMosaic + SPS, Weather}
    \end{subfigure}

    \begin{subfigure}{0.48\linewidth}
        \centering
        \includegraphics[width=\linewidth]{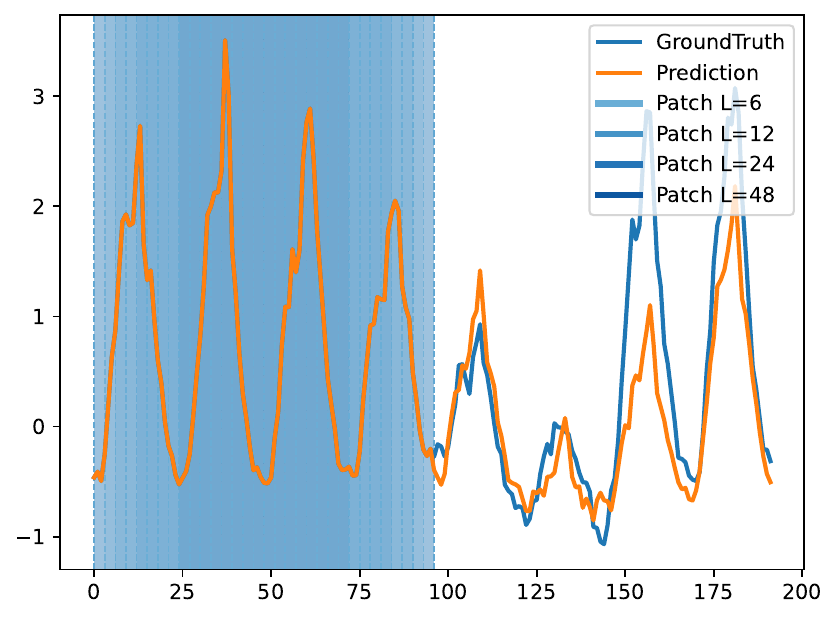}
        \caption{PatchMLP (multi-scale patching), Electricity}
    \end{subfigure}
    \hfill
    \begin{subfigure}{0.48\linewidth}
        \centering
        \includegraphics[width=\linewidth]{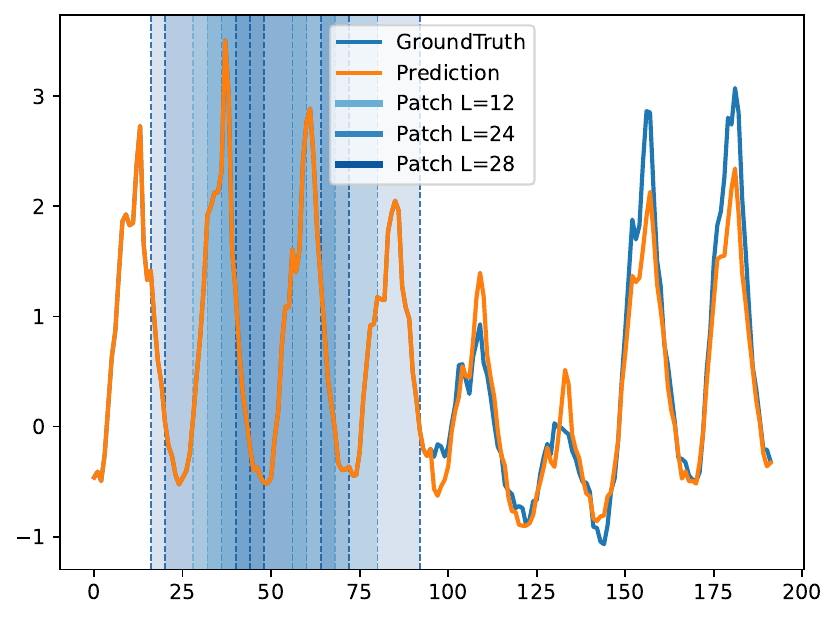}
        \caption{PatchMLP + SPS, Electricity}
    \end{subfigure}

    \begin{subfigure}{0.48\linewidth}
        \centering
        \includegraphics[width=\linewidth]{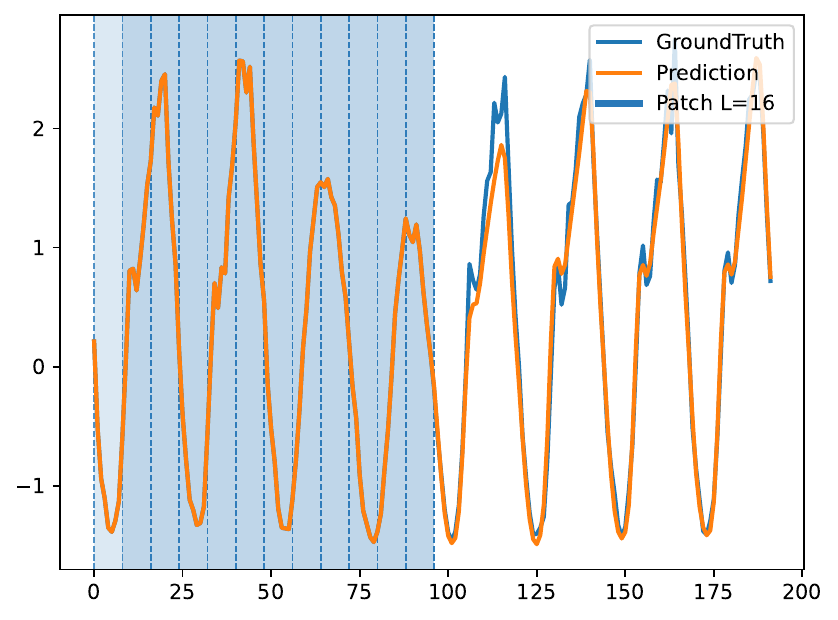}
        \caption{PatchTST (fixed patching), Traffic}
    \end{subfigure}
    \hfill
    \begin{subfigure}{0.48\linewidth}
        \centering
        \includegraphics[width=\linewidth]{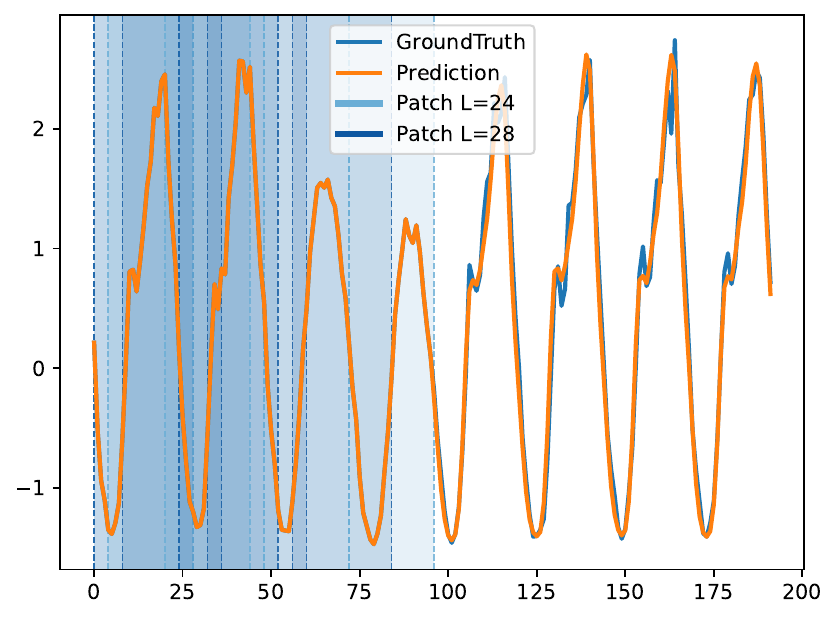}
        \caption{PatchTST + SPS, Traffic}
    \end{subfigure}

    \caption{
    Qualitative visualizations of the SPS module with different backbones.
    }
    \label{fig:visualization_1}
\end{figure}

\begin{figure}[ht]
    \centering
    \begin{subfigure}{0.48\linewidth}
        \centering
        \includegraphics[width=\linewidth]{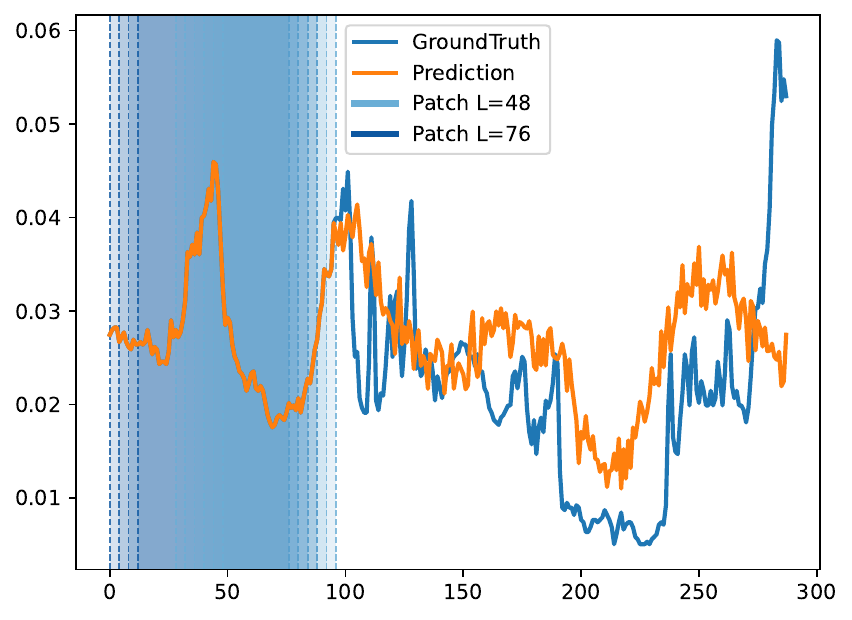}
        \caption{SPSNet (SPS patching), Weather}
    \end{subfigure}
    \hfill
    \begin{subfigure}{0.48\linewidth}
        \centering
        \includegraphics[width=\linewidth]{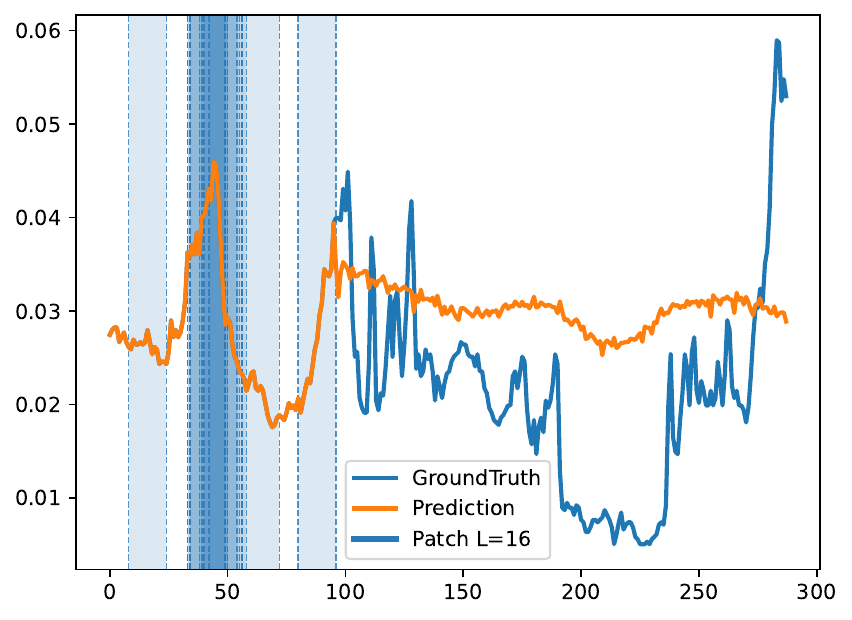}
        \caption{SRSNet (SRS patching), Weather}
    \end{subfigure}

    \begin{subfigure}{0.48\linewidth}
        \centering
        \includegraphics[width=\linewidth]{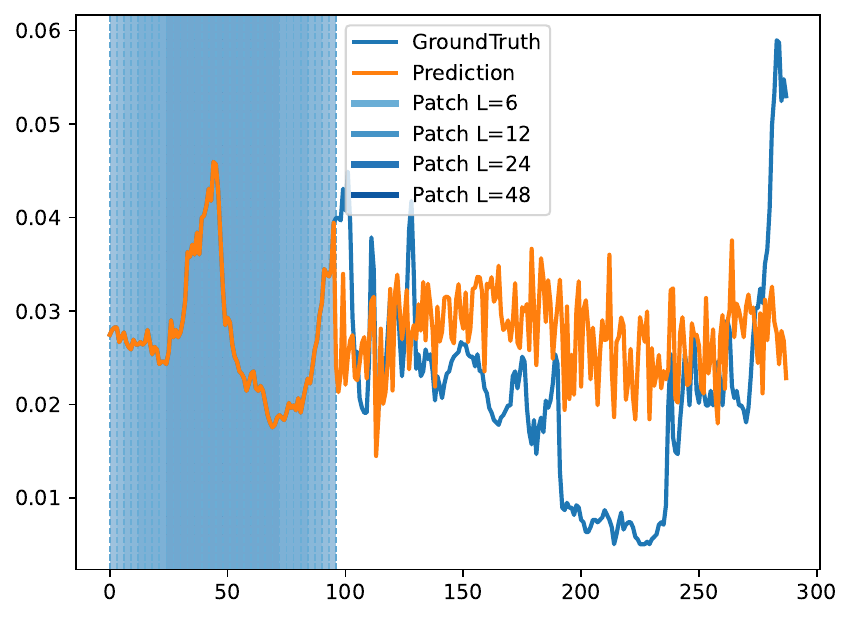}
        \caption{PatchMLP (multi-scale patching), Weather}
    \end{subfigure}
    \hfill
    \begin{subfigure}{0.48\linewidth}
        \centering
        \includegraphics[width=\linewidth]{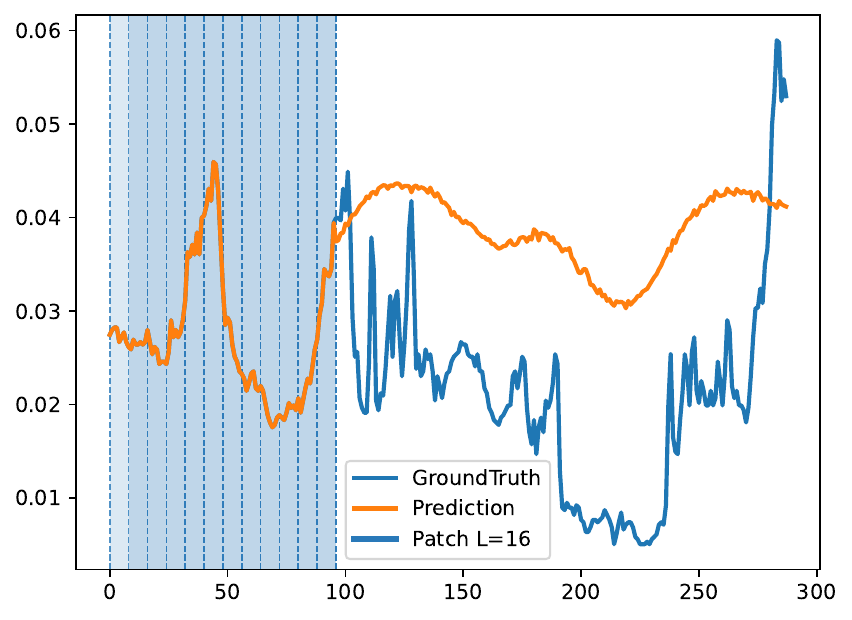}
        \caption{PatchTST (fixed patching), Weather}
    \end{subfigure}

    \begin{subfigure}{0.48\linewidth}
        \centering
        \includegraphics[width=\linewidth]{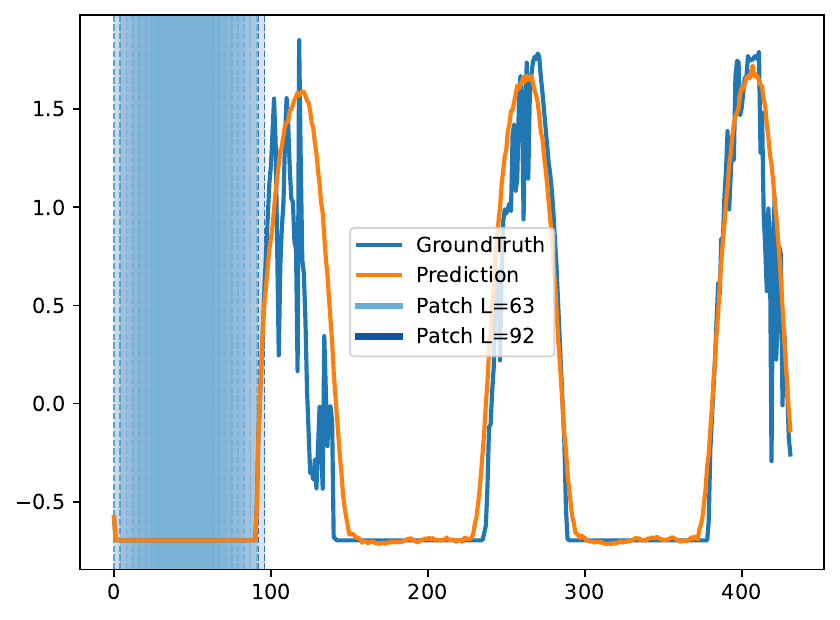}
        \caption{SPSNet (SPS patching), Solar}
    \end{subfigure}
    \hfill
    \begin{subfigure}{0.48\linewidth}
        \centering
        \includegraphics[width=\linewidth]{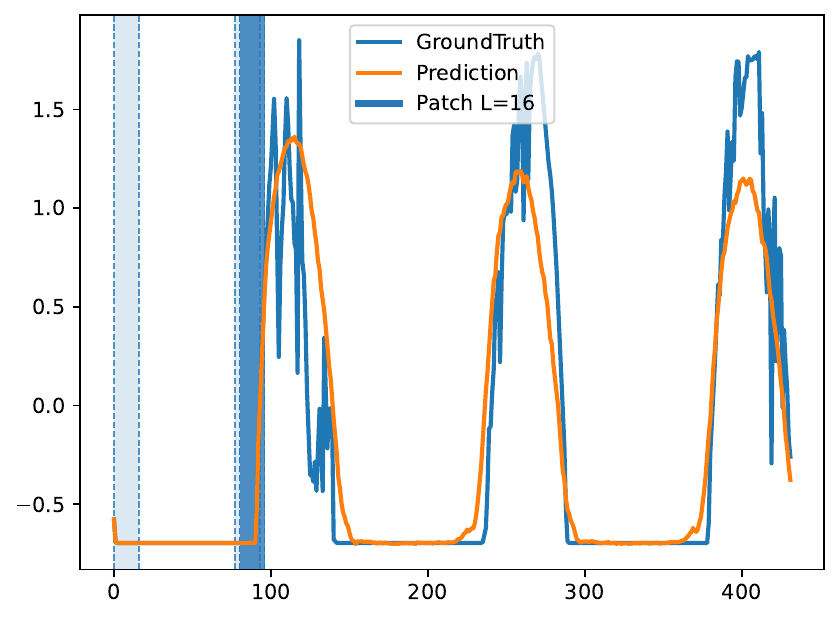}
        \caption{SRSNet (SRS patching), Solar}
    \end{subfigure}

    \begin{subfigure}{0.48\linewidth}
        \centering
        \includegraphics[width=\linewidth]{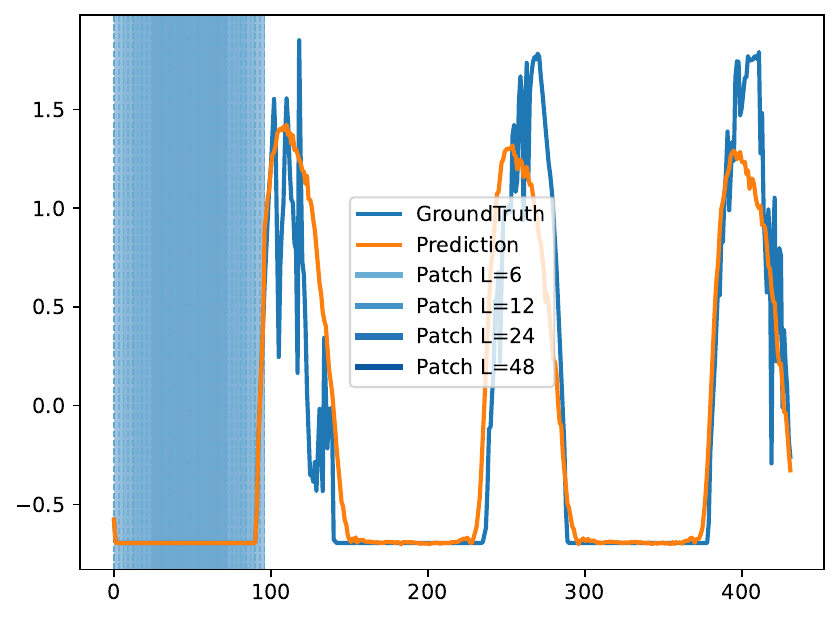}
        \caption{PatchMLP (multi-scale patching), Solar}
    \end{subfigure}
    \hfill
    \begin{subfigure}{0.48\linewidth}
        \centering
        \includegraphics[width=\linewidth]{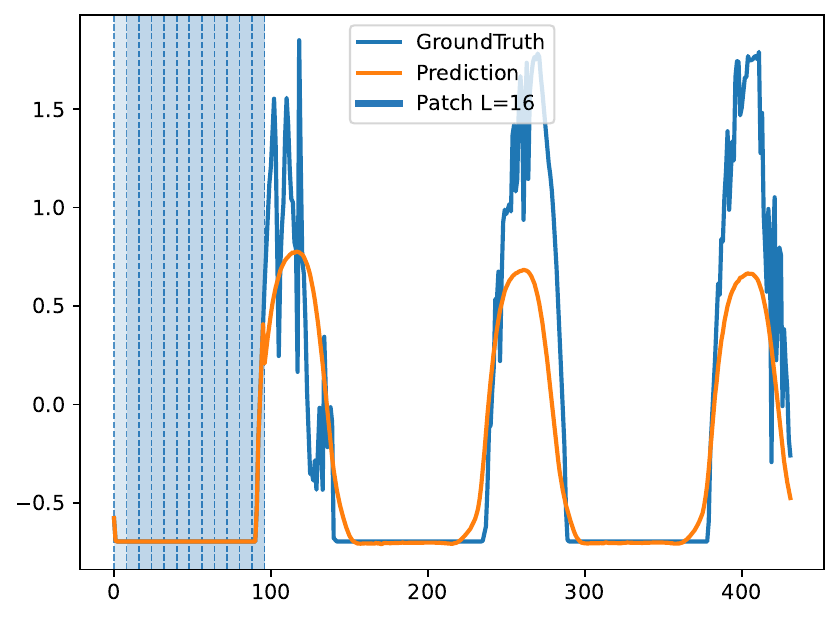}
        \caption{PatchTST (fixed patching), Solar}
    \end{subfigure}
    \caption{
    Qualitative visualizations of SPSNet against other baselines.
    }
    \label{fig:visualization_2}
\end{figure}

\begin{figure}[ht]
    \centering
    \begin{subfigure}{0.48\linewidth}
        \centering
        \includegraphics[width=\linewidth]{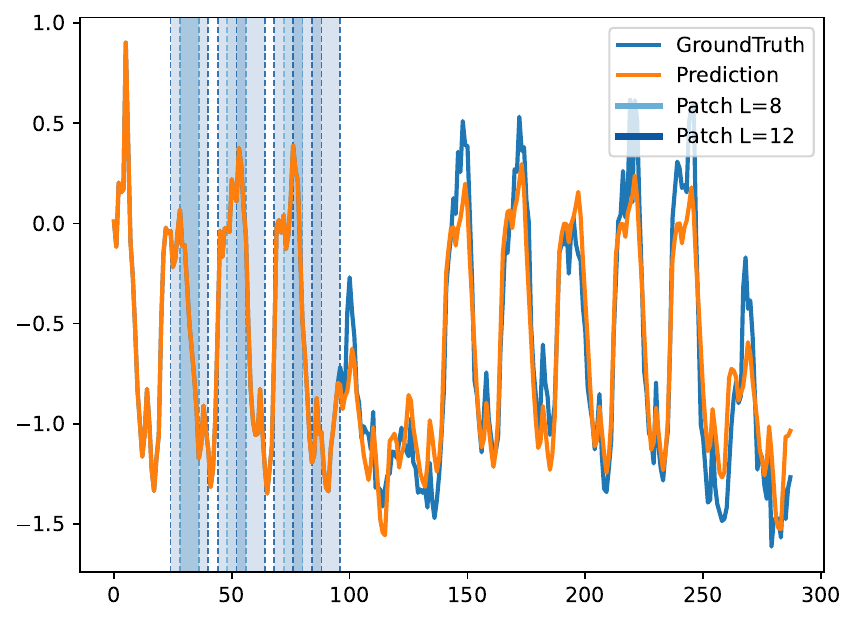}
        \caption{SPSNet (SPS patching), Electricity}
    \end{subfigure}
    \hfill
    \begin{subfigure}{0.48\linewidth}
        \centering
        \includegraphics[width=\linewidth]{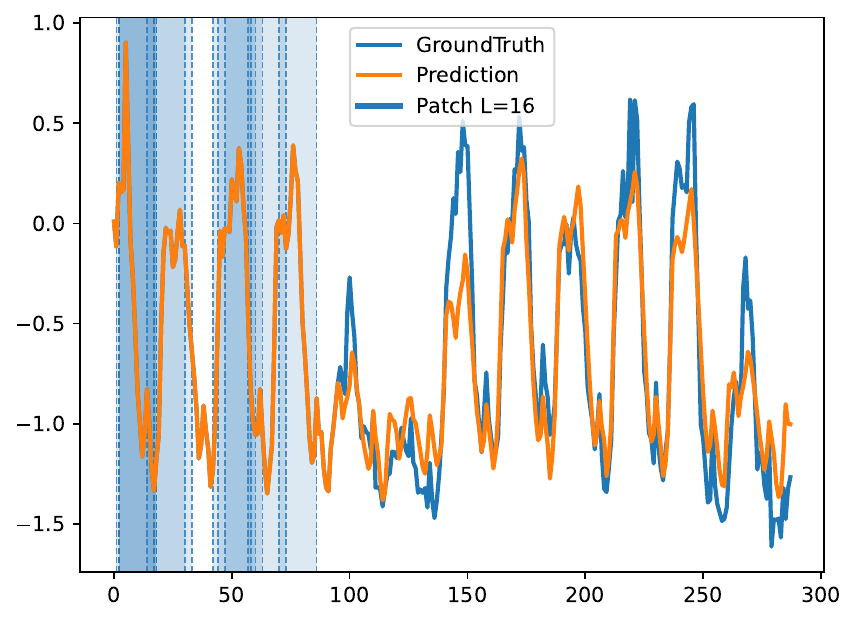}
        \caption{SRSNet (SRS patching), Electricity}
    \end{subfigure}

    \begin{subfigure}{0.48\linewidth}
        \centering
        \includegraphics[width=\linewidth]{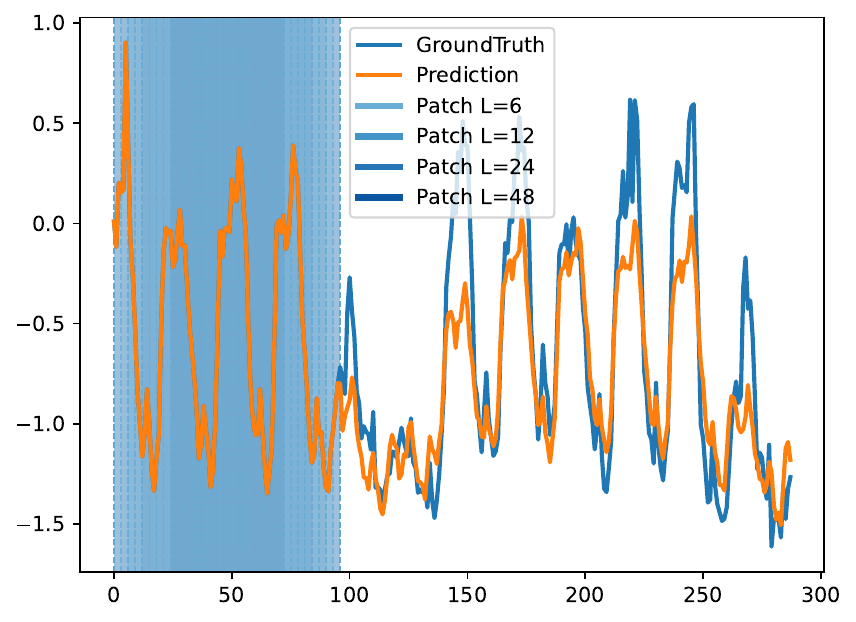}
        \caption{PatchMLP (multi-scale patching), Electricity}
    \end{subfigure}
    \hfill
    \begin{subfigure}{0.48\linewidth}
        \centering
        \includegraphics[width=\linewidth]{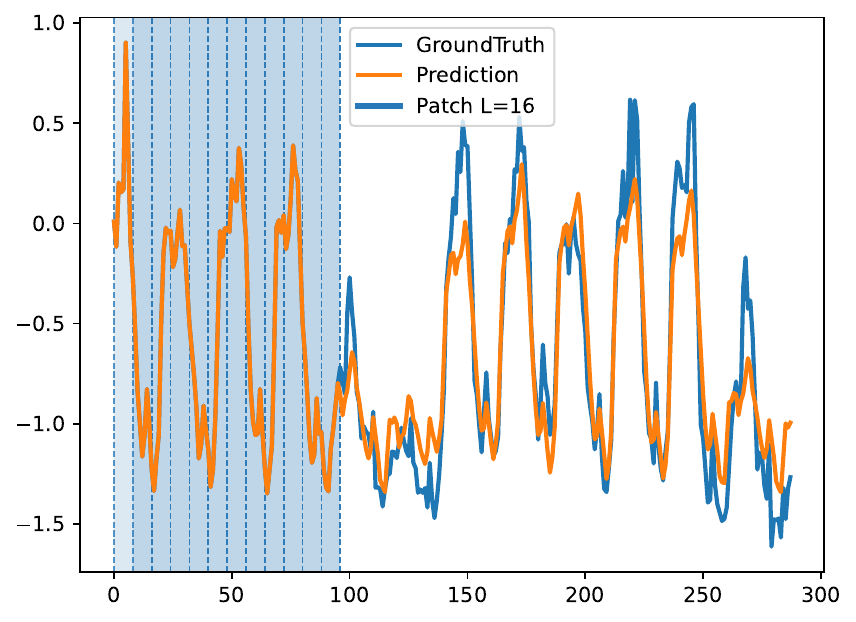}
        \caption{PatchTST (fixed patching), Electricity}
    \end{subfigure}

    \begin{subfigure}{0.48\linewidth}
        \centering
        \includegraphics[width=\linewidth]{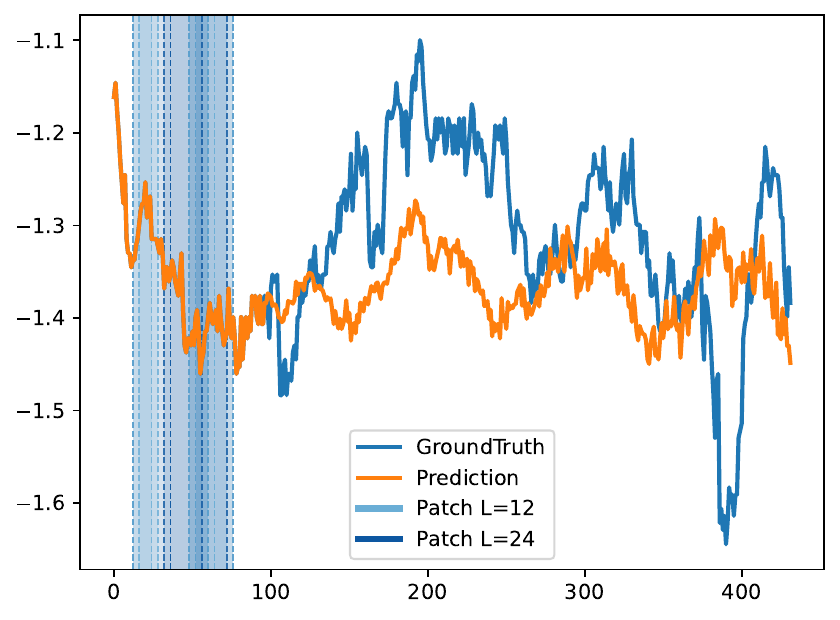}
        \caption{SPSNet (SPS patching), ETTm1}
    \end{subfigure}
    \hfill
    \begin{subfigure}{0.48\linewidth}
        \centering
        \includegraphics[width=\linewidth]{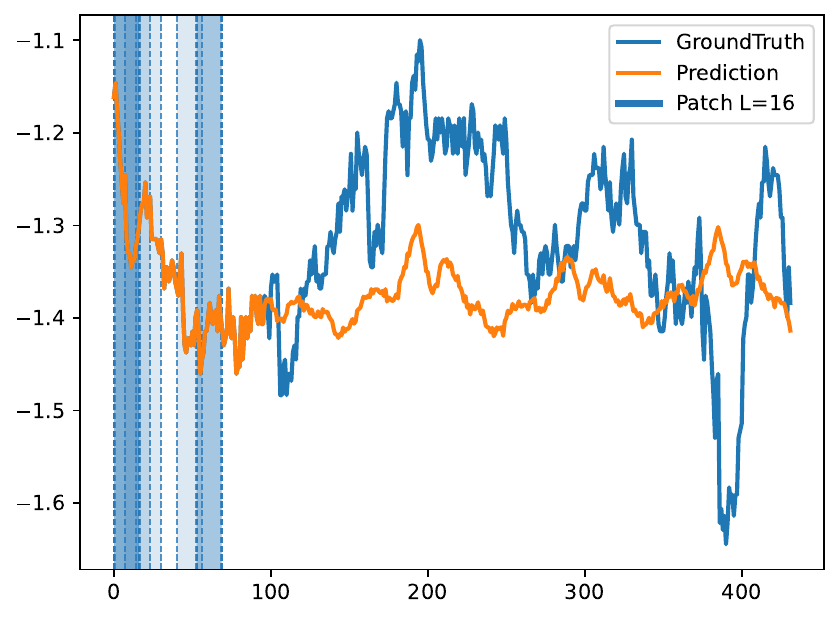}
        \caption{SRSNet (SRS patching), ETTm1}
    \end{subfigure}

    \begin{subfigure}{0.48\linewidth}
        \centering
        \includegraphics[width=\linewidth]{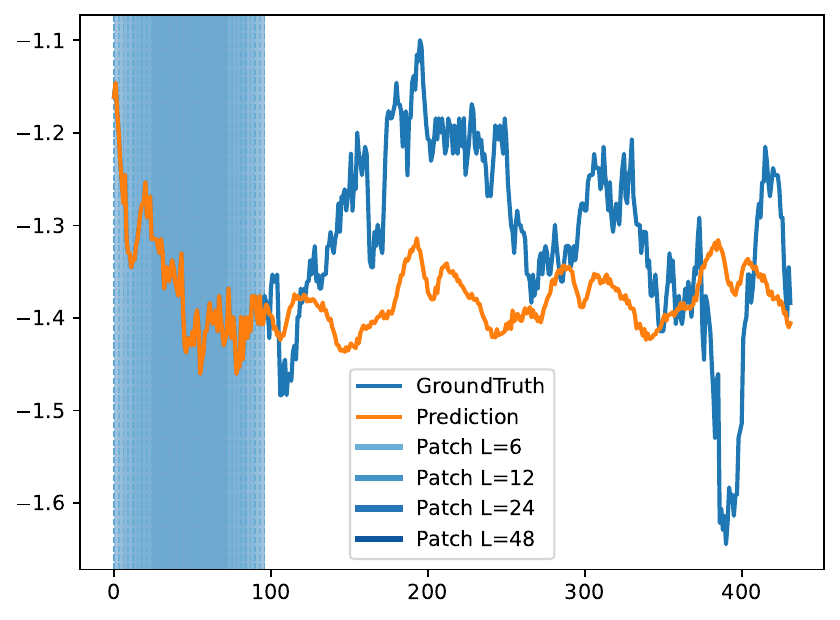}
        \caption{PatchMLP (multi-scale patching), ETTm1}
    \end{subfigure}
    \hfill
    \begin{subfigure}{0.48\linewidth}
        \centering
        \includegraphics[width=\linewidth]{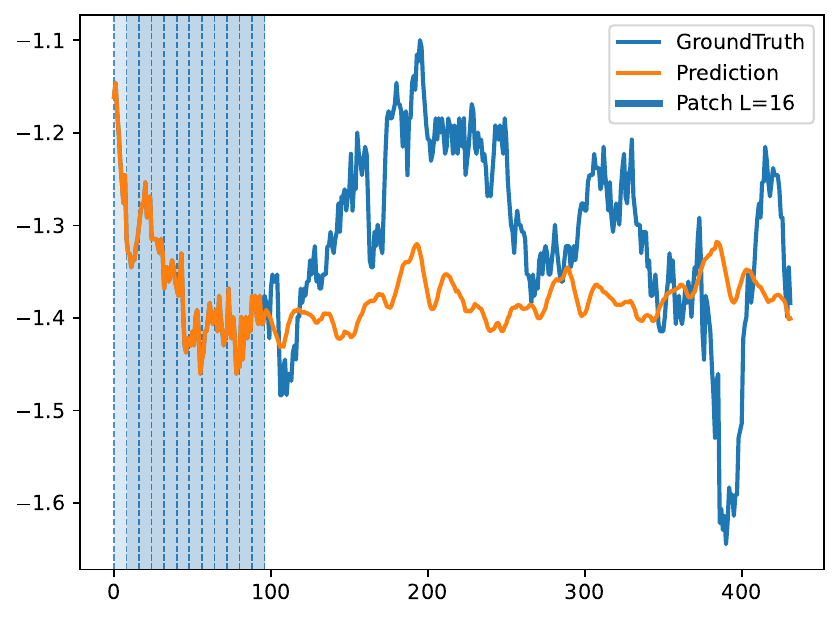}
        \caption{PatchTST (fixed patching), ETTm1}
    \end{subfigure}
    \caption{
    Qualitative visualizations of SPSNet against other baselines.
    }
    \label{fig:visualization_3}
\end{figure}

We provide qualitative visualizations to better understand the behavior of SPS across different forecasting backbones.
Figures~\ref{fig:visualization_1}--\ref{fig:visualization_3} compare the proposed SPS approach across SPSNet, SRSNet, PatchMLP, and PatchTST backbones.
These visualizations show how SPS selects compact, informative temporal intervals while preserving the main predictive structure of the input sequence.

\section{Discussion}
\label{sec:discussion}

While SPS improves information preservation and reduces redundant patch tokens, it has several limitations.
First, since the true posterior $P(Y\mid X)$ is generally inaccessible, SPS relies on a full-history teacher approximation $q_T(Y\mid X)$.
Although the teacher is not required at inference, and a single teacher is shared by all models on a given dataset and horizon, its quality can affect the posterior-preservation signal.

Second, the current implementation uses a fixed candidate stride and fixed candidate and selection budgets.
These choices improve consistency across datasets, but they may not be optimal for all temporal resolutions or forecasting horizons.
Adaptive stride and budget selection could further improve the trade-off between compactness and accuracy.

Third, SPSNet is intentionally designed as a simple MLP-based architecture.
While this demonstrates that SPS can be effective without a heavy backbone, it does not fully characterize the performance potential of SPS.
Future work could combine SPS with larger Transformer-based or foundation-style forecasting models to better assess its upper-bound performance.

\end{document}